%% file: main.tex
\documentclass[11pt, a4paper, copyright, goog]{google}

\usepackage[authoryear, sort&compress, round]{natbib}
\usepackage{multirow}
\usepackage{listings}
\usepackage{wrapfig}
\AtBeginDocument{%
  \let\origwrapfloat\wrapfloat
  \renewcommand*\wrapfloat[1]{\global\everypar{}\origwrapfloat{#1}}%
}
\newcommand{\rparagraph}[1]{\vspace{1.2mm}\noindent\textbf{#1}}
\newcommand{\eg}{\textit{e.g.}}

\keywords{visual generation, image editing, code-as-policy, multimodal large language models}

\uselogo{} 

\title{Code-As-Policy Towards Agentic Generative Intelligence}

\correspondingauthor{cl917@cam.ac.uk, soarik@google.com}

\author[1,2]{Chengzu Li}
\author[1]{Shasha Li}
\author[1]{Seokhwan Kim}
\author[1]{Hejie Cui}
\author[3]{Ziyu Guo}
\author[2]{Ivan Vulić}
\author[1]{Igor Shelvinskyi}
\author[2]{Anna Korhonen}
\author[1]{Sercan O Arik}

\affil[1]{\thepa{}{}}
\affil[2]{University of Cambridge}
\affil[3]{The Chinese University of Hong Kong}

\input{secs/abstract}

\begin{document}

\maketitle

\input{secs/1_intro}

\input{secs/3_method}
\input{secs/4_experiments}
\input{secs/5_discussion}

\input{secs/6_application}

\input{secs/2_related_work}
\input{secs/7_conclusion}

\bibliography{main}

\input{secs/appendix_new}

\end{document}

%% file: secs/abstract.tex
\begin{abstract}
Visual generative models produce realistic images but often struggle with precise spatial and quantitative reasoning.
Executable code offers complementary structural control but remains less suited to rendering photorealistic details.
We investigate the potential and limitations of the code-as-policy paradigm for visual generation, instantiating a training-free framework (CAP) that uses coding MLLMs to compile state and its transitions into executable code and renders visual drafts to guide visual generators.
Across four generation and editing benchmarks, CAP improves macro-average strict accuracy by 7.1 percentage points over text planning with a single visual-generator call, while matching iterative pixel reflection with fewer generation calls.
We further systematically examine the bottlenecks of current models across the pipeline: coding MLLMs struggle with visual-to-code spatial grounding, visual critics misjudge abstract drafts, and iterative refiners fail to predict the effects of code modifications, often stalling in ineffective loops.
These findings reveal a gap between the precision of executable representations and current models' ability to exploit them.
Finally, to overcome this bottleneck, we extend CAP to a training framework for video generation, enabling caption-free training through programmatic trajectories distilled from raw robotic videos.
\end{abstract}

%% file: secs/1_intro.tex
\section{Introduction}
\label{sec:intro}
\suppressfloats[t]

Visual generators excel at synthesizing photorealistic lighting and textures~\citep{rombach2022high,esser2024scaling,brooks2023instructpix2pix}, yet often struggle with practical tasks demanding precise numerical proportions, multi-object geometry, and strict preservation of visual states~\citep{risebench,unireditbench,r2ibench,igenbench}, such as generating data-accurate charts for reports or editing CAD assemblies and UI layouts.
Expanding prompts into verbose text ~\citep{layoutgpt,rpg} leaves bar lengths, perspective angles, and object counts unconstrained, while multi-turn pixel reflection~\citep{genartist,unireason,sld} is computationally costly and constrained by the low modality efficiency of natural language for describing dense structures.
Multimodal LLMs (MLLMs) already express exact geometry and state transitions cleanly in executable code for visualization (\eg, \texttt{Python} or \texttt{Three.js})~\citep{ellis2018learning,yang2024holodeck}.
However, relying purely on code to render final outputs remains challenging, as procedurally authoring natural textures and complex details requires disproportionate effort for modest visual gains.
To leverage the best of both worlds, we decouple structure from appearance by utilising coding MLLMs for precise spatial reasoning and relying on visual generative models for photorealistic texture synthesis \citep{videococo,fang2026code}.

We investigate the \emph{code-as-policy} paradigm for visual generation and editing~\citep{codeaspolicies}. 
In this paradigm, a coding MLLM computes structural transitions via executable code and renders them into programmatic drafts to guide a visual generator (Figure~\ref{fig:teaser}). 
Despite growing interest in code-guided generation~\citep{coco,videococo,cwm,genclaw}, two fundamental dimensions remain largely unexplored. 
First, existing methods focus almost exclusively on \emph{from-scratch generation} (\eg, text to image \citep{r2ibench}), leaving the application to \emph{reference-anchored editing} (\eg, reasoning-driven image editing \citep{unireditbench}) without task-specific fine-tuning unexplored. 
Second, prior works treat code generation, visual verification, and draft-conditioned rendering as reliable black boxes. 
This overlooks the intrinsic capability bottlenecks of current models across visual intuition, iterative refinement, and adaptation.

\input{figs/tex/teaser}

Extending from-scratch generation to reference-anchored editing via code introduces several non-trivial challenges.
Editing requires precise structural transformations while preserving the original image's appearance and unmodified content.
Generating a target sketch independently may break spatial correspondence with the source image, and directly conditioning a frozen editor on programmatic sketches risks transferring their artificial textures and styles into the final output~\citep{voynov2023sketch}.
Moreover, different programmatic representations offer complementary strengths: 2D graphics support precise planar layouts, whereas 3D procedural modeling better captures depth and spatial transformations~\citep{rodriguez2025starvector,hu2024scenecraft}.
These challenges are further compounded by the imperfect capabilities of coding reasoners and visual verifiers, raising questions about how to construct, select, and refine programs without expensive generator-in-the-loop feedback.

In this work, we find that code-based drafts are particularly beneficial for visual generation tasks demanding precise structure and fine-grained control, yet current models struggle to fully exploit their potential.
We begin by first instantiating a training-free agentic framework (CAP) that unifies both from-scratch generation and reference-anchored editing. 
Across four generation and editing benchmarks, invoking the visual generator only once with CAP improves macro-average strict accuracy by $7.1\%$ over text planning. 
Furthermore, by generating the final pixels only once, CAP matches the macro-average strict accuracy of high-cost methods that iteratively critique and regenerate pixels.
When generating $N$ candidates in parallel and selecting the best of $N$ output, integrating our programmatic routes yields further gains ($74.6\%$ vs.\ $70.7\%$ strict accuracy against a best-of-three text-only baseline). 
Beyond empirical gains, we systematically dissect the bottlenecks of current models across functional roles, providing actionable insights for the training of future frontier models.
Our controlled study across four MLLM backbones reveals that reasoners struggle to ground visual layouts into numerical coordinates, critics over-penalize abstract schematics, and multi-turn refiners lack a causal model linking parameter edits to visual changes, often stalling in local dead loops. 
Finally, we demonstrate that CAP transfers to video representations, enabling an open-weights model to generate better embodied manipulation sequences via data synthesis.

%% file: figs/tex/teaser.tex
\begin{figure*}[t]
\centering
\includegraphics[width=\textwidth]{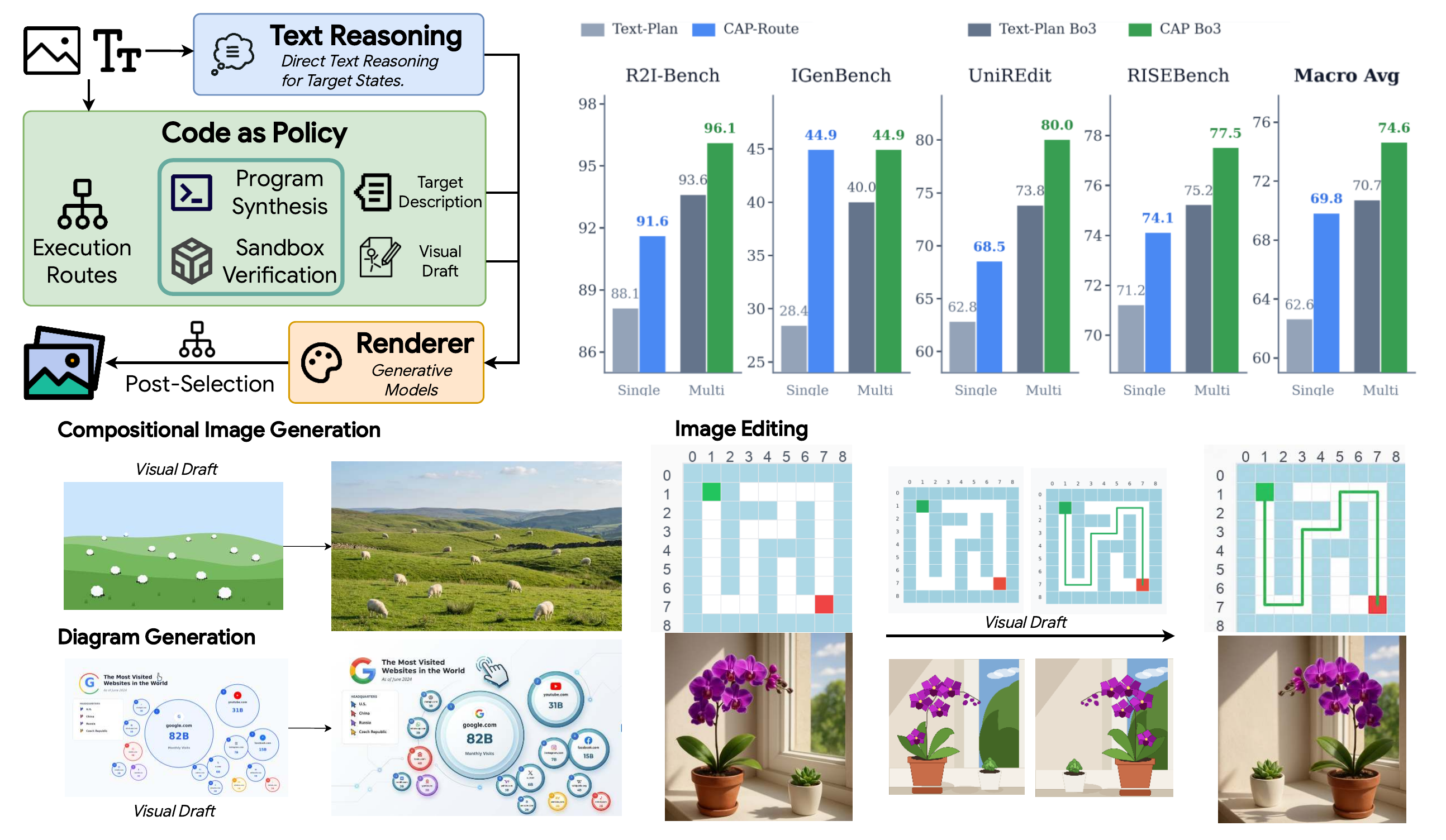}
\caption{\textbf{Overview of Code-as-Policy (CAP) for visual generation and editing.} A coding MLLM compiles instructions into executable code to render structural drafts that guide a visual generator. For editing, two-stage shared-renderer synthesis with before-and-after conditioning transfers structural changes without background drift or sketch leakage.}
\label{fig:teaser}
\end{figure*}

%% file: secs/3_method.tex
\section{The Code-as-Policy (CAP) Framework}
\label{sec:method}

\input{figs/tex/method}

\subsection{Overview}
\label{sec:method_overview}

Given a text instruction $\mathcal{T}$ and an optional source image $I_{\text{init}}$ ($I_{\text{init}} = \emptyset$ for from-scratch generation), our goal is to synthesize a target image $I_{\text{out}}$ using a frozen visual generator $G_{\phi}$. Code-as-Policy (CAP) decouples structural reasoning from pixel synthesis: a coding MLLM $\mathcal{M}_{\theta}$ computes the target scene state as an executable program, rendering a schematic draft (or draft pair for editing) that guides $G_{\phi}$. 

\subsection{Execution Routes and Adaptive Routing}
\label{sec:method_routing}

Visual synthesis spans both discrete, rule-governed arrangements and continuous, non-rigid transformations. Depending on the task, programmatic drafts offer explicit geometric control, while text plans better leverage the generator's native priors for organic changes. Consequently, CAP defines four candidate execution routes: (i) \emph{2D programmatic drafts} (rendering primitives and layouts via 2D scripts); (ii) \emph{3D programmatic drafts} (rendering primitives under a perspective camera); (iii) \emph{code-computed text states} (\texttt{CAP-Text}), which compute symbolic states via code without rasterization; and (iv) \emph{direct text planning} (\texttt{Text-Plan}), which plans the target state purely in natural language.

We instantiate CAP in two regimes depending on the routing types (implementation details in Appendix~\ref{app:routing_impl}). Under \emph{pre-generation routing}, $\mathcal{M}_{\theta}$ acts as a zero-shot router to select one optimal representation before code generation. Under \emph{post-generation selection} (\texttt{CAP Best-of-$N$}), we execute complementary routes in parallel and rely on a reference-free MLLM to select the final output.

\subsection{Program Synthesis and Verification}
\label{sec:method_synthesis}

Given a programmatic route, $\mathcal{M}_{\theta}$ compiles the reasoning required by $\mathcal{T}$ into an executable program under a unified state-transition formulation.

\rparagraph{Single-Stage Synthesis for Generation.}
Following prior code-guided generation pipelines~\citep{coco,genclaw,cwm}, for from-scratch synthesis ($I_{\text{init}} = \emptyset$), $\mathcal{M}_{\theta}$ directly synthesizes a script that computes the target scene state $z_1$ and renders a single target draft $S_{\text{target}} = \text{Render}(z_1)$.

\rparagraph{Two-Stage Synthesis for Editing.}
For instruction-based editing ($I_{\text{init}} \neq \emptyset$), drawing $S_{\text{target}}$ from scratch entangles complex algorithmic updates (e.g., spatial displacements) with rendering logic, which frequently shifts unedited background elements. To isolate symbolic state reasoning from visual rendering, we decompose the program into \emph{scene reconstruction} and \emph{state transformation}:
\begin{equation}
\begin{aligned}
S_{\text{init}} = \operatorname{Render}(z_0), \qquad
z_1 = \operatorname{Transform}(z_0), \qquad
S_{\text{target}} = \operatorname{Render}(z_1).
\end{aligned}
\label{eq:twostage}
\end{equation}

Here, $\mathcal{M}_{\theta}$ defines the initial scene $z_0$ alongside a shared $\text{Render}(\cdot)$ function to produce $S_{\text{init}}$, and implements $\text{Transform}(\cdot)$ to execute the algorithmic updates on $z_0$. Reusing the identical $\text{Render}(\cdot)$ function strictly anchors unedited primitives in $z_0$ to their original coordinates, localizing edits solely to the task-relevant elements (AST restrictions in Appendix~\ref{app:sandbox}).

\rparagraph{Sandbox Execution and Visual Verification.}
Scripts execute within an isolated sandbox with up to $K$ repair attempts. For programmatic visual drafts, a vision-language critic inspects the rendered outputs, verifying spatial constraints during generation, or comparing the transition $[S_{\text{init}} \to S_{\text{target}}]$ against $I_{\text{init}}$ during editing to catch flawed initial states, incorrect edit logic, or rendering collisions. If verification fails after exhausting the repair attempts, CAP converts the critic’s findings into textual guidance.

\subsection{Draft-Conditioned Generation}
\label{sec:method_conditioning}

Finally, the verified draft and a target description $c_{\text{target}}$ guide the frozen generator $G_{\phi}$. For from-scratch generation, $G_{\phi}$ is conditioned directly on $(S_{\text{target}}, c_{\text{target}})$, synthesizing natural textures while grounded by the draft's layout.
For image editing, conditioning $G_{\phi}$ solely on $(I_{\text{init}}, S_{\text{target}})$~\citep{coco,genclaw} often makes it difficult for a frozen model to disentangle the intended structural edit from the draft's raw schematic style, causing style leakage and drift. 
To establish a structural reference for unedited regions, we additionally incorporate the initial draft $S_{\text{init}}$. Empirically (\S\ref{sec:exp_ablation}), we find that uniting the two drafts into a side-by-side transition panel offers the stable conditioning interface, framing the edit as an in-context visual analogy~\citep{hertzmann2001image,bar2022visual}:
\begin{equation}
    S_{\text{init}} : S_{\text{target}} \quad :: \quad I_{\text{init}} : I_{\text{out}}.
\label{eq:analogy}
\end{equation}
This layout offers two practical advantages. First, it preserves the spatial resolution of the source photograph while balancing the schematic inputs. Second, because unedited primitives remain invariant under the shared renderer, the paired panel guides $G_{\phi}$ to attend to the relative structural change between drafts, minimizing style leakage even without exact pixel-level alignment to $I_{\text{init}}$.

%% file: figs/tex/method.tex
\begin{figure*}[t]
\centering
\includegraphics[width=\textwidth]{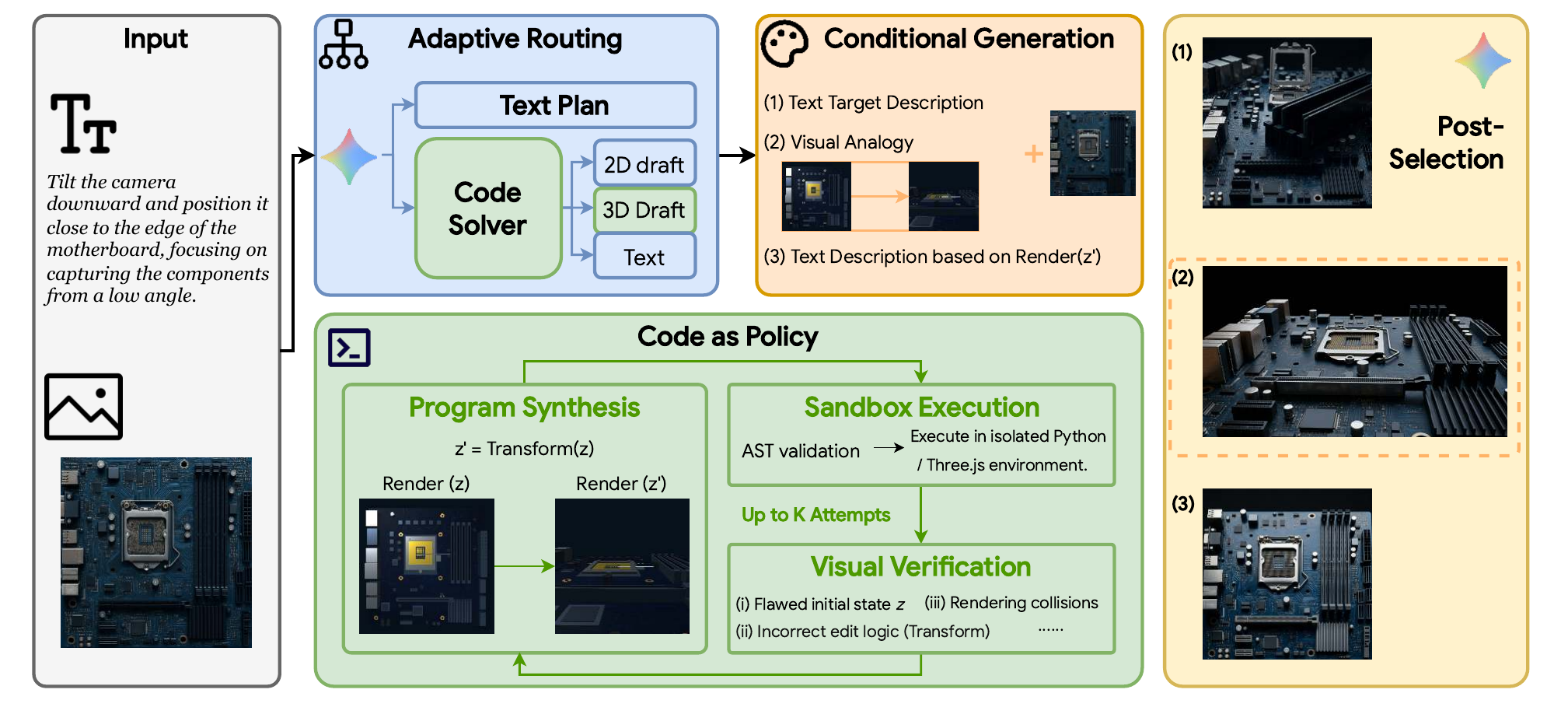}
\caption{\textbf{The Code-as-Policy (CAP) pipeline.} CAP decouples reasoning from pixel synthesis via three stages: adaptive routing across representations, program synthesis with code-space verification, and draft-conditioned generation.}
\label{fig:method}
\end{figure*}

%% file: secs/4_experiments.tex
\section{Experiments}
\label{sec:experiments}

We evaluate the effectiveness, compute efficiency, and architectural components of CAP under a primary configuration (\texttt{Gemini 3.7 Flash} \citep{google2026gemini37flash} as $\mathcal{M}_{\theta}$ and \texttt{Gemini 3.1 Flash-Image} \citep{google2026gemini31flashimage} as $G_{\phi}$) before varying each pipeline role in Section~\ref{sec:scaling_analysis}.

\subsection{Experimental Setup}
\label{sec:exp_setup}

\rparagraph{Benchmarks and Metrics.}
We evaluate CAP across four benchmarks (details in Appendix~\ref{app:eval_protocol}). For from-scratch generation ($I_{\text{init}} = \emptyset$), we use (1)~R2I-Bench~\citep{r2ibench} (10 numerical, symbolic, compositional, and causal categories), reporting the official weighted score (\emph{Score~\%}) and pass rate (\emph{Pass~\%}); and (2)~IGenBench~\citep{igenbench} (30 chart types), reporting overall question accuracy (\emph{Overall~\%}) and strict chart accuracy (\emph{Strict $\text{i\_acc}$~\%}). For instruction-based editing ($I_{\text{init}} \neq \emptyset$), we evaluate on (3)~UniREditBench~\citep{unireditbench} via its three-judge protocol (reasoning, appearance consistency without ground-truth exposure, and visual plausibility) via weighted score (\emph{Score~\%}) and task completion rate (\emph{Comp~\%}); and (4)~RISEBench~\citep{risebench} targeting temporal, causal, spatial, and logical edits, reporting weighted score (\emph{Score~\%}) and strict accuracy (\emph{Strict Acc~\%}).

\rparagraph{Implementation Details.}
In our primary configuration, \texttt{Gemini 3.7 Flash} serves as the reasoner, verifier, and router $\mathcal{M}_{\theta}$, while \texttt{Gemini 3.1 Flash-Image} operates as the frozen generator $G_{\phi}$. 
Programmatic 2D drafts are rendered in a restricted Python sandbox (\texttt{Matplotlib}, \texttt{PIL}, \texttt{CairoSVG}). 
3D drafts are rendered via headless \texttt{Three.js} (\texttt{WebGL}) with a locked perspective camera. 
By default, the reconstruction stage (editing only) allows up to 10 verified attempts and the control-program stage up to 3; if the last control attempt still fails verification, one contract-fallback call converts the critic's findings into rendering guidance. In \S\ref{sec:scaling_frontier} we analyze bounded budgets in which an instance falls back to \texttt{Text-Plan} after $K$ program executions. 
In \S\ref{sec:scaling_analysis} and \S\ref{sec:application}, we further evaluate alternative MLLMs (e.g., \texttt{Claude Opus 5} \citep{anthropic2026opus5}, \texttt{Gemma 4} \citep{team2026gemma}), open-weights image generators (\texttt{Qwen-Image} \citep{wu2025qwenimage}), and an open-weights video generator (\texttt{Wan} \citep{wan2025wan}).

\rparagraph{System Variants and Baselines.}
Methods are grouped by the number of generator calls, $N_{\text{gen}}$. 
At $N_{\text{gen}} = 1$, we compare \texttt{CAP-Route} and its single-route variants (\texttt{CAP-Text}, \texttt{CAP-Draft}) against \texttt{Direct} (naive instruction) and chain-of-thought \texttt{Text-Plan} (enriched target state description). 
For multi-pass regimes ($N_{\text{gen}} \in \{2, 3\}$), \texttt{CAP (Best-of-2)} and \texttt{CAP (Best-of-3)} utilize a reference-free VLM selector over the candidate routes. 
We contrast these against sequential pixel reflection (\texttt{Pixel Re-Edit}, \texttt{Pixel Re-Sample}~\citep{unireason}) and three-pass parallel text sampling (\texttt{Best-of-3 Text-Plan}) under the same selector.

\begin{table*}[t]
\centering
\caption{\textbf{Comparison across four image generation and editing benchmarks.} Methods are grouped by the number of pixel generator calls ($N_{\text{gen}}$). Best results within each tier are in \textbf{bold}.}
\label{tab:main_results}
\resizebox{\textwidth}{!}{%
\begin{tabular}{l c cc cc cc cc cc}
\toprule
& & \multicolumn{4}{c}{\textbf{Image Generation ($I_{\text{init}} = \emptyset$)}} & \multicolumn{4}{c}{\textbf{Image Editing ($I_{\text{init}} \neq \emptyset$)}} & \multicolumn{2}{c}{\textbf{Macro Average}} \\
\cmidrule(lr){3-6} \cmidrule(lr){7-10} \cmidrule(lr){11-12}
& & \multicolumn{2}{c}{\textbf{R2I-Bench}} & \multicolumn{2}{c}{\textbf{IGenBench}} & \multicolumn{2}{c}{\textbf{UniREditBench}} & \multicolumn{2}{c}{\textbf{RISEBench}} & \multicolumn{2}{c}{\textbf{All 4 Suites}} \\
\textbf{Method} & $N_{\text{gen}}$ & Score & Pass & Overall & $\text{i\_acc}$ & Score & Comp & Score & Strict Acc & Score & Strict \\
\midrule
\multicolumn{12}{l}{\emph{Single-Pass Generation ($N_{\text{gen}} = 1$)}} \\
Direct & 1 & 83.59 & 84.55 & 88.05 & 31.02 & 74.36 & 48.23 & 77.16 & 56.09 & 80.79 & 54.97 \\
Text-Plan & 1 & 86.98 & 88.12 & 86.79 & 28.38 & 82.13 & 62.82 & 86.84 & 71.23 & 85.69 & 62.64 \\
\textbf{CAP-Route} & 1 & \textbf{90.24} & \textbf{91.56} & \textbf{90.41} & \textbf{44.92} & \textbf{84.42} & \textbf{68.48} & \textbf{88.66} & \textbf{74.09} & \textbf{88.43} & \textbf{69.76} \\
\midrule
\multicolumn{12}{l}{\emph{Multi-Pass Generation ($N_{\text{gen}} \in \{2, 3\}$)}} \\
Pixel Re-Edit \emph{(Sequential)} & 2 & 91.85 & 93.27 & 91.31 & 42.11 & 87.00 & 73.11 & 88.17 & 71.11 & 89.58 & 69.90 \\
Pixel Re-Sample \emph{(Sequential)} & 2 & 92.59 & 93.92 & 91.18 & 40.46 & 87.12 & 73.11 & 89.15 & 71.03 & 90.01 & 69.63 \\
Best-of-3 Text-Plan \emph{(Parallel)} & 3 & 92.32 & 93.59 & 91.41 & 40.00 & 88.06 & 73.81 & 89.65 & 75.21 & 90.36 & 70.65 \\
\textbf{CAP (Best-of-2)} & 2 & 94.25 & 95.55 & \textbf{92.04} & \textbf{45.57} & 89.21 & 77.77 & 90.82 & 76.94 & 91.58 & 73.96 \\
\textbf{CAP (Best-of-3)} & 3 & \textbf{94.80} & \textbf{96.09} & 91.99 & 44.92 & \textbf{90.60} & \textbf{79.99} & \textbf{91.05} & \textbf{77.50} & \textbf{92.11} & \textbf{74.63} \\
\bottomrule
\end{tabular}%
}
\end{table*}

\input{figs/tex/pareto}

\subsection{Main Results}
\label{sec:exp_main}

Table~\ref{tab:main_results} reports the main quantitative comparison across benchmarks, Figure~\ref{fig:pareto_frontier} plots the compute-accuracy frontier, and Figure~\ref{fig:qualitative} provides qualitative examples. 
Oracle upper bounds and per-category breakdowns are deferred to Appendices~\ref{app:oracles} and \ref{app:breakdowns}.

\rparagraph{Single-Pass and Multi-Pass Performance.}
Under a single-pass budget ($N_{\text{gen}} = 1$), \texttt{CAP-Route} outperforms both \texttt{Direct} generation and \texttt{Text-Plan} across all four benchmarks, improving macro-average strict accuracy by 7.12 percentage points over \texttt{Text-Plan}. 
The gains are most pronounced in regimes where prose descriptions struggle to specify exact quantitative proportions or multi-step spatial transitions, where programmatic layouts substantially lift strict accuracy compared to text-only planning. 
When shifting to multi-pass budgets, executing combined text and visual draft routes in \texttt{CAP (Best-of-2)} surpasses sequential pixel reflection baselines and three-pass \texttt{Best-of-3 Text-Plan}, despite requiring fewer generator calls than the latter. 
Because independent text-only plans share correlated reasoning errors with the same control format, even a ground-truth oracle over three \texttt{Text-Plan} samples trails the \texttt{CAP (Best-of-3)} selector on R2I-Bench and UniREditBench. Qualitative examples are shown in Figure \ref{fig:image_gen_cases} and \ref{fig:image_edit_cases}.

\rparagraph{Compute-Accuracy Efficiency.}
Figure~\ref{fig:pareto_frontier} compares strict accuracy with estimated per-instance inference cost using the prices in Appendix~\ref{app:latency}; Appendix Figure~\ref{fig:app_pareto_full} also shows the Score metrics.
\texttt{CAP-Route} calls the image generator once, whereas \texttt{Pixel Re-Edit} generates a new image after a failed inspection (Appendix Table~\ref{tab:app_latency}). 
The estimated cost gap is wider on IGenBench and UniREditBench, where \texttt{Pixel Re-Edit} averages 2.09 and 1.69 generator calls per instance, respectively. 
On R2I-Bench and RISEBench, it averages only 1.35 and 1.31 calls, leaving less generator cost to offset CAP's code synthesis and verification. 
Furthermore, avoiding sequential diffusion passes helps to prevent the cumulative background drift caused by repeatedly re-encoding edited images.

\input{figs/tex/qualitative}

\begin{table*}[t]
\centering
\caption{\textbf{Ablation of CAP execution routes and routing policies.} Cells report \emph{Score~\% / Strict~\%}; the rightmost column lists the programmatic route share (\texttt{CAP-Text} + \texttt{CAP-Draft}) in \texttt{CAP (Best-of-3)}.}
\label{tab:route_ablation}
\resizebox{\textwidth}{!}{%
\begin{tabular}{l cccc c c}
\toprule
& \multicolumn{4}{c}{\textbf{Single-Pass Execution Routes \& Pre-Routing ($N_{\text{gen}} = 1$)}} & \textbf{Multi-Pass} & \textbf{Selection} \\
\cmidrule(lr){2-5} \cmidrule(lr){6-6} \cmidrule(lr){7-7}
& \textbf{Text-Plan} & \textbf{CAP-Text} & \textbf{CAP-Draft} & \textbf{CAP-Route} & \textbf{CAP (Best-of-3)} & \textbf{Code Route} \\
\textbf{Benchmark} & \emph{(No Code)} & \emph{(Code State Only)} & \emph{(2D Visual Draft)} & \emph{(Adaptive 2D/3D/Text)} & \emph{($N_{\text{gen}} = 3$)} & \textbf{Share (\%)} \\
\midrule
R2I-Bench & 86.98 / 88.12 & 81.07 / 82.16 & \textbf{91.22} / \textbf{92.54} & 90.24 / 91.56 & \textbf{94.80} / \textbf{96.09} & 55.1\% \\
IGenBench & 86.79 / 28.38 & 82.59 / 21.71 & 90.00 / 44.37 & \textbf{90.41} / \textbf{44.92} & \textbf{91.99} / \textbf{44.92} & 63.9\% \\
UniREditBench & 82.13 / 62.82 & 84.01 / 65.96 & 83.69 / 68.18 & \textbf{84.42} / \textbf{68.48} & \textbf{90.60} / \textbf{79.99} & 68.7\% \\
RISEBench & 86.84 / 71.23 & 85.53 / 67.50 & 87.00 / 65.17 & \textbf{88.66} / \textbf{74.09} & \textbf{91.05} / \textbf{77.50} & 61.7\% \\
\midrule
\textbf{Macro Average} & 85.69 / 62.64 & 83.30 / 59.33 & 87.98 / 67.57 & \textbf{88.43} / \textbf{69.76} & \textbf{92.11} / \textbf{74.63} & 62.4\% \\
\bottomrule
\end{tabular}%
}
\end{table*}

\subsection{Ablation of Execution Routes, Task Regimes, and Conditioning Layouts}
\label{sec:exp_ablation}

We isolate the contributions of symbolic state computation versus visual draft rendering (Table~\ref{tab:route_ablation} and Appendix Table~\ref{tab:app_subtask_3d}(a)), routing across 2D and 3D representations (Table~\ref{tab:subtask_3d_ablation}), and before-and-after draft conditioning (Table~\ref{tab:conditioning_ablation}).

\rparagraph{Symbolic State Computation and Visual Draft Rendering.}
Comparing \texttt{Text-Plan}, \texttt{CAP-Text} and \texttt{CAP-Draft} separates symbolic Python state computation from visual layout conditioning. 
On discrete board transitions like Sokoban, \texttt{CAP-Text} jumps from 56.9\% to 76.1\% over \texttt{Text-Plan} without using any sketch as input (Table~\ref{tab:app_subtask_3d}(a)), showing that a Python solver avoids token-space state reasoning errors. 
However, for more complex spatial planning or exact proportions (e.g., Maze or IGenBench), translating text instructions into the intended visual structure remains challenging for \(G_{\phi}\). Providing a visual draft reduces this ambiguity, improving Maze from 67.7\% to 82.4\% (Table~\ref{tab:app_subtask_3d}(a)) and IGenBench strict accuracy from 21.71\% to 44.37\% (Table~\ref{tab:route_ablation}).

\begin{wraptable}[8]{r}{0.44\textwidth}
\vspace{-5mm}
\centering
\caption{\textbf{Sample-matched 2D vs.\ 3D drafts on 3D edits} (full breakdown in Appendix Table~\ref{tab:app_subtask_3d}).}
\label{tab:subtask_3d_ablation}
\vspace{-1.5mm}
\resizebox{0.44\textwidth}{!}{%
\begin{tabular}{l l cc}
\toprule
\textbf{3D-Routed Subset} & \textbf{Metric} & \textbf{2D Draft} & \textbf{3D Draft} \\
\midrule
\multirow{2}{*}{RISE Spatial ($N=59$)} & Score (\%) & 80.60 & \textbf{87.75} \\
 & Cons.\ (1--5) & 4.10 & \textbf{4.69} \\
\midrule
\multirow{2}{*}{UniREdit View.\ ($N=89$)} & Score (\%) & 77.27 & \textbf{79.83} \\
 & Comp.\ (\%) & 53.93 & \textbf{59.55} \\
\bottomrule
\end{tabular}%
}
\vspace{-3mm}
\end{wraptable}

\rparagraph{Task Regimes and 2D vs.\ 3D Representations.}
Table~\ref{tab:route_ablation} and Appendix Table~\ref{tab:app_subtask_3d} also show when adaptive routing helps. On from-scratch R2I-Bench, where no source photo constrains the background, always rendering a 2D draft (\texttt{CAP-Draft}) achieves the highest single-pass score (91.22\%; Table~\ref{tab:route_ablation}). On editing, however, forcing 2D sketches onto every prompt over-constrains organic edits like \texttt{Pose Adjustment} (83.3\% vs.\ 88.4\% with \texttt{CAP-Text}; Appendix Table~\ref{tab:app_subtask_3d}(a)), dropping RISEBench strict accuracy to 65.17\% versus 74.09\% under \texttt{CAP-Route} (Table~\ref{tab:route_ablation}). Moreover, for 3D spatial edits (Table~\ref{tab:subtask_3d_ablation}), perspective \texttt{Three.js} renders reduce projection distortion over planar \texttt{Matplotlib} sketches, lifting \texttt{RISE Spatial} from 80.60\% to 87.75\% (\S\ref{sec:scaling_mllm}).

\Needspace{8\baselineskip}
\begin{wraptable}[8]{r}{0.48\textwidth}
\centering
\caption{\textbf{Conditioning layouts on UniREditBench} (full details in Appendix Table~\ref{tab:app_conditioning}).}
\label{tab:conditioning_ablation}
\vspace{-1.5mm}
\resizebox{0.48\textwidth}{!}{%
\begin{tabular}{l c c c}
\toprule
\textbf{Conditioning Strategy} & \textbf{Subset ($410$)} & \textbf{All ($897$)} & \textbf{Win Rate} \\
\midrule
Target-Draft Only & 62.80 & 78.62 & --- \\
$2\times 2$ Spatial Grid & 59.99 & --- & 44.2\% \\
Sequential 3-Image & 87.47 & 89.88 & 84.6\% \\
\textbf{Before-and-After (Ours)} & \textbf{88.35} & \textbf{90.30} & \textbf{87.1\%} \\
\bottomrule
\end{tabular}%
}
\vspace{-3mm}
\end{wraptable}

\rparagraph{Before-and-After Draft Conditioning.}
Table~\ref{tab:conditioning_ablation} compares conditioning layouts on UniREditBench across all 897 draft-routed instances and the 410-instance subset where single-sketch conditioning trails \texttt{Text-Plan} as preliminary experiments. 
Passing $(I_{\text{init}}, S_{\text{target}})$ alone (Target-Draft Only~\citep{coco,genclaw}) scores only 62.80\% on this subset: without $S_{\text{init}}$ to anchor unedited regions, $G_{\phi}$ leaks flat sketch colors into the output. 
Including $S_{\text{init}}$ via a $2\times 2$ grid halves spatial resolution (59.99\%), while passing $S_{\text{init}}, S_{\text{target}}, I_{\text{init}}$ as three separate images restores reasoning (87.47\%) but slightly hurts consistency due to the 2:1 schematic-to-photo ratio. 
Pairing horizontal $[S_{\text{init}} \to S_{\text{target}}]$ with full-resolution $I_{\text{init}}$ performs best on both the subset and overall (90.30\%).

%% file: figs/tex/pareto.tex
\begin{figure*}[t]
\centering
\includegraphics[width=\textwidth]{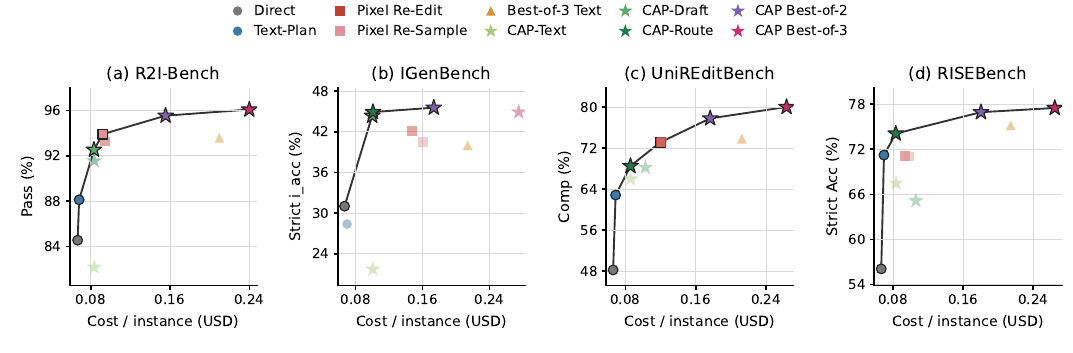}
\caption{\textbf{Compute-accuracy Pareto frontier across all four benchmarks.} Estimated per-instance inference cost (USD, excluding thinking tokens (Appendix~\ref{app:latency})) vs.\ accuracy on (a)~R2I-Bench (\emph{Score~\%}), (b)~IGenBench (\emph{Strict $\text{i\_acc}$~\%}), (c)~UniREditBench (\emph{Score~\%}), and (d)~RISEBench (\emph{Strict Acc~\%}). }
\label{fig:pareto_frontier}
\end{figure*}

%% file: figs/tex/qualitative.tex
\begin{figure*}[t]
\centering
\includegraphics[width=\textwidth]{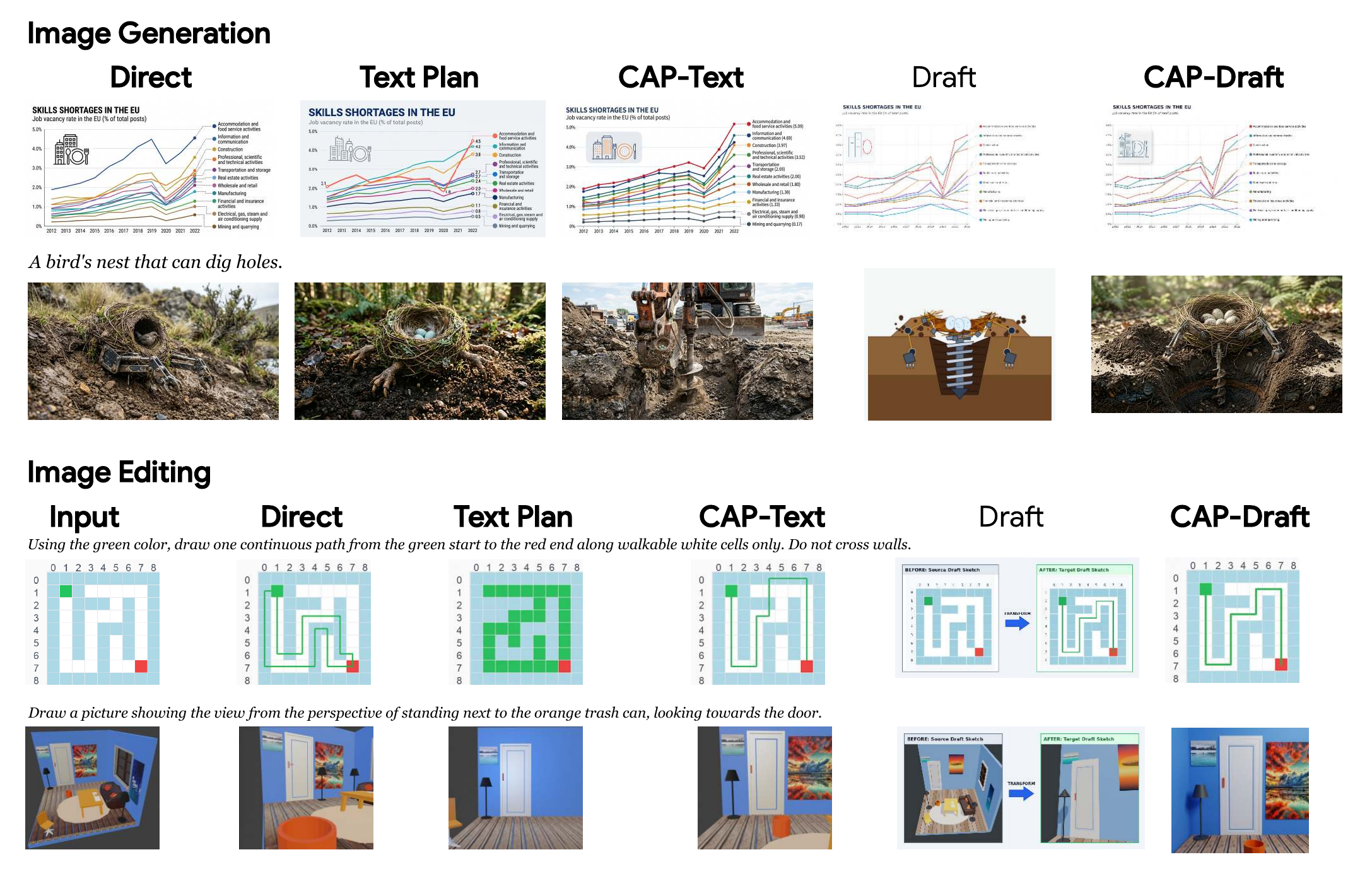}
\caption{\textbf{Qualitative comparison across image generation and editing tasks.} Conditioning on a single target draft during editing leaks wireframe styles into the output, whereas two-stage synthesis with before-and-after conditioning transfers only the structural edit while preserving backgrounds.}
\label{fig:qualitative}
\end{figure*}

%% file: secs/5_discussion.tex
\section{Analysis over Capabilities and Bottlenecks}
\label{sec:scaling_analysis}

Having validated CAP under a fixed primary configuration (\S\ref{sec:experiments}), we now isolate each module to diagnose mechanistic bottlenecks across four functional roles: the coding reasoner (\S\ref{sec:scaling_mllm}), the visual critic (\S\ref{sec:scaling_verifier}), the iterative refiner (\S\ref{sec:scaling_frontier}), and the visual generator (\S\ref{sec:scaling_gen}), with qualitative examples in Figure \ref{fig:negative_cases}.
Similar findings are also observed with coding harness (Appendix \ref{app:agentic_harness}). 

\begin{table*}[t]
\centering
\caption{\textbf{Scaling the coding reasoner $\mathcal{M}_{\theta}$ under a fixed verifier/router (\texttt{Gemini 3.7 Flash}) and generator (\texttt{Gemini 3.1 Flash-Image}).} \texttt{Gemma 4} and \texttt{Gemini 3.7 Flash} use full splits; \texttt{Claude Opus 5} uses full IGenBench and $N=1,000$ R2I/UniREdit subsets (App. Tables~\ref{tab:app_ast_adherence},  \ref{tab:app_router_modes}).}
\label{tab:mllm_scaling}
\resizebox{\textwidth}{!}{%
\begin{tabular}{l l c cc cc cc cc}
\toprule
& & & \multicolumn{2}{c}{\textbf{R2I-Bench}} & \multicolumn{2}{c}{\textbf{IGenBench}} & \multicolumn{2}{c}{\textbf{UniREditBench}} & \multicolumn{2}{c}{\textbf{Macro Average}} \\
\cmidrule(lr){4-5} \cmidrule(lr){6-7} \cmidrule(lr){8-9} \cmidrule(lr){10-11}
\textbf{Coding MLLM $\mathcal{M}_{\theta}$} & \textbf{Method} & $N_{\text{gen}}$ & Score & Pass & Overall & $\text{i\_acc}$ & Score & Comp & Score & Strict \\
\midrule
\multicolumn{11}{l}{\emph{Open-Weights MLLMs}} \\
\multirow{2}{*}{Gemma 4 26B-A4B} & Text-Plan & 1 & 81.46 & 82.59 & 85.88 & 27.87 & 73.86 & 47.48 & 80.40 & 52.65 \\
& \textbf{CAP-Route} & 1 & \textbf{83.70} & \textbf{84.94} & \textbf{87.42} & \textbf{31.91} & \textbf{79.69} & \textbf{56.94} & \textbf{83.60} & \textbf{57.93} \\
\cmidrule(lr){1-11}
\multirow{2}{*}{Gemma 4 31B} & Text-Plan & 1 & 83.85 & 85.00 & 85.66 & 28.20 & 75.88 & 51.17 & 81.80 & 54.79 \\
& \textbf{CAP-Route} & 1 & \textbf{85.48} & \textbf{86.70} & \textbf{88.13} & \textbf{37.09} & \textbf{80.06} & \textbf{58.43} & \textbf{84.56} & \textbf{60.74} \\
\midrule
\multicolumn{11}{l}{\emph{Proprietary Frontier MLLMs}} \\
\multirow{4}{*}{Gemini 3.7 Flash} & Text-Plan & 1 & 86.98 & 88.12 & 86.79 & 28.38 & 82.13 & 62.82 & 85.30 & 59.77 \\
& \textbf{CAP-Route} & 1 & 90.24 & 91.56 & 90.41 & 44.92 & 84.42 & 68.48 & 88.36 & 68.32 \\
& \textbf{CAP (Best-of-2)} & 2 & 94.25 & 95.55 & \textbf{92.04} & \textbf{45.57} & 89.21 & 77.77 & 91.83 & 72.96 \\
& \textbf{CAP (Best-of-3)} & 3 & \textbf{94.80} & \textbf{96.09} & 91.99 & 44.92 & \textbf{90.60} & \textbf{79.99} & \textbf{92.46} & \textbf{73.67} \\
\cmidrule(lr){1-11}
\multirow{4}{*}{Claude Opus 5} & Text-Plan & 1 & 92.03 & 93.89 & 90.15 & 36.72 & 83.70 & 65.66 & 88.63 & 65.42 \\
& \textbf{CAP-Route} & 1 & 93.31 & 95.20 & 93.76 & 53.44 & 84.25 & 67.00 & 90.44 & 71.88 \\
& \textbf{CAP (Best-of-2)} & 2 & 95.99 & 97.80 & 93.97 & 54.43 & 88.25 & 74.30 & 92.74 & 75.51 \\
& \textbf{CAP (Best-of-3)} & 3 & \textbf{96.33} & \textbf{98.20} & \textbf{94.81} & \textbf{59.02} & \textbf{88.57} & \textbf{75.30} & \textbf{93.24} & \textbf{77.51} \\
\bottomrule
\end{tabular}%
}
\end{table*}

\subsection{The Coding Reasoner: Scaling and Spatial Grounding}
\label{sec:scaling_mllm}

\rparagraph{Stronger visual coding directly improves downstream generation.}
Scaling the coding reasoner $\mathcal{M}_{\theta}$ under a fixed verifier and visual generator isolates the impact of coding capabilities (Table~\ref{tab:mllm_scaling}). Across all evaluated backbones, offloading state computation to executable code (\texttt{CAP-Route}) increases macro-average strict accuracy by 5.28 to 8.55 points over \texttt{Text-Plan}. As the reasoning model scales from 4B active parameters (\texttt{Gemma 4 26B-A4B}) to a frontier model (\texttt{Claude Opus 5}), the verified draft pass rate on UniREditBench rises from 52.7\% to 82.0\% (Appendix Table~\ref{tab:app_ast_adherence}), driving single-pass strict accuracy from 57.93\% to 71.88\%.

\rparagraph{Coding MLLMs struggle with spatial grounding and aesthetic quality.}
Despite achieving zero AST syntax violations (Appendix Table~\ref{tab:app_ast_adherence}), coding MLLMs lack the visual-to-code grounding necessary to reliably translate spatial constraints into numerical coordinates. 
Because standard graphics libraries lack built-in collision constraints, 39.0\% of UniREditBench drafts and 78.0\% of IGenBench drafts from \texttt{Gemma 4 31B} fail verification due to scale distortion, object interpenetration, or floating geometries. 
Consequently, on tasks requiring precise spatial de-rendering such as 3D Reconstruction (Appendix Table~\ref{tab:app_uniredit_categories}), unrouted 2D drafts underperform \texttt{Text-Plan} (67.8\% vs.\ 73.3\%).
Beyond spatial inaccuracies, reference-free draft generation also suffers from low aesthetic quality.
As illustrated in Figure~\ref{fig:image_gen_cases}, programmatic drafts often exhibit oversimplified geometry and crude compositions, especially in diagram generation and layout design.

\rparagraph{3D primitives fix planar distortion on rigid scenes but underfit articulated meshes.}
This spatial grounding gap is particularly severe for 3D geometric edits, where 2D \texttt{Matplotlib} scripts approximate out-of-plane rotations using distorted affine shifts (Table~\ref{tab:subtask_3d_ablation}). Upgrading the canvas to a 3D \texttt{Three.js} perspective camera alleviates this planar distortion on rigid scenes, lifting the RISEBench spatial score from 80.60\% to 87.75\%. However, while \texttt{3D Draft} improves viewpoint changes over \texttt{2D Draft} on UniREditBench (77.27\% to 79.83\%), both remain inferior to \texttt{Text-Plan} (85.17\%).
This suggests that while 3D primitives provide better geometric control over perspective changes, their simplified representations may fail to capture the articulated structures of real-world objects.

\subsection{The Visual Critic: Miscalibrated Spatial Judgment}
\label{sec:scaling_verifier}

\begin{wraptable}[9]{r}{0.50\textwidth}
\vspace{-4mm}
\centering
\caption{\textbf{Visual verification and routing ($N_{\text{gen}} = 1$).} Full sub-metrics in Appendix Table~\ref{tab:app_verifier_calibration}.}
\label{tab:verifier_calibration}
\vspace{-1.5mm}
\resizebox{0.50\textwidth}{!}{%
\begin{tabular}{l l c c c}
\toprule
& & \textbf{Draft Pass \%} & \textbf{IGen} & \textbf{UniREdit} \\
\textbf{Coding MLLM} & \textbf{Verifier \& Router} & \emph{(IGen / UniREdit)} & $\text{i\_acc}$ & Score \\
\midrule
\multirow{2}{*}{Gemma 4 31B} & Self & 94.0\% / 95.0\% & 24.00 & 80.22 \\
& \textbf{Gemini 3.7 Flash} & 22.0\% / 61.0\% & \textbf{32.32} & \textbf{81.40} \\
\midrule
\multirow{4}{*}{Claude Opus 5} & None \emph{(Text-Plan)} & 0.0\% / 0.0\% & 36.72 & 83.70 \\
& None \emph{(CAP-Draft)} & 100.0\% / 100.0\% & \textbf{55.08} & 82.37 \\
& Self & 42.8\% / 61.3\% & 51.80 & 83.19 \\
& \textbf{Gemini 3.7 Flash} & 71.9\% / 47.4\% & 53.44 & \textbf{84.25} \\
\bottomrule
\end{tabular}%
}
\vspace{-3mm}
\end{wraptable}

\rparagraph{Code generation skill is decoupled from visual critic calibration.}
Comparing self-verification against a fixed critic demonstrates that coding proficiency remains decoupled from visual critic calibration (Table~\ref{tab:verifier_calibration}; full sub-metrics in Appendix Table~\ref{tab:app_verifier_calibration}). 
Smaller models like \texttt{Gemma 4 31B} are overly lenient self-critics, accepting up to 95.0\% of their own drafts despite layout collisions. 
Introducing \texttt{Gemini 3.7 Flash} as the critic filters these defects, lifting IGenBench strict accuracy from 24.00\% to 32.32\%. 
Conversely, while \texttt{Claude Opus 5} writes the strongest chart code (55.08\% \texttt{CAP-Draft} accuracy), it acts as an overly conservative self-critic: it rejects 57.2\% of its own valid charts as visually rudimentary and over-routes natural images to 2D sketches, both of which are improved by using \texttt{Gemini 3.7 Flash} as the verifier and router.
These findings expose the fragility of VLM-based visual verification: critics can be either overly permissive or excessively conservative, with their judgments sensitive to the model backbone and visual characteristics of the drafts.

\input{figs/tex/verification_accuracy}

\subsection{The Iterative Refiner: Code-Edit World Modeling and Local Dead Loops}
\label{sec:scaling_frontier}

\rparagraph{Lacking a code-edit world model causes magnitude oscillation.}
Iterative refinement requires predicting the updated visual state from a candidate code edit. Without this robust code-edit world model, performance degrades rapidly: on UniREditBench code routes (\texttt{Gemini 3.7 Flash}), first-attempt successes achieve an 85.81\% score, but this drops to 68.36\% after $\ge 3$ repair attempts. Because the refiner cannot reliably judge the visual magnitude of parameter changes, it oscillates between minor scalar nudges that fail to resolve overlaps, and full-script rewrites that corrupt the global layout and reduce appearance consistency from 4.59 to 4.30.

\rparagraph{Refinement beyond three executions traps tasks in local dead loops.}
Tracking execution budgets reveals that refinement beyond three attempts traps the tasks in local dead loops (Figure~\ref{fig:verification_budget}). While instances finishing within $\le 2$ executions consistently outperform \texttt{Text-Plan}, the long tail of instances exceeding three executions inflates UniREditBench latency by $8.3\times$ and drops spatial accuracy below the \texttt{Text-Plan} baseline (69.7\% vs.\ 74.5\%). Extended refinement only benefits rigid \texttt{Three.js} spatial reasoning in RISEBench; practically, capping 2D verification at $K \le 3$ with a text-fallback cuts average inference latency by 19\% without sacrificing overall performance.

\subsection{The Visual Generator: Schematic Grounding in Open-Weights Models}
\label{sec:scaling_gen}

\begin{wraptable}{r}{0.50\textwidth}
\vspace{-4mm}
\centering
\caption{\textbf{Open-weights \texttt{Qwen-Image} generators ($N = 5,973$).} Full metrics in Appendix Table~\ref{tab:app_qwen_full}.}
\label{tab:qwen_generalization}
\vspace{-1.5mm}
\resizebox{0.50\textwidth}{!}{%
\begin{tabular}{l c ccc c}
\toprule
\textbf{Method / Route} & $N_{\text{gen}}$ & \textbf{R2I} & \textbf{IGen} & \textbf{UniREdit} & \textbf{Macro} \\
\midrule
Direct & 1 & 38.81 & 41.44 & 34.47 & 38.24 \\
Text-Plan & 1 & 74.15 & 44.70 & 42.46 & \textbf{53.77} \\
CAP-Text & 1 & 63.09 & 44.53 & \textbf{43.71} & 50.44 \\
CAP-Draft & 1 & \textbf{75.17} & \textbf{58.67} & 25.57 & 53.14 \\
\midrule
Best-of-3 Text & 3 & 78.17 & 48.33 & 43.03 & 56.51 \\
\emph{Best-of-3 Text (Oracle)} & 3 & \emph{80.08} & \emph{52.67} & \emph{45.74} & \emph{59.50} \\
\textbf{CAP (Best-of-3, Ours)} & 3 & \textbf{84.96} & \textbf{60.10} & \textbf{47.09} & \textbf{64.05} \\
\bottomrule
\end{tabular}%
}
\end{wraptable}

\rparagraph{Open-weights editors lack zero-shot priors to disentangle schematic drafts.}
Replacing the frontier visual generator with open-weights models exposes a critical lack of zero-shot schematic grounding (Table~\ref{tab:qwen_generalization}; full sub-metrics and oracle bounds in Appendix Table~\ref{tab:app_qwen_full}, examples in Figure \ref{fig:qwen_image}). In from-scratch generation, where noise-injected conditioning is a native diffusion prior, \texttt{CAP-Draft} lifts IGenBench accuracy from 44.70\% to 58.67\% using \texttt{Qwen-Image}. However, applying \texttt{CAP-Draft} to natural-image editing with \texttt{Qwen-Image-Edit} collapses the score to 25.57\%; the model cannot disentangle the provided layout panels, hallucinating flat wireframe colors directly onto photographs. Consequently, standard edit tasks must conditionally route to symbolic \texttt{CAP-Text} (43.71\%).

\rparagraph{Multi-route selection and trajectory distillation help to bridge missing generator priors.}
Because open-weights generators require \texttt{CAP-Text} for natural images but still depend on \texttt{CAP-Draft} for structural tasks like charts and mazes, parallel multi-route selection (\texttt{CAP Best-of-3}) becomes essential. This routing strategy lifts the macro-average score to 64.05\%, surpassing the \texttt{Text-Plan} ground-truth oracle across all three benchmarks. This empirical schematic grounding gap of open-weight visual generator directly motivates our downstream application (\S\ref{sec:application}), demonstrating how caption-free trajectory distillation teaches video generators to interpret programmatic drafts when open-sourced models struggle to read drafts.

%% file: figs/tex/verification_accuracy.tex
\begin{figure*}[t]
\centering
\includegraphics[width=\textwidth]{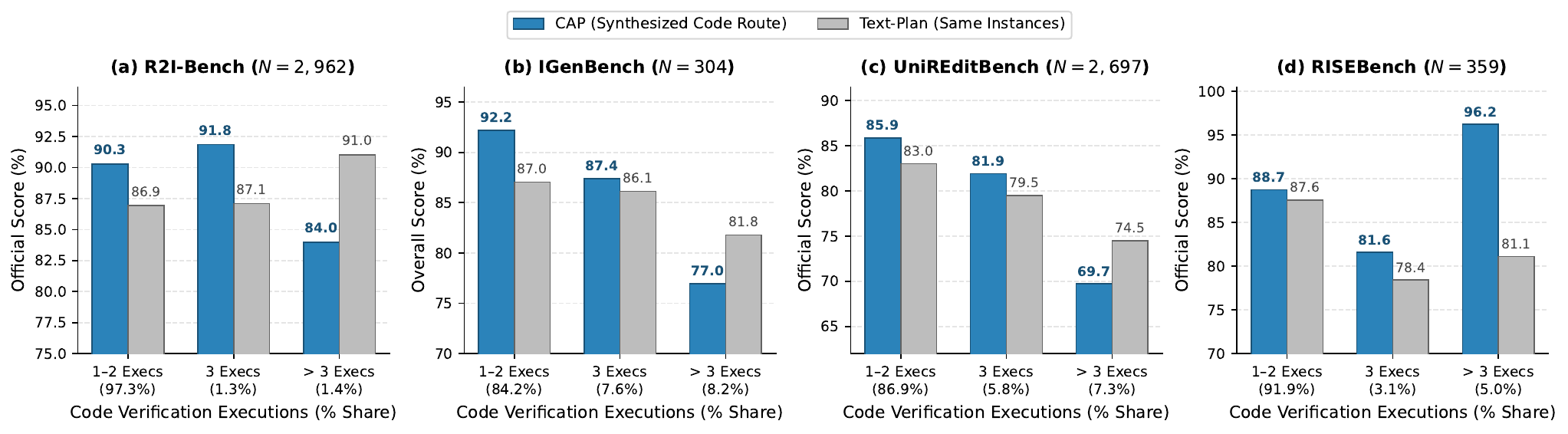}
\caption{\textbf{Downstream accuracy stratified by sandbox verification executions ($\le 2$, $3$, and $>3$).} X-axis labels show the instance share per bucket vs.\ \texttt{Text-Plan} on the same prompts. Instances finishing in $\le 3$ executions beat \texttt{Text-Plan}, whereas $>3$ retries often show worse performance.}
\label{fig:verification_budget}
\end{figure*}

%% file: secs/6_application.tex
\section{Extending CAP to Embodied Video Generation}
\label{sec:application}

\begin{table}[t]
\centering
\caption{\textbf{Embodied video generation.} ReVidgen normalized scores (raw 1--5 scores in parentheses) and \texttt{RoVid-X} motion correlation; higher is better. See Appendix Table~\ref{tab:app_video} for aspect scores and draft ablations.}
\label{tab:embodied_video}
\small
\setlength{\tabcolsep}{5pt}
\begin{tabular}{@{}l l ccc@{}}
\toprule
\textbf{Method} & \textbf{Conditioning} & \shortstack{\textbf{RoVid-X}\\\textbf{Norm (Raw)} $\uparrow$} & \shortstack{\textbf{Motion}\\$\rho_{\mathrm{motion}}\uparrow$} & \shortstack{\textbf{R-Bench}\\\textbf{Norm (Raw)} $\uparrow$} \\
\midrule
\multicolumn{5}{@{}l}{\emph{Wan2.1-VACE-14B}} \\
Base model & $F_0$ + text & 0.156 (1.63) & 0.100 & 0.056 (1.22) \\
No-draft fine-tune & $F_0$ + text & 0.305 (2.22) & 0.191 & 0.097 (1.39) \\
\textbf{Draft fine-tune (ours)} & $F_0$ + text + draft & \textbf{0.618 (3.47)} & \textbf{0.507} & \textbf{0.247 (1.99)} \\
\midrule
\emph{Gemini Omni 1.1 Flash I2V} & \emph{$F_0$ + text} & \emph{0.720 (3.88)} & \emph{0.346} & \emph{0.682 (3.73)} \\
\emph{Reference video} & \emph{Ground truth} & \emph{0.745 (3.98)} & \emph{1.000} & \emph{---} \\
\bottomrule
\end{tabular}
\end{table}

\vspace{-4mm}
\rparagraph{Reversing CAP yields verified motion drafts from robot videos.}
For embodied video generation~\citep{du2023learning,videococo,cwm}, we run CAP in reverse: given a \texttt{RoVid-X} clip and its initial frame $F_0$, the coding MLLM writes a time-parameterized Python program $S(t)$ that renders the end-effector trajectory, gripper state, and object motion. Video drafts must also preserve the timing of these events. We heuristically check each rendered draft for camera stability, active motion, and optical-flow-based motion alignment before a final visual alignment check. This inverse use of CAP produces 3,000 verified draft-video pairs without text annotations (Appendix~\ref{app:video_prelim}). To teach the generator to follow schematic motion while retaining appearance, we put $F_0$ in VACE's inactive stream at $t=0$ and 4~FPS draft keyframes in its reactive stream for later frames.

\vspace{-2mm}
\rparagraph{Draft-conditioned fine-tuning improves motion and task fidelity.}
We fine-tune \texttt{Wan2.1-VACE-14B} on the 3,000 pairs and evaluate on 100 held-out \texttt{RoVid-X} clips and 100 out-of-distribution \texttt{R-Bench} episodes (Table~\ref{tab:embodied_video}). 
Compared with fine-tuning the same model on the same videos without drafts, draft conditioning raises the normalized score from 0.305 to 0.618 on \texttt{RoVid-X} and from 0.097 to 0.247 on \texttt{R-Bench}, while improving motion correlation from 0.191 to 0.507. Qualitatively, the no-draft baseline often produces little manipulator motion, whereas directly conditioning the untuned base model on drafts can cause schematic draft colors to leak into the generated video. Draft-conditioned fine-tuning substantially mitigates both failures. Nevertheless, it remains below \texttt{Gemini Omni 1.1 Flash} on \texttt{R-Bench} (0.247 vs.\ 0.682). One outstanding failure mode is that draft videos may not preserve the robot's exact starting pose as in the initial frame ($F_0$), creating a mismatch in the robot's appearance and poses (Table~\ref{tab:app_video}).
The examples are shown in Figure \ref{fig:video_gen}.

%% file: secs/2_related_work.tex
\section{Related Work}
\label{sec:related}

\rparagraph{Reasoning-Driven Image Generation and Editing.}
Diffusion and autoregressive generators produce high-fidelity images~\citep{rombach2022high,esser2024scaling,brooks2023instructpix2pix,wu2025qwenimage}, but benchmarks expose persistent errors in multi-step state tracking, logical constraints, and quantitative proportions~\citep{risebench,unireditbench,r2ibench,igenbench}. Prior methods expand prompts through MLLM reasoning or predict coarse layouts, masks, and spatial control maps~\citep{layoutgpt,rpg,gligen,zhang2023adding}. Such representations leave exact topology, chart geometry, and viewpoint changes to the pixel generator. CAP instead renders executable structural drafts for discrete constraints and routes continuous organic edits to natural text plans.

\rparagraph{Test-Time Verification and Iterative Refinement.}
A complementary line of work scales test-time compute through multi-turn pixel reflection~\citep{unireason,genartist,sld} or best-of-$N$ candidate selection with vision-language verifiers~\citep{ma2025inference}. In these pipelines, an MLLM inspects generated images in pixel space, diagnoses semantic or structural errors, and iteratively re-edits or re-samples from the generator. Iterating in pixel space requires a full diffusion call at every revision step and can progressively degrade unedited background textures during image editing. CAP shifts verification into sandboxed code execution before invoking the pixel generator, and uses this setup to analyze why multi-turn visual-code refinement stalls after a few attempts when models cannot predict the visual impact of parameter edits.

\rparagraph{Visual Generation and Control with Executable Code.}
Code has served as an intermediate representation for visual question answering~\citep{visprog,vipergpt}, inverse scene inference~\citep{ellis2018learning,yang2024holodeck}, robotic manipulation~\citep{codeaspolicies}, and chart reconstruction~\citep{shi2024chartmimic,wu2024plot2code}. CoCo and GenClaw use rendered drafts for image synthesis~\citep{coco,genclaw}; VideoCoCo and CWM extend code-based control to video~\citep{videococo,cwm}. CAP also addresses training-free image editing: it reconstructs source and target states in a shared renderer and presents them as before-and-after drafts, with routing among 2D, 3D, symbolic, and text plans. We further study how coding, verification, refinement, and generator grounding affect draft quality, and transfer draft control to video generation through inverse trajectory distillation.

%% file: secs/7_conclusion.tex
\section{Conclusion}
\label{sec:conclusion}

We investigated the code-as-policy paradigm, which turns spatial and quantitative reasoning into executable drafts for image generation and editing. Single-pass CAP improves strict accuracy over text planning on four benchmarks using one generator call, and reaches macro strict accuracy comparable to pixel reflection. CAP also extends to embodied video through inverse trajectory distillation. Our analysis shows that code execution alone does not solve visual grounding: coding models misplace geometry, critics misjudge schematic drafts, and iterative repair often stalls. Open-weights generators also need draft-to-visual supervision. Overcoming these limitations will require scene representations that are more tightly grounded in image space, together with more reliable and calibrated visual feedback.

%% file: secs/appendix_new.tex
\newpage
\appendix

\makeatletter
\setlength{\@fptop}{0pt}
\makeatother

\newcommand{\apphead}[2]{\begin{tabular}[b]{@{}c@{}}#1\\#2\end{tabular}}

\section{Implementation Details}
\label{app:impl}

\subsection{Execution Routes and Routing}
\label{app:routing_impl}

\rparagraph{Execution Routes.}
This paper considers four routes for each input $(\mathcal{T}, I_{\text{init}})$ (\S\ref{sec:method_routing}). A \emph{2D draft} is a Python program that draws primitives, chart geometry, and planar layouts with \texttt{Matplotlib} or \texttt{PIL}. A \emph{3D draft} is a self-contained HTML page that builds a \texttt{Three.js} scene, which we use for viewpoint changes and 3D arrangements. \texttt{CAP-Text} runs the same program synthesis and verification as \texttt{CAP-Route}, but passes only the text description of the verified draft to $G_{\phi}$, without the draft image. \texttt{Text-Plan} describes the target state in natural language through chain-of-thought reasoning without writing code.

\rparagraph{Routing and Selection.}
In \texttt{CAP-Route} ($N_{\text{gen}} = 1$), the Stage~0 task specification (prompt in Appendix~\ref{app:prompt_routing}) decides whether an edit needs programmatic computation and, if so, whether to write a 2D (Python) or a 3D (\texttt{Three.js}) program. Edits without computational need go to \texttt{Text-Plan}. If the verifier judges the reconstructed scene sketch unrecognizable, the draft image is withheld and only its text description is passed to $G_{\phi}$. 
For generation, Stage~0 only extracts target conditions, and \texttt{CAP-Route} always writes a 2D draft. 
\texttt{CAP (Best-of-3)} ($N_{\text{gen}} = 3$) runs \texttt{Text-Plan}, \texttt{CAP-Text}, and \texttt{CAP-Draft} in parallel. 
A reference-free MLLM selector (prompt in Appendix~\ref{app:prompt_selector}) then sees the instruction, the source image for editing (for editing tasks), and the candidates in random order and picks one, \textit{without} access to ground-truth references.

\rparagraph{Retry Budget and Fallback.}
By default, the reconstruction stage for editing tasks allows up to 10 verified attempts and the control-program stage up to 3. 
If the last control attempt still fails verification, a contract-fallback call writes the target description and rendering guidance from the last candidate draft, and generation proceeds with that draft. 
In the capped settings of \S\ref{sec:scaling_frontier} and Appendix~\ref{app:latency}, an instance instead falls back to \texttt{Text-Plan} when its $K$-th program fails verification.

\rparagraph{Generator Inputs.}
For generation, $G_{\phi}$ receives $(S_{\text{target}}, c_{\text{target}})$, either as image input (for native multimodal generators such as \texttt{Gemini 3.1 Flash-Image}) or through noise-injected image-to-image conditioning~\citep{sdedit} (for open-weights diffusion models; Appendix~\ref{app:oss_impl}). For editing, it receives the before-and-after panel $[S_{\text{init}} \to S_{\text{target}}]$ together with $I_{\text{init}}$ depending on the selected conditioning layouts. Appendix~\ref{app:conditioning} shows the comparison with different alternatives.

\subsection{Sandboxed Execution and Code Contracts}
\label{app:sandbox}

\rparagraph{Python Sandbox.}
Python programs run in an isolated subprocess with the headless \texttt{Agg} backend and limits on wall-clock time, CPU time, and memory. Before execution, we parse each program with Python's \texttt{ast} module. Imports must come from an allowlist (including \texttt{math}, \texttt{random}, \texttt{statistics}, \texttt{itertools}, \texttt{functools}, \texttt{collections}, \texttt{json}, \texttt{re}, \texttt{fractions}, \texttt{decimal}, \texttt{typing}, \texttt{copy}, \texttt{io}, \texttt{numpy}, \texttt{matplotlib}, \texttt{mpl\_toolkits}, and \texttt{PIL}). Programs that reference \texttt{eval}, \texttt{exec}, \texttt{compile}, \texttt{open}, \texttt{\_\_import\_\_}, \texttt{globals}, or \texttt{locals}, or that use \texttt{global}, \texttt{nonlocal}, \texttt{with}, \texttt{del}, \texttt{yield}, or asynchronous code, are rejected. \texttt{render\_program} must return a Matplotlib figure or a Pillow image, which the executor saves as the draft. On failure, the traceback or the verifier's findings go back to $\mathcal{M}_{\theta}$ for repair.

\rparagraph{Two-Stage Contract.}
Two-stage editing (\S\ref{sec:method_synthesis}) keeps the background fixed only if $\text{Transform}(\cdot)$ edits the scene and leaves $\text{Render}(\cdot)$ alone. The task textual instructions do not guarantee this, and smaller models sometimes rewrite the renderer and scene configuration directly when asked to update the scene (Appendix~\ref{app:mllm_ast}), so we enforce the split in code. 
The Stage~1 program must define \texttt{build\_scene}, which returns a scene dictionary whose entities hold all geometry and style; \texttt{render\_scene}, which draws a scene into a figure or image; and \texttt{render\_program}, which renders \texttt{build\_scene()}. 
In Stage~2, $\mathcal{M}_{\theta}$ writes \texttt{transform\_scene} and, optionally, \texttt{render\_extension}, which draws newly introduced geometry on top of the rendered scene. A static validator rejects the Stage~2 code before execution unless it defines \texttt{transform\_scene} exactly once with a single argument, and it also rejects code that redefines \texttt{build\_scene}, \texttt{render\_scene}, or \texttt{render\_program}. 
The executor then appends the transform to the verified Stage~1 program and renders \texttt{transform\_scene(build\_scene())} with the Stage~1 \texttt{render\_scene}, so $S_{\text{init}}$ and $S_{\text{target}}$ are drawn by the same rendering code.

\subsection{Open-Weights Generator Settings}
\label{app:oss_impl}

In \S\ref{sec:scaling_gen}, we use the \texttt{Qwen-Image} family~\citep{wu2025qwenimage} without fine-tuning. 
On R2I-Bench and IGenBench, \texttt{Direct}, \texttt{Text-Plan}, and \texttt{CAP-Text} use \texttt{Qwen-Image-2512} in text-to-image mode (50 steps, \texttt{true\_cfg\_scale} $= 4.0$). 
\texttt{CAP-Draft} conditions the same model on the rendered draft through \texttt{QwenImage\allowbreak{}Img2Img\allowbreak{}Pipeline}~\citep{sdedit}, which keeps the global layout of the draft while replacing its flat shapes with realistic texture. 
On UniREditBench, we use \texttt{Qwen-Image-Edit-2509} through \texttt{QwenImage\allowbreak{}EditPlus\allowbreak{}Pipeline} (40 steps, \texttt{true\_cfg\_scale} $= 4.0$, \texttt{guidance\_scale} $= 1.0$).

\texttt{Matplotlib} saves drafts as $1600 \times 1280$ RGBA PNGs. Passed directly to \texttt{Qwen-Image-Edit} or \texttt{Qwen-Image-Edit-2509}, these images cause a channel mismatch in the 3-channel VAE encoder, and a plain \texttt{.convert("RGB")} turns transparent pixels black. We therefore alpha-composite every draft onto a white RGB canvas with dimensions aligned to multiples of 32 pixels before encoding.

\subsection{Embodied Video Pipeline}
\label{app:video_prelim}

\rparagraph{Draft Extraction.}
To build training pairs without text annotations (\S\ref{sec:application}), we run CAP in reverse on static-camera manipulation episodes from \texttt{RoVid-X} (49 frames at 16~FPS). Given the first frame $F_0$, the clip, and its measured motion-energy schedule, $\mathcal{M}_{\theta}$ (\texttt{Gemini 3.7 Flash}) writes a time-parameterized Python program $S(t)$. Rendering $S(t)$ gives a draft video that shows the end-effector path, the gripper state as color-coded open/close markers, and the object trajectories.

\rparagraph{Verification Gates.}
A VLM alone often misjudges timing across frames, so we compare each draft video with its source clip through three heuristic-based gates: (1)~a camera-stability check on the frame border ($\text{drift} \le 18.0$) together with a frame-count check; (2)~a timing check requiring the smoothed motion-energy curves of draft and clip to correlate with $\rho_{\text{motion}} \ge 0.75$; and (3)~an activity check requiring a fraction of active frames $r_{\text{active}} \ge 0.60$. A final VLM check then tests spatial alignment. 
Applied to \texttt{RoVid-X}, the pipeline yields 3,000 verified draft--video pairs.

\rparagraph{Fine-Tuning.}
We fine-tune \texttt{Wan2.1-VACE-14B} (a 14B DiT backbone and a 3B VACE conditioning branch) on these pairs with PyTorch FSDP and a single motion-guidance prompt. The two VACE input streams carry different signals: the real first frame $F_0$ goes into the inactive stream at $t = 0$ (zero-padded for $t > 0$), and draft keyframes sampled at 4~FPS (stride 4 over the 49 frames) go into the reactive stream. We evaluate on 100 held-out \texttt{RoVid-X} episodes and 100 \texttt{R-Bench} episodes (50 \emph{Visual Reasoning} and 50 \emph{Long-Horizon Planning}), with the judge protocol described in Appendix~\ref{app:eval_protocol}.

\section{Benchmarks and Evaluation Protocols}
\label{app:eval_protocol}

For all four image benchmarks, we use \texttt{Gemini 3.7 Flash} as the VLM judge. Otherwise, we follow the official evaluation prompts, image inputs, and score aggregation of each benchmark.

\rparagraph{R2I-Bench.}
Each image is checked against the official question bank of its instance, covering 10 categories, with the official audit prompt and its permutation-validity rule~\citep{r2ibench}. With question weights $w_j$ and binary judgments $s_j \in \{0, 1\}$, the instance score is $100 \sum_j w_j s_j / \sum_j w_j$. We report the mean weighted score (\emph{Score}) and the question pass rate (\emph{Pass}).

\rparagraph{IGenBench.}
Each instance comes with official binary \emph{factual} questions about data values, rankings, labels, and category counts~\citep{igenbench}. Because these questions do not cover the visual form of the chart, we use Gemini 3.7 flash to add 3 to 6 binary \emph{visual} questions per instance based on the textual instruction on chart type, required icons, and layout clarity etc. Every question is scored 0 or 1, with ambiguous cases scored 0. We report accuracy over questions (\emph{Overall}, and separately over factual and visual questions) and over instances, where an instance counts only if all of its questions pass ($\text{i\_acc}$ over all questions, and separately over factual and visual questions).

\rparagraph{UniREditBench.}
We adopt the official three-call protocol~\citep{unireditbench} covering instruction following, visual consistency and visual quality. 
The visual consistency judge (VC) sees $[I_{\text{init}}, I_{\text{out}}]$; the instruction following judge (IF) sees $[I_{\text{init}}, I_{\text{ref}}, I_{\text{out}}]$, with the game rules prepended to the instruction; and the visual quality judge (VQ) sees only $I_{\text{out}}$. The 1-5 sub-scores are combined and mapped to a percentage:
\begin{equation}
\text{Score}_{\text{origin}} = 0.5\,\text{IF} + 0.3\,\text{VC} + 0.2\,\text{VQ}, \qquad \text{Score} = 25\,(\text{Score}_{\text{origin}} - 1).
\end{equation}
We report \emph{Score}, the completion rate (\emph{Comp}, the share of instances with $\text{Reasoning} \ge 4$), and strict accuracy (\emph{Strict 5/5}, the share of instances with all three sub-scores equal to 5).

\rparagraph{RISEBench.}
We follow the official per-category protocol~\citep{risebench}. \emph{Temporal} (85), \emph{Causal} (90), and \emph{Spatial} (100) instances use three judge calls weighted as in UniREditBench, or two calls weighted $0.8\,\text{Reasoning} + 0.2\,\text{Plausibility}$ for instances marked consistency-free. \emph{Logical} (85) instances use two binary judge calls, mapped to $\{1, 5\}$ by $4\min(s, 1) + 1$ and weighted $0.7\,\text{Reasoning} + 0.3\,\text{Consistency}$, with no plausibility call. If $\text{Reasoning} = 1$, the score is halved with a floor of 1, i.e., $\text{Score}_{\text{origin}} \leftarrow \max(0.5\,\text{Score}_{\text{origin}}, 1)$. Scores are mapped to percentages as in UniREditBench, and \emph{Strict Acc} is the share of instances that score 5 on every evaluated axis.

\rparagraph{Embodied Video.}
In \S\ref{sec:application}, we report trajectory metrics against the reference clip ($F_0$ PSNR, full-video and keyframe PSNR, and the motion-energy correlation $\rho_{\text{motion}}$) together with the official ReVidgen VLM judge of \texttt{R-Bench}. The official judge sees a $3 \times 2$ grid of six uniformly sampled frames and rates five aspects from 1 to 5. Category~A contains \emph{Action Execution} and \emph{Task Completion} (sub-question or event completion, depending on the split), with mean $a_{\text{mean}}$. Category~B contains \emph{Object Consistency}, \emph{Manipulator Consistency}, and a \emph{Physical Anomaly} check that penalizes floating objects, interpenetration, and grasping without gripper contact. If either Category~A score is 1, the raw score is 1. Otherwise, $\text{Raw} = \max(\min(a_{\text{mean}}, \bar{a}), 1)$, where $\bar{a}$ is the mean of all five aspects, and $\text{Norm} = (\text{Raw} - 1)/4$. This rule keeps a video in which the robot barely moves from scoring well on consistency alone.

\section{Cost and Latency}
\label{app:latency}

\begin{figure*}[t]
\centering
\includegraphics[width=\textwidth]{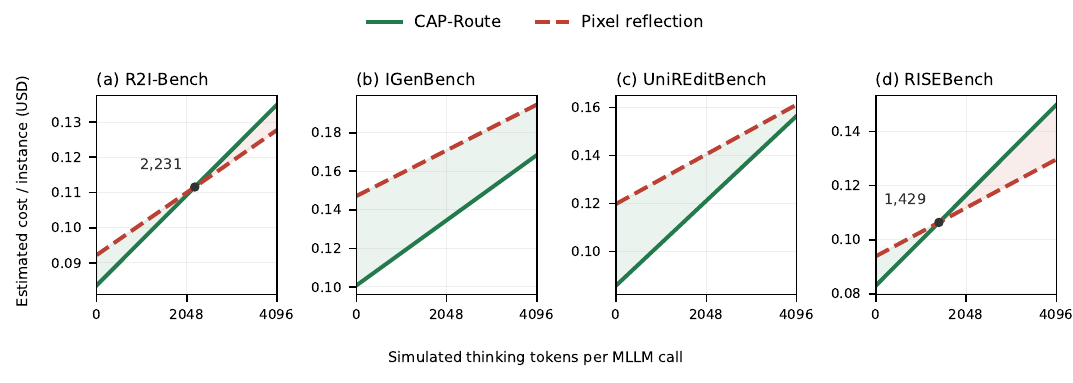}
\caption{\textbf{Estimated cost as simulated thinking tokens increase.} The solid green line is \texttt{CAP-Route}; the dashed red line is the cheaper of \texttt{Pixel Re-Edit} and \texttt{Pixel Re-Sample} at each $t$. On R2I-Bench the cheaper pixel method is \texttt{Pixel Re-Sample}; on the other three benchmarks it is \texttt{Pixel Re-Edit}. Dots mark the cost crossings. Green shading means CAP is cheaper; red shading means pixel reflection is cheaper. The curves assume the same added number of thinking tokens per MLLM call across methods; actual thinking-token counts were not logged.}
\label{fig:app_cost_sensitivity}
\end{figure*}

\rparagraph{Estimating Token Cost.}
We estimate cost from the logged generator calls and MLLM prompt and response text, using \$0.067 per 1K image from \texttt{Gemini 3.1 Flash-Image} and \$0.75/\$3.75 per million input/output tokens for \texttt{Gemini 3.7 Flash}. Parallel candidate costs include all routes and the selector. Figure~\ref{fig:pareto_frontier} uses this baseline cost estimate, excluding thinking tokens and generator input tokens.
Regarding the thinking tokens, we treat the number of thinking tokens per MLLM call, $t$, as a control parameter shared across methods, including selector calls; the actual counts were not retained in the logs. For a method with mean $N_{\mathrm{MLLM}}$ calls per instance, its simulated cost is $C(t)=C(0)+3.75N_{\mathrm{MLLM}}t/10^6$. We recompute costs and the Pareto frontier for $0 \le t \le 4{,}096$, the configured per-call thinking budget. Figure~\ref{fig:app_cost_sensitivity} shows how relative cost changes with $t$.

\rparagraph{Cost Comparison.}
At $t=0$, \texttt{CAP-Route} is cheaper than both pixel-reflection methods on every benchmark (Figure~\ref{fig:app_cost_sensitivity}). Its advantage is largest on IGenBench and UniREditBench, where pixel reflection makes more generator calls. Against the cheaper pixel method, CAP becomes costlier above $t\approx2{,}231$ on R2I-Bench and $t\approx1{,}429$ on RISEBench (Figure~\ref{fig:app_cost_sensitivity}); it stays cheaper through $t=4{,}096$ on IGenBench and UniREditBench and on the four-suite macro average. Thus, avoiding re-generation saves more where pixel reflection retries often; where it rarely retries, long thinking output can erase that saving. Cost alone does not determine Pareto membership: on RISEBench \texttt{CAP-Route} leaves the Score frontier near $t=2{,}059$ while remaining on the Strict frontier through $t=4{,}096$.

\begin{figure*}[t]
\centering
\includegraphics[width=\textwidth]{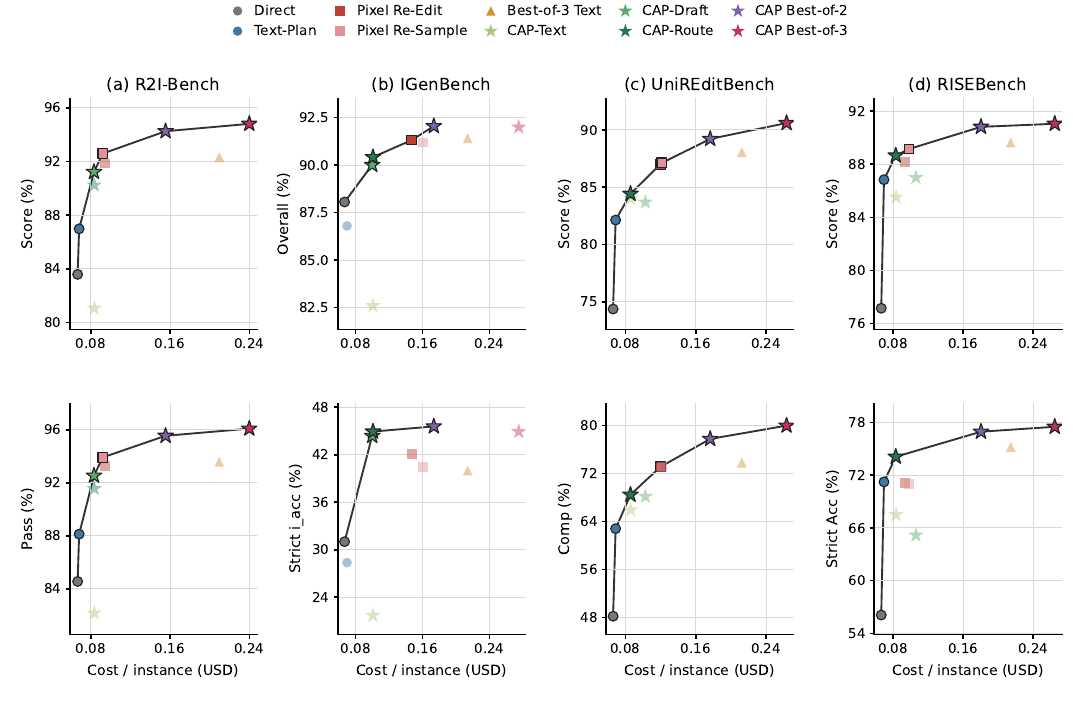}
\caption{\textbf{Compute--accuracy frontier with both reported metrics.} The top row shows Score (Overall on IGenBench), and the bottom row shows the strict metric used in Figure~\ref{fig:pareto_frontier}. Costs use $t=0$; Figure~\ref{fig:app_cost_sensitivity} shows their sensitivity to simulated thinking tokens. The frontier is computed over all methods in each panel.}
\label{fig:app_pareto_full}
\end{figure*}

\begin{table*}[t]
\centering
\caption{\textbf{Observed wall-clock latency.} Panel (a) gives generator calls per instance; panel (b) shows selected call types from 110,748 logged calls. Medians can include queueing and resource waits, so the times are descriptive of these concurrent runs.}
\label{tab:app_latency}
\label{tab:app_atomic_latency}
\small
\begin{minipage}[t]{0.49\textwidth}
\centering
\begin{tabular}{@{}l ccc@{}}
\multicolumn{4}{@{}l}{\textbf{(a) Mean generator calls per instance}} \\
\toprule
\textbf{Benchmark} & \textbf{CAP-Route} & \textbf{Re-Edit} & \textbf{Re-Sample} \\
\midrule
R2I-Bench & 1.00 & 1.35 & 1.31 \\
IGenBench & 1.00 & 2.09 & 2.27 \\
UniREditBench & 1.00 & 1.69 & 1.71 \\
RISEBench & 1.00 & 1.31 & 1.38 \\
\bottomrule
\end{tabular}
\end{minipage}\hfill
\begin{minipage}[t]{0.49\textwidth}
\centering
\begin{tabular}{@{}l r r@{}}
\multicolumn{3}{@{}l}{\textbf{(b) Per-call latency}} \\
\toprule
\textbf{Call type} & \textbf{Calls} & \textbf{P50 (s)} \\
\midrule
Image generator & 38,346 & 10.18 \\
Pixel-reflection critic & 19,403 & 6.59 \\
Pixel-reflection planner & 12,643 & 7.93 \\
Control program & 13,221 & 22.97 \\
Reconstruction program & 7,039 & 27.20 \\
\bottomrule
\end{tabular}
\end{minipage}

\end{table*}

\rparagraph{Observed Latency.}
Table~\ref{tab:app_atomic_latency} reports wall-clock times from concurrent runs. Code-writing calls took longer than short inspection calls in these logs. Concurrency and resource exhaustion can produce long waits, however, and the logs do not separate them from model execution. We therefore use these times only to describe the runs, without treating them as reliable model-level speed estimates.

\begin{table}[t]
\centering
\caption{\textbf{Accuracy and observed wall-clock time under verification caps.} $K$ is the maximum number of program executions before fallback to \texttt{Text-Plan}; editing routes start with a reconstruction, so their first repair occurs at $K=3$. Times are descriptive of concurrent runs and may include resource waits.}
\label{tab:app_compute_pareto}
\small
\begin{tabular}{@{}l c cc cc@{}}
\toprule
\textbf{Benchmark} & $K$ & \textbf{Score (\%)} & \textbf{Strict (\%)} & \textbf{Mean (s)} & \textbf{P90 (s)} \\
\midrule
R2I-Bench & 1 & 90.04 & 91.32 & 59.8 & 79.8 \\
& 2 & 90.22 & 91.53 & 64.3 & 97.5 \\
& 3 & 90.33 & 91.66 & 65.3 & 98.9 \\
& Default & 90.24 & 91.56 & 65.2 & 98.9 \\
\midrule
IGenBench & 1 & 89.43 & 39.67 & 80.9 & 122.2 \\
& 2 & 90.96 & 43.61 & 100.3 & 157.5 \\
& 3 & 90.95 & 45.57 & 107.6 & 186.1 \\
& Default & 90.41 & 44.92 & 107.4 & 184.8 \\
\midrule
UniREditBench & 2 & 84.69 & 68.82 & 56.7 & 105.5 \\
& 3 & 84.77 & 69.00 & 61.4 & 127.0 \\
& 4 & 84.62 & 68.82 & 64.6 & 131.5 \\
& Default & 84.42 & 68.48 & 76.2 & 131.4 \\
\midrule
RISEBench & 2 & 87.98 & 72.70 & 83.0 & 178.8 \\
& 3 & 88.09 & 73.26 & 92.4 & 213.3 \\
& 4 & 88.07 & 73.82 & 98.6 & 247.5 \\
& Default & 88.66 & 74.09 & 114.4 & 254.0 \\
\bottomrule
\end{tabular}
\end{table}

\section{Additional Results}
\label{app:ablations}

\subsection{Oracle Selection}
\label{app:oracles}

\begin{table}[!htb]
\centering
\caption{\textbf{Reference-free and oracle selection.} Italic rows select by ground-truth score; bold marks the stronger reference-free selector.}
\label{tab:app_oracles}
\small
\begin{tabular}{@{}l c cc cc cc cc@{}}
\toprule
& & \multicolumn{2}{c}{\textbf{R2I-Bench}} & \multicolumn{2}{c}{\textbf{IGenBench}} & \multicolumn{2}{c}{\textbf{UniREditBench}} & \multicolumn{2}{c}{\textbf{RISEBench}} \\
\cmidrule(lr){3-4} \cmidrule(lr){5-6} \cmidrule(lr){7-8} \cmidrule(lr){9-10}
\textbf{Method} & $N_{\text{gen}}$ & Score & Pass & Overall & $\text{i\_acc}$ & Score & Comp & Score & Strict \\
\midrule
CAP-Route & 1 & 90.24 & 91.56 & 90.41 & 44.92 & 84.42 & 68.48 & 88.66 & 74.09 \\
\midrule
Best-of-3 Text-Plan & 3 & 92.32 & 93.59 & 91.41 & 40.00 & 88.06 & 73.81 & 89.65 & 75.21 \\
\emph{Best-of-3 Text-Plan (Oracle)} & 3 & \emph{93.98} & \emph{95.08} & \emph{94.49} & \emph{49.84} & \emph{89.95} & \emph{77.15} & \emph{92.25} & \emph{81.62} \\
\textbf{CAP (Best-of-3)} & 3 & \textbf{94.80} & \textbf{96.09} & \textbf{91.99} & \textbf{44.92} & \textbf{90.60} & \textbf{79.99} & \textbf{91.05} & \textbf{77.50} \\
\emph{CAP (Best-of-3, Oracle)} & 3 & \emph{96.06} & \emph{97.17} & \emph{94.43} & \emph{55.08} & \emph{92.79} & \emph{84.70} & \emph{92.61} & \emph{83.33} \\
\bottomrule
\end{tabular}
\end{table}

\noindent Diverse routes matter more than repeated text samples for selection. Table~\ref{tab:app_oracles} separates the quality of the candidate pool from the accuracy of the selector. On R2I-Bench and UniREditBench, reference-free \texttt{CAP (Best-of-3)} scores higher than an oracle that picks the best of three \texttt{Text-Plan} samples. Independent text plans tend to repeat the same reasoning errors, so resampling text adds little diversity. The gap is largest in categories that need exact computation. On R2I-Bench, \texttt{CAP (Best-of-3)} reaches 91.1\% on \emph{Numerical} and 94.9\% on \emph{Symbolic Mathematical}, against 85.4\% and 91.3\% for the text oracle. On UniREditBench, it reaches 86.7\%, 89.2\%, and 88.3\% on \emph{Maze}, \emph{Sokoban}, and \emph{Pacman}, against 69.1\%, 78.4\%, and 79.6\%. The selector agrees with the CAP oracle on 85.4\% of R2I-Bench instances and recovers 73.9\% of the oracle's gain over \texttt{CAP-Route}. The CAP oracle is still higher on every benchmark, by up to 10.2 points in strict accuracy on IGenBench, so a stronger visual selector would help.

\subsection{Execution Routes and 2D vs.\ 3D Drafts}
\label{app:routes}

\begin{table}[!htb]
\centering
\caption{\textbf{Route ablations by subtask and draft dimensionality.} (a) Weighted score, with $\text{i\_acc}$ for IGenBench. (b) Paired 2D and 3D edits; parentheses give reasoning and consistency scores.}
\label{tab:app_subtask_3d}
\small
\setlength{\tabcolsep}{4pt}
\begin{tabular}{@{}l c cc c cc cc@{}}
\multicolumn{9}{@{}l}{\textbf{(a) Subtask families}} \\
\toprule
& & \multicolumn{2}{c}{\textbf{R2I-Bench}} & \textbf{IGenBench} & \multicolumn{2}{c}{\textbf{UniREditBench}} & \multicolumn{2}{c}{\textbf{RISEBench}} \\
\cmidrule(lr){3-4} \cmidrule(lr){5-5} \cmidrule(lr){6-7} \cmidrule(lr){8-9}
\textbf{Method} & $N_{\text{gen}}$ & Numer. & Sym.\ Math & $\text{i\_acc}$ & Game (8) & Real (10) & Spa./Log. & Temp./Cau. \\
\midrule
Text-Plan          & 1 & 71.8 & 78.1 & 28.4 & 79.0 & \textbf{84.6} & 79.3 & \textbf{94.6} \\
CAP-Text           & 1 & 66.5 & 63.0 & 21.7 & 83.8 & 84.1 & 77.6 & 93.9 \\
CAP-Draft          & 1 & \textbf{84.6} & \textbf{89.0} & 44.4 & \textbf{85.4} & 82.3 & 81.7 & 92.7 \\
\textbf{CAP-Route} & 1 & 80.0 & 88.8 & \textbf{44.9} & 85.3 & 83.7 & \textbf{84.1} & 93.5 \\
\midrule
\textbf{CAP (Best-of-3)} & 3 & 91.1 & 94.9 & 44.9 & 93.4 & 88.4 & 87.2 & 95.1 \\
\bottomrule
\end{tabular}

\vspace{4mm}
\begin{tabular}{@{}l cc ccc@{}}
\multicolumn{6}{@{}l}{\textbf{(b) 2D vs.\ 3D drafts on 3D-routed edits}} \\
\toprule
\textbf{Subset ($n$)} & \textbf{Text-Plan} & \textbf{CAP-Text} & \textbf{2D Draft (R / C)} & \textbf{3D Draft (R / C)} & \textbf{3D $-$ 2D} \\
\midrule
RISEBench, all 3D (63)      & 84.80 & 84.76 & 78.71 (4.06 / 4.16) & \textbf{86.23} (4.24 / 4.71) & +7.52 \\
\quad Spatial (59)          & 85.20 & 85.10 & 80.60 (4.13 / 4.10) & \textbf{87.75} (4.31 / 4.69) & +7.15 \\
UniREditBench, all 3D (150) & \textbf{87.03} & 84.33 & 81.87 (3.78 / 4.73) & 83.23 (3.87 / 4.73) & +1.36 \\
\quad Spatial (51)          & \textbf{91.96} & 91.18 & 90.77 (4.35 / 4.71) & 91.27 (4.37 / 4.75) & +0.50 \\
\quad Viewpoint (89)        & \textbf{85.17} & 81.69 & 77.27 (3.50 / 4.72) & 79.83 (3.65 / 4.74) & +2.56 \\
\bottomrule
\end{tabular}
\end{table}

\noindent Rendered drafts improve discrete structure, while routing protects natural edits. Table~\ref{tab:app_subtask_3d} expands the route ablation in \S\ref{sec:exp_ablation}. In part~(a), symbolic computation alone (\texttt{CAP-Text}) helps on game boards (\emph{Game}: 79.0\% to 83.8\%), while rendered drafts give the largest gains on numerical composition (71.8\% to 84.6\%), mathematical layouts (78.1\% to 89.0\%), and infographics (28.4\% to 44.4\%). Drawing a draft for every instance slightly hurts real-world and temporal or causal edits (\emph{Real}: 84.6\% to 82.3\%; \emph{Temp./Cau.}: 94.6\% to 92.7\%). \texttt{CAP-Route} limits this loss by sending continuous edits to \texttt{Text-Plan} and rigid viewpoint changes to 3D drafts. Part~(b) compares 2D and 3D drafts on the same 3D-routed instances. 3D drafts score higher on every subset, with the largest gain on RISEBench (+7.52), where consistency also rises from 4.16 to 4.71. This indicates that the expressiveness of coding representation shapes downstream accuracy. 

\subsection{Conditioning Layouts}
\label{app:conditioning}

\begin{table}[!htb]
\centering
\caption{\textbf{Editing conditioning layouts on UniREditBench.} (a) Target-draft failure subset; \emph{Win} and \emph{$\ge$ Text} are pairwise shares. (b) Full split, with sub-scores scaled to 0--100\%.}
\label{tab:app_conditioning}
\small
\begin{tabular}{@{}l c cccc cc@{}}
\multicolumn{8}{@{}l}{\textbf{(a) Failure subset ($N = 410$)}} \\
\toprule
\textbf{Layout} & \textbf{Images} & \textbf{Score} & \textbf{Reas.} & \textbf{Cons.} & \textbf{Plaus.} & \textbf{Win (\%)} & \textbf{$\ge$ Text (\%)} \\
\midrule
Target-Draft Only $(I_{\text{init}}, S_{\text{target}})$ & 2 & 62.80 & --- & --- & --- & --- & 0.0 \\
$2\times2$ Spatial Grid & 1 & 59.99 & 44.00 & 56.43 & 79.53 & 42.6 & 28.2 \\
Sequential 3-Image      & 3 & 87.47 & 79.89 & 88.81 & 93.70 & 83.9 & 72.6 \\
\textbf{Before-and-After} & 2 & \textbf{88.35} & \textbf{80.55} & \textbf{90.12} & \textbf{94.39} & \textbf{87.1} & \textbf{75.1} \\
\bottomrule
\end{tabular}

\vspace{4mm}
\begin{tabular}{@{}l c cccc c@{}}
\multicolumn{7}{@{}l}{\textbf{(b) Full split}} \\
\toprule
\textbf{Variant} & \textbf{Images} & \textbf{Score} & \textbf{Reas.} & \textbf{Cons.} & \textbf{Plaus.} & \textbf{Comp (\%)} \\
\midrule
Direct                           & 1 & 77.68 & 61.12 & 84.21 & 88.35 & 56.42 \\
Target-Draft Only                & 2 & 78.62 & 67.42 & 80.74 & 87.71 & 60.76 \\
CAP-Text                         & 1 & 83.15 & 67.20 & 89.10 & 93.40 & 62.10 \\
Before-and-After, verbose prompt & 2 & 82.14 & 67.93 & 86.23 & 92.26 & 61.60 \\
Before-and-After, concise prompt & 2 & 84.61 & 71.05 & 89.40 & 93.80 & 65.10 \\
\textbf{Before-and-After, + invariants} & 2 & \textbf{85.29} & \textbf{71.80} & \textbf{90.15} & \textbf{94.20} & \textbf{66.89} \\
\bottomrule
\end{tabular}
\end{table}

\noindent Before-and-after conditioning best preserves the source image while showing the target change. We compared three ways of adding $S_{\text{init}}$ to the generator input (\S\ref{sec:exp_ablation}). The \emph{$2\times2$ Spatial Grid} packs $S_{\text{init}}$, $S_{\text{target}}$, and $I_{\text{init}}$ into one image, which leaves the photograph a quarter of the canvas. \emph{Sequential 3-Image} passes the three images separately, which keeps the resolution but gives the generator two schematic images for one photograph. \emph{Before-and-After} concatenates the two drafts into one panel and passes it with the full-resolution $I_{\text{init}}$. Table~\ref{tab:app_conditioning}(a) evaluates the layouts on the 410 instances where \texttt{Target-Draft Only} falls below \texttt{Text-Plan}. The grid scores lowest (59.99\%), Sequential 3-Image recovers most of the loss, and Before-and-After is slightly better than Sequential 3-Image on every sub-score, with the largest margin on consistency. Part~(b) re-renders all instances. A concise analogy prompt works better than a verbose one (84.61\% vs.\ 82.14\%), and adding the target state and invariant rules to the prompt gives our final setting (85.29\%).

\subsection{Coding Reasoners}
\label{app:mllm_ast}

\begin{table}[!htb]
\centering
\caption{\textbf{Stage~2 contract adherence and draft pass rates.} \emph{Re-emit} and \emph{Omit} are code violations; \emph{Exec} is execution rate and \emph{Pass} is verifier acceptance among executed drafts.}
\label{tab:app_ast_adherence}
\small
\begin{tabular}{@{}l ccc cccc c@{}}
\toprule
& \multicolumn{3}{c}{\textbf{Violations (\%)}} & \multicolumn{4}{c}{\textbf{UniREditBench}} & \textbf{IGenBench} \\
\cmidrule(lr){2-4} \cmidrule(lr){5-8} \cmidrule(lr){9-9}
\textbf{Coding MLLM} & Re-emit & Omit & Total & Exec (\%) & Pass (\%) & Text-Plan & CAP & Pass (\%) \\
\midrule
Gemma 4 26B-A4B  & 15 & 2 & 17 & 55.0 & 52.7 & 77.95 & \textbf{78.45} & 10.4 \\
Gemma 4 31B      & 0  & 0 & 0  & 82.0 & 61.0 & 80.88 & \textbf{81.40} & 22.0 \\
Claude Opus 5    & 0  & 0 & 0  & 89.0 & 82.0 & 84.33 & \textbf{86.89} & 98.7 \\
Gemini 3.7 Flash & 0  & 0 & 0  & 97.0 & native & 85.42 & \textbf{88.30} & native \\
\bottomrule
\end{tabular}
\end{table}

\noindent Contract compliance prevents invalid code but does not ensure a correct draft. Table~\ref{tab:app_ast_adherence} checks the two-stage contract on 100 UniREditBench instances for each coding MLLM in \S\ref{sec:scaling_mllm}. \texttt{Gemma 4 26B-A4B} re-emits the Stage~1 functions on 15\% of instances and omits \texttt{transform\_scene} on 2\%, and the validator rejects all of these before execution. The other three models never violate the contract. Following the contract does not make the drafts correct, however. The verifier still rejects 39\% of the executed UniREditBench drafts and 78\% of the IGenBench drafts from \texttt{Gemma 4 31B}, mostly for distorted scale, interpenetrating objects, or floating geometry, none of which 2D graphics libraries prevent. \texttt{Claude Opus 5} raises the pass rates to 82.0\% and 98.7\%.

How much code helps also depends on how well the model already reasons in text. In Table~\ref{tab:mllm_scaling}, single-pass gains on UniREditBench are largest for the open-weights models (+5.83 score and +9.46 completion for \texttt{Gemma 4 26B-A4B}; +4.18 and +7.26 for \texttt{Gemma 4 31B}) and small for \texttt{Claude Opus 5} (83.70\% to 84.25\%). Smaller models cannot track multi-step board states in text. On \texttt{Sokoban}, \texttt{Gemma 4 31B} reaches 53.5\% with \texttt{Text-Plan} and gains nearly 20 points from Python execution, whereas \texttt{Claude Opus 5} already reaches 80.6\% in text. When the text plan is already correct, a 2D draft cannot improve the reasoning and lowers consistency (95.03\% vs.\ 91.53\% in Table~\ref{tab:app_verifier_calibration}), so for frontier models the single-pass gains concentrate on long-horizon path planning such as \texttt{Pacman} and \texttt{Maze}. Running text and code routes in parallel removes this trade-off. In the primary configuration, \texttt{CAP (Best-of-3)} improves over \texttt{Text-Plan} in all UniREditBench categories (Table~\ref{tab:app_uniredit_categories}).

\subsection{Visual Critics and Routers}
\label{app:critic}

\begin{table}[!htb]
\centering
\caption{\textbf{Self and external critics for draft verification and routing.} \emph{Draft} is the verified-draft share; \emph{Cons.} is appearance consistency scaled to 0--100\%.}
\label{tab:app_verifier_calibration}
\small
\begin{tabular}{@{}l l ccc ccc@{}}
\toprule
& & \multicolumn{3}{c}{\textbf{IGenBench}} & \multicolumn{3}{c}{\textbf{UniREditBench}} \\
\cmidrule(lr){3-5} \cmidrule(lr){6-8}
\textbf{Coding MLLM} & \textbf{Verifier \& Router} & Draft (\%) & Overall & $\text{i\_acc}$ & Draft (\%) & Score & Cons. \\
\midrule
\multirow{3}{*}{Gemma 4 31B} & None (Text-Plan) & 0.0 & 85.98 & 31.31 & 0.0 & 80.88 & \textbf{95.50} \\
& Self & 94.0 & 83.96 & 24.00 & 95.0 & 80.22 & 91.00 \\
& Gemini 3.7 Flash & 22.0 & \textbf{86.78} & \textbf{32.32} & 61.0 & \textbf{81.40} & 94.75 \\
\midrule
\multirow{4}{*}{Claude Opus 5} & None (Text-Plan) & 0.0 & 90.15 & 36.72 & 0.0 & 83.70 & 95.03 \\
& None (CAP-Draft) & 100.0 & 93.38 & \textbf{55.08} & 99.8 & 82.37 & 91.53 \\
& Self & 42.8 & 92.74 & 51.80 & 61.3 & 83.19 & 93.19 \\
& Gemini 3.7 Flash & 71.9 & \textbf{93.76} & 53.44 & 47.4 & \textbf{84.25} & \textbf{95.13} \\
\bottomrule
\end{tabular}
\end{table}

\begin{table}[!htb]
\centering
\caption{\textbf{Routing and verification with \texttt{Claude Opus 5} as coder.} \emph{No gate} skips draft inspection; Best-of-2/3 selects among two or three routes with \texttt{Gemini 3.7 Flash}.}
\label{tab:app_router_modes}
\small
\setlength{\tabcolsep}{3pt}
\begin{tabular}{@{}l c l cc cc cc cc@{}}
\toprule
& & & \multicolumn{2}{c}{\textbf{R2I-Bench}} & \multicolumn{2}{c}{\textbf{IGenBench}} & \multicolumn{2}{c}{\textbf{UniREditBench}} & \multicolumn{2}{c}{\textbf{Macro}} \\
\cmidrule(lr){4-5} \cmidrule(lr){6-7} \cmidrule(lr){8-9} \cmidrule(lr){10-11}
\textbf{Method} & $N_{\text{gen}}$ & \apphead{\textbf{Verifier \&}}{\textbf{Router}} & Score & Pass & Overall & $\text{i\_acc}$ & Score & Comp & Score & Strict \\
\midrule
Text-Plan & 1 & --- & 92.03 & 93.89 & 90.15 & 36.72 & 83.70 & 65.66 & 88.63 & 65.42 \\
CAP-Draft & 1 & Claude Opus 5 & 93.09 & 94.99 & 93.38 & \textbf{55.08} & 82.37 & 66.13 & 89.61 & \textbf{72.07} \\
CAP-Route & 1 & Claude Opus 5 & 93.05 & 94.99 & 92.74 & 51.80 & 83.19 & 65.67 & 89.66 & 70.82 \\
CAP-Route (no gate) & 1 & Gemini 3.7 Flash & 93.14 & 95.10 & 93.11 & 53.44 & 83.60 & 66.20 & 89.95 & 71.58 \\
\textbf{CAP-Route} & 1 & Gemini 3.7 Flash & \textbf{93.31} & \textbf{95.20} & \textbf{93.76} & 53.44 & \textbf{84.25} & \textbf{67.00} & \textbf{90.44} & 71.88 \\
\midrule
CAP (Best-of-2) & 2 & Gemini 3.7 Flash & 95.99 & 97.80 & 93.97 & 54.43 & 88.25 & 74.30 & 92.74 & 75.51 \\
\textbf{CAP (Best-of-3)} & 3 & Gemini 3.7 Flash & \textbf{96.33} & \textbf{98.20} & \textbf{94.81} & \textbf{59.02} & \textbf{88.57} & \textbf{75.30} & \textbf{93.24} & \textbf{77.51} \\
\bottomrule
\end{tabular}
\end{table}

\noindent Self-critics fail in opposite directions: weaker models accept distorted drafts, while stronger models reject useful schematic ones. Tables~\ref{tab:app_verifier_calibration} and~\ref{tab:app_router_modes} expand \S\ref{sec:scaling_verifier}; the Gemma diagnostic uses 100 instances per benchmark, while the Claude comparison uses all 305 IGenBench instances and 1,000 UniREditBench instances. A draft critic has to check topology and quantities while accepting schematic abstraction. As its own critic, \texttt{Gemma 4 31B} accepts 94.0\% of its IGenBench drafts and 95.0\% of its UniREditBench drafts, including charts with overlapping labels and scenes with interpenetrating objects. With \texttt{Gemini 3.7 Flash} as the critic, these drafts are filtered out and IGenBench strict accuracy rises from 24.00\% to 32.32\%. \texttt{Claude Opus 5} has the opposite problem. Its unfiltered drafts give the best IGenBench strict accuracy (55.08\%), yet as its own critic it accepts only 42.8\% of its charts, against 71.9\% with \texttt{Gemini 3.7 Flash}, because the drafts look plain next to finished infographics. As its own router, it also uses drafts on 61.3\% of UniREditBench instances, against 47.4\% with \texttt{Gemini 3.7 Flash}. In Table~\ref{tab:app_router_modes}, replacing \texttt{Claude Opus 5} with \texttt{Gemini 3.7 Flash} as the verifier and router raises the macro score of \texttt{CAP-Route} from 89.66\% to 90.44\%. Using \texttt{Gemini 3.7 Flash} only for Stage-0 routing, without the draft gate, recovers part of this gain (89.95\%). With selection over routes, \texttt{CAP (Best-of-3)} reaches 93.24\% macro score and 77.51\% macro strict accuracy.

\subsection{Open-Weights Image Generators}
\label{app:oss_diagnostic}

\begin{table}[!htb]
\centering
\caption{\textbf{Open-weights generator results.} \texttt{Qwen-Image-2512} handles generation and \texttt{Qwen-Image-Edit-2509} handles editing; italic rows are oracle selections.}
\label{tab:app_qwen_full}
\small
\begin{tabular}{@{}l c cc cc cc cc@{}}
\toprule
& & \multicolumn{2}{c}{\textbf{R2I-Bench}} & \multicolumn{2}{c}{\textbf{IGenBench}} & \multicolumn{2}{c}{\textbf{UniREditBench}} & \multicolumn{2}{c}{\textbf{Macro}} \\
\cmidrule(lr){3-4} \cmidrule(lr){5-6} \cmidrule(lr){7-8} \cmidrule(lr){9-10}
\textbf{Method} & $N_{\text{gen}}$ & Score & Pass & Overall & $\text{i\_acc}$ & Score & Comp & Score & Strict \\
\midrule
Direct    & 1 & 38.81 & 37.94 & 41.44 & 0.00 & 34.47 & 9.41 & 38.24 & 15.78 \\
Text-Plan & 1 & 74.15 & 75.29 & 44.70 & 0.33 & 42.46 & 22.23 & \textbf{53.77} & \textbf{32.62} \\
CAP-Text  & 1 & 63.09 & 63.78 & 44.53 & 0.33 & \textbf{43.71} & \textbf{22.96} & 50.44 & 29.02 \\
CAP-Draft & 1 & \textbf{75.17} & \textbf{76.68} & \textbf{58.67} & \textbf{3.61} & 25.57 & 8.22 & 53.14 & 29.50 \\
\midrule
Best-of-3 Text-Plan & 3 & 78.17 & 79.55 & 48.33 & 0.66 & 43.03 & 22.74 & 56.51 & 34.32 \\
\emph{Best-of-3 Text-Plan (Oracle)} & 3 & \emph{80.08} & \emph{81.27} & \emph{52.67} & \emph{0.98} & \emph{45.74} & \emph{24.85} & \emph{59.50} & \emph{35.70} \\
\textbf{CAP (Best-of-3)} & 3 & \textbf{84.96} & \textbf{86.59} & \textbf{60.10} & \textbf{3.93} & \textbf{47.09} & \textbf{26.89} & \textbf{64.05} & \textbf{39.14} \\
\emph{CAP (Best-of-3, Oracle)} & 3 & \emph{86.84} & \emph{88.34} & \emph{64.58} & \emph{4.26} & \emph{50.26} & \emph{29.56} & \emph{67.23} & \emph{40.72} \\
\bottomrule
\end{tabular}
\end{table}

\noindent Rendered drafts help open-weights generators only when the generator can use them without copying their schematic appearance. Table~\ref{tab:app_qwen_full} gives the full results for \S\ref{sec:scaling_gen}. With \texttt{Qwen-Image-2512}, conditioning on drafts through SDEdit raises IGenBench accuracy from 44.70\% to 58.67\% and R2I-Bench from 74.15\% to 75.17\%, the latter mostly from an 11-point gain on \emph{Symbolic Mathematical} prompts. On UniREditBench, \texttt{CAP-Text} improves slightly over \texttt{Text-Plan} (43.71\% vs.\ 42.46\%), but \texttt{CAP-Draft} drops to 25.57\%. Unlike \texttt{Gemini 3.1 Flash-Image}, \texttt{Qwen-Image-Edit-2509} does not interpret the before-and-after panel zero-shot and copies wireframe colors onto the photograph, so drafts help only on grid tasks such as \texttt{Maze}. A router that sends structural edits to drafts would therefore hurt this editor. \texttt{CAP (Best-of-3)} instead picks \texttt{CAP-Text} for natural photographs and \texttt{CAP-Draft} for charts, math layouts, and mazes. It reaches a macro score of 64.05\% and exceeds the \texttt{Best-of-3 Text-Plan} oracle on all three benchmarks.

\subsection{Embodied Video Generation}
\label{app:video_results}

Draft-conditioned full-model tuning improves video accuracy and uses the schematic motion signal (Table~\ref{tab:app_video}). Relative to the equal-data no-draft fine-tune, normalized score rises from 0.305 to 0.618 on \texttt{RoVid-X} and from 0.097 to 0.247 on \texttt{R-Bench} (Table~\ref{tab:embodied_video}). On \texttt{RoVid-X}, object consistency rises from 3.86 to 4.04 and physical anomaly from 3.28 to 3.91. The full validation preserves this gain (0.554 vs.\ 0.268). Removing the draft at test time from the draft-trained model reduces normalized score from 0.595 to 0.181 and motion correlation from 0.493 to 0.055, showing that the model relies on the draft.

Zero-shot draft alignment remains the main obstacle on unseen embodiments. \texttt{R-Bench} has no reference videos, so drafts must be inferred forward from $F_0$; an incorrect initial end-effector pose then propagates through the sequence. The same zero-shot drafts lower \texttt{Gemini Omni 1.1 Flash}'s normalized score from 0.719 to 0.469 and anomaly score from 3.33 to 2.33 (Table~\ref{tab:app_video}b). This contrast suggests that draft fidelity, rather than code execution alone, limits out-of-distribution transfer.

\begin{table*}[t]
\centering
\caption{\textbf{Embodied video results and draft ablations.} (a) \texttt{RoVid-X} ReVidgen aspect scores; (b) full validation, draft removal, and zero-shot \texttt{R-Bench} comparisons.}
\label{tab:app_video}
\small
\begin{tabular}{@{}l ccccc c@{}}
\multicolumn{7}{@{}l}{\textbf{(a) \texttt{RoVid-X} aspect scores (100 clips)}} \\
\toprule
\textbf{Model} & \textbf{Norm} & \textbf{Act} & \textbf{Task} & \textbf{Obj} & \textbf{Manip} & \textbf{Anom} \\
\midrule
\emph{Ground-truth video} & \emph{0.745} & \emph{3.89} & \emph{4.36} & \emph{4.25} & \emph{4.19} & \emph{4.07} \\
\emph{Gemini Omni 1.1 Flash I2V} & \emph{0.720} & \emph{3.91} & \emph{4.34} & \emph{3.99} & \emph{4.07} & \emph{3.59} \\
Base model & 0.156 & 1.70 & 1.74 & 2.74 & 2.89 & 2.05 \\
Base model + draft & 0.417 & 2.84 & 3.30 & 3.01 & 2.39 & 2.20 \\
Full fine-tune, no draft & 0.305 & 2.27 & 2.29 & 3.86 & 3.84 & 3.28 \\
VACE-branch fine-tune + draft & 0.411 & 2.68 & 2.88 & 3.67 & 3.56 & 3.32 \\
\textbf{Full fine-tune + draft (ours)} & \textbf{0.618} & \textbf{3.47} & \textbf{3.76} & \textbf{4.04} & \textbf{4.04} & \textbf{3.91} \\
\bottomrule
\end{tabular}

\vspace{3mm}
\begin{tabular}{@{}l ccc@{}}
\multicolumn{4}{@{}l}{\textbf{(b) Additional evaluations}} \\
\toprule
\textbf{Model} & \textbf{Norm} & \textbf{$\rho_{\mathrm{motion}}$} & \textbf{Anom} \\
\midrule
\multicolumn{4}{@{}l}{\emph{\texttt{RoVid-X} full validation (298 clips)}} \\
\emph{Ground-truth video} & \emph{0.708} & --- & --- \\
Full fine-tune, no draft & 0.268 & 0.224 & --- \\
\textbf{Full fine-tune + draft (ours)} & \textbf{0.554} & \textbf{0.507} & --- \\
\midrule
\multicolumn{4}{@{}l}{\emph{Draft removed at test time (20 clips)}} \\
Full fine-tune + draft & \textbf{0.595} & \textbf{0.493} & --- \\
Full fine-tune + draft, draft removed & 0.181 & 0.055 & --- \\
Full fine-tune, no draft & 0.310 & 0.184 & --- \\
\midrule
\multicolumn{4}{@{}l}{\emph{Zero-shot drafts on \texttt{R-Bench} (9 clips)}} \\
\emph{Gemini Omni 1.1 Flash I2V} & \emph{0.719} & --- & \emph{3.33} \\
\emph{Gemini Omni 1.1 Flash I2V + draft} & \emph{0.469} & --- & \emph{2.33} \\
\bottomrule
\end{tabular}
\end{table*}

\subsection{Agentic Coding Harnesses and Domain-Native Representations}
\label{app:agentic_harness}

Domain-native tools improve precision in structured edits, but stronger agentic execution does not remove visual grounding errors. We tested eight CAD and Web UI edits with Antigravity that writes, runs, and inspects programs for the initial and target scenes. The comparison uses 2D \texttt{Matplotlib} drafts or domain-native \texttt{Blender} and HTML/CSS/SVG drafts, with geometry or DOM checks for the latter.

\rparagraph{Domain-native representations improve geometric and layout fidelity.}
CSG geometry preserves stepped bores, repeated holes, and the depth of exploded mechanical assemblies that flatten in 2D sketches. In Web UI edits, CSS layout and DOM checks preserve card alignment and text placement. These are cases where the representation itself supplies useful structure beyond additional code iterations.

\rparagraph{Grounding and draft consistency remain limiting factors.}
All eight domain-native runs pass their deterministic checks, yet a valid program can still reconstruct the wrong initial scene: a camera can crop source components, or the program can introduce inconsistency in the unedited areas (see in Figure \ref{fig:antigravity}). Rigid 3D drafts can also replace photographic regions when passed to the image generator, while an HTML/CSS edit can change panel proportions between $P_0$ and $P_1$. The agent's visual self-inspection does not reliably catch every such error. Thus, domain checks improve internal consistency without ensuring that the draft matches the source or preserves unedited content.

\rparagraph{Agentic tool use adds substantial observed wall-clock time.}
The eight runs require repeated visual inspections and, with domain-native code, geometry or DOM checks and rendering (Table~\ref{tab:app_v2c_harness}). Their mean recorded time is 347.8\,s with 2D drafts and 643.4\,s with domain-native drafts. These small-sample wall-clock measurements may include resource waits; they describe the evaluated runs rather than an intrinsic latency cost of either representation.

\begin{table*}[th]
\centering
\caption{\textbf{Tool use and observed time in agentic editing.} Per-case means; \emph{checks} are geometry or DOM validations. Totals may include resource waits.}
\label{tab:app_v2c_harness}
\small
\begin{tabular}{@{}l rr rrrr@{}}
\toprule
& \multicolumn{2}{c}{\textbf{2D \texttt{Matplotlib}}} & \multicolumn{4}{c}{\textbf{Domain-native code}} \\
\cmidrule(lr){2-3} \cmidrule(lr){4-7}
\textbf{Cases} & \textbf{Inspections} & \textbf{Total (s)} & \textbf{Checks} & \textbf{Inspections} & \textbf{Render (s)} & \textbf{Total (s)} \\
\midrule
3D CAD (5) & 81.6 & 367.3 & 91.2 & 77.6 & 123.8 & 747.1 \\
Web UI (3) & 58.7 & 315.2 & 17.7 & 35.7 & 26.2 & 470.6 \\
All (8) & 73.0 & 347.8 & 63.6 & 61.9 & 87.2 & 643.4 \\
\bottomrule
\end{tabular}
\end{table*}

\section{Per-Benchmark Results}
\label{app:breakdowns}

\subsection{R2I-Bench}
\label{app:r2i_full}

\begin{table}[!htb]
\centering
\caption{\textbf{R2I-Bench results by category.} Cells show weighted score (\%); bottom rows show \texttt{CAP (Best-of-3)} route shares. Bold marks the best result in each tier.}
\label{tab:app_r2i_categories}
\small
\setlength{\tabcolsep}{4pt}
\resizebox{\textwidth}{!}{%
\begin{tabular}{@{}l c ccccc ccccc c@{}}
\toprule
\textbf{Method} & $N_{\text{gen}}$ & \textbf{Numer.} & \apphead{\textbf{Sym.}}{\textbf{Math}} & \textbf{Mix 1} & \textbf{Mix 2} & \textbf{Comp.} & \textbf{Logic 1} & \textbf{Logic 2} & \apphead{\textbf{Role}}{\textbf{Rev.}} & \textbf{Causal} & \textbf{Common.} & \textbf{Overall} \\
\midrule
Direct             & 1 & 65.2 & 74.3 & 79.4 & 96.7 & 77.0 & 93.2 & 84.9 & 95.0 & 95.0 & 95.9 & 83.59 \\
Text-Plan          & 1 & 71.8 & 78.1 & 98.2 & 97.3 & 81.8 & 91.3 & \textbf{91.6} & 95.0 & 95.7 & \textbf{96.2} & 86.98 \\
CAP-Text           & 1 & 66.5 & 63.0 & 97.2 & 96.1 & 77.6 & 86.2 & 86.2 & \textbf{98.0} & \textbf{96.3} & 95.6 & 81.07 \\
CAP-Draft          & 1 & \textbf{84.6} & \textbf{89.0} & \textbf{98.6} & \textbf{98.2} & \textbf{87.0} & 93.3 & 91.3 & \textbf{98.0} & 96.2 & 95.0 & \textbf{91.22} \\
\textbf{CAP-Route} & 1 & 80.0 & 88.8 & 97.2 & 97.2 & 84.0 & \textbf{94.3} & 90.2 & \textbf{98.0} & 96.0 & 95.4 & 90.24 \\
\midrule
Pixel Re-Edit       & 2 & 84.8 & 87.1 & 98.0 & 98.3 & 84.9 & 94.4 & \textbf{95.7} & \textbf{98.0} & 96.3 & 96.8 & 91.85 \\
Pixel Re-Sample     & 2 & 83.2 & 91.0 & 98.0 & 98.4 & 87.9 & 91.6 & 94.2 & \textbf{98.0} & 96.2 & 96.9 & 92.59 \\
Best-of-3 Text-Plan & 3 & 84.1 & 88.6 & 98.0 & \textbf{98.6} & 87.1 & 93.7 & 94.9 & 95.0 & \textbf{97.3} & 97.1 & 92.32 \\
\textbf{CAP (Best-of-3)} & 3 & \textbf{91.1} & \textbf{94.9} & \textbf{98.6} & \textbf{98.6} & \textbf{89.9} & \textbf{94.8} & 94.2 & \textbf{98.0} & 97.2 & \textbf{97.4} & \textbf{94.80} \\
\midrule
\multicolumn{13}{@{}l}{\emph{Route chosen by the \texttt{CAP (Best-of-3)} selector (\%)}} \\
Text-Plan  & & 39.2 & 30.9 & \multicolumn{2}{c}{50.0} & 38.1 & 44.7 & 55.3 & 0.0   & 42.4 & 55.8 & 44.9 \\
CAP-Text   & & 27.6 & 18.0 & \multicolumn{2}{c}{30.0} & 31.6 & 20.0 & 25.4 & 100.0 & 33.1 & 27.1 & 25.4 \\
CAP-Draft  & & 33.2 & 51.1 & \multicolumn{2}{c}{20.0} & 30.3 & 35.3 & 19.3 & 0.0   & 24.5 & 17.1 & 29.6 \\
Code total & & 60.8 & 69.1 & \multicolumn{2}{c}{50.0} & 61.9 & 55.3 & 44.7 & 100.0 & 57.6 & 44.2 & 55.1 \\
\bottomrule
\end{tabular}%
}
\end{table}

\noindent Table~\ref{tab:app_r2i_categories} breaks down 2,968 R2I-Bench instances by category. Drafts help most where the image must show exact counts or layouts. Relative to \texttt{Text-Plan}, \texttt{CAP-Draft} gains 12.8 points on \emph{Numerical}, 10.9 on \emph{Symbolic Mathematical}, and 5.2 on \emph{Compositional}. The \texttt{CAP (Best-of-3)} selector follows the same pattern, choosing a code route for 69.1\% of \emph{Symbolic Mathematical}, 61.9\% of \emph{Compositional}, and 60.8\% of \emph{Numerical} prompts, but for only 44.2\% of \emph{Commonsense} prompts.

\subsection{IGenBench}
\label{app:igen_full}

\begin{table}[!htb]
\centering
\caption{\textbf{IGenBench results.} (a) Question and instance accuracy; (b) overall accuracy on selected chart types. Bold marks the best result in each tier.}
\label{tab:app_igen_metrics}
\small
\begin{tabular}{@{}l c ccc ccc@{}}
\multicolumn{8}{@{}l}{\textbf{(a) Sub-metrics}} \\
\toprule
& & \multicolumn{3}{c}{\textbf{Question Accuracy (\%)}} & \multicolumn{3}{c}{\textbf{Instance Accuracy (\%)}} \\
\cmidrule(lr){3-5} \cmidrule(lr){6-8}
\textbf{Method} & $N_{\text{gen}}$ & Overall & Factual & Visual & $\text{i\_acc}$ & Factual & Visual \\
\midrule
Direct             & 1 & 88.05 & 85.21 & 90.89 & 31.02 & 34.32 & 64.36 \\
Text-Plan          & 1 & 86.79 & 83.98 & 89.60 & 28.38 & 32.01 & 62.38 \\
CAP-Text           & 1 & 82.59 & 76.68 & 88.50 & 21.71 & 22.70 & 60.20 \\
CAP-Draft          & 1 & 90.00 & \textbf{89.62} & 90.39 & 44.37 & \textbf{51.99} & 65.89 \\
\textbf{CAP-Route} & 1 & \textbf{90.41} & 89.57 & \textbf{91.26} & \textbf{44.92} & 51.15 & \textbf{66.89} \\
\midrule
Pixel Re-Edit       & 2 & 91.31 & 88.86 & 93.77 & 42.11 & 45.07 & 75.00 \\
Pixel Re-Sample     & 2 & 91.18 & 88.55 & 93.81 & 40.46 & 42.43 & 75.66 \\
Best-of-3 Text-Plan & 3 & 91.41 & 88.59 & \textbf{94.22} & 40.00 & 41.97 & \textbf{76.39} \\
\textbf{CAP (Best-of-3)} & 3 & \textbf{91.99} & \textbf{90.29} & 93.69 & \textbf{44.92} & \textbf{49.18} & 73.77 \\
\bottomrule
\end{tabular}

\vspace{4mm}
\begin{tabular}{@{}l ccccccc@{}}
\multicolumn{8}{@{}l}{\textbf{(b) Chart types (Overall, \%)}} \\
\toprule
\textbf{Method} & \textbf{Treemap} & \textbf{Pie} & \textbf{Heatmap} & \textbf{Line} & \textbf{Prop.\ Area} & \textbf{Donut} & \textbf{Diverging Bar} \\
\midrule
Direct             & 78.2 & 85.9 & 79.3 & 86.5 & 83.4 & 87.7 & 92.6 \\
\textbf{CAP-Route} & \textbf{91.4} & \textbf{97.3} & \textbf{90.1} & \textbf{95.3} & \textbf{91.3} & \textbf{93.5} & \textbf{98.0} \\
$\Delta$           & +13.2 & +11.4 & +10.8 & +8.8 & +7.9 & +5.8 & +5.4 \\
\bottomrule
\end{tabular}
\end{table}

\noindent Table~\ref{tab:app_igen_metrics} splits 305 IGenBench instances across 30 chart types into factual and visual questions. \texttt{Direct} and \texttt{Text-Plan} pass all visual questions on 62--64\% of charts but all factual questions on only 32--34\%, because a text description does not stop the generator from distorting bar lengths, sector angles, or numbers. Rendering the chart with \texttt{Matplotlib} first raises factual instance accuracy from 32.01\% for \texttt{Text-Plan} to 51.15\% for \texttt{CAP-Route}, and $\text{i\_acc}$ from 28.38\% to 44.92\%. The largest gains are on charts where area or angle encodes the data, such as treemaps, pie charts, and heatmaps (part~b). In \texttt{CAP (Best-of-3)}, the selector picks \texttt{CAP-Draft} for 41.6\% of instances, \texttt{CAP-Text} for 22.3\%, and \texttt{Text-Plan} for 36.1\%.

\subsection{UniREditBench}
\label{app:uniredit_full}

\begin{table}[!htb]
\centering
\caption{\textbf{UniREditBench sub-metrics.} The consistency judge does not see the ground-truth image; parentheses give sub-score weights. Bold marks the best result in each tier.}
\label{tab:app_uniredit_submetrics}
\small
\begin{tabular}{@{}l c ccc cccc@{}}
\toprule
& & \multicolumn{3}{c}{\textbf{Normalized (\%)}} & \multicolumn{4}{c}{\textbf{Judge Scores (1--5)}} \\
\cmidrule(lr){3-5} \cmidrule(lr){6-9}
\textbf{Method} & $N_{\text{gen}}$ & Score & Comp & Strict 5/5 & Origin & Reas.\ (0.5) & Cons.\ (0.3) & Plaus.\ (0.2) \\
\midrule
Direct             & 1 & 74.36 & 48.23 & 33.31 & 3.97 & 3.30 & 4.57 & 4.76 \\
Text-Plan          & 1 & 82.13 & 62.82 & 45.01 & 4.29 & 3.82 & 4.74 & 4.77 \\
CAP-Text           & 1 & 84.01 & 65.96 & 46.62 & 4.36 & 3.93 & \textbf{4.79} & 4.79 \\
CAP-Draft          & 1 & 83.69 & 68.18 & 46.48 & 4.35 & 3.97 & 4.69 & 4.77 \\
\textbf{CAP-Route} & 1 & \textbf{84.42} & \textbf{68.48} & \textbf{47.79} & \textbf{4.38} & \textbf{4.00} & 4.72 & \textbf{4.80} \\
\midrule
Pixel Re-Edit       & 2 & 87.00 & 73.11 & 53.00 & 4.48 & 4.12 & 4.88 & 4.78 \\
Pixel Re-Sample     & 2 & 87.12 & 73.11 & 51.96 & 4.48 & 4.12 & 4.89 & 4.79 \\
Best-of-3 Text-Plan & 3 & 88.06 & 73.81 & 54.74 & 4.52 & 4.18 & \textbf{4.92} & 4.79 \\
\textbf{CAP (Best-of-3)} & 3 & \textbf{90.60} & \textbf{79.99} & \textbf{60.02} & \textbf{4.62} & \textbf{4.37} & \textbf{4.92} & \textbf{4.81} \\
\bottomrule
\end{tabular}
\end{table}

\begin{table}[!htb]
\centering
\caption{\textbf{UniREditBench results by category.} Cells show official score (\%) and \texttt{CAP (Best-of-3)} route shares. Bold marks the best result in each pass tier.}
\label{tab:app_uniredit_categories}
\small
\setlength{\tabcolsep}{3.5pt}
\resizebox{\textwidth}{!}{%
\begin{tabular}{@{}l ccccc cccc cccc@{}}
\toprule
& \multicolumn{5}{c}{\textbf{Single-Pass ($N_{\text{gen}} = 1$)}} & \multicolumn{4}{c}{\textbf{Multi-Pass ($N_{\text{gen}} \ge 2$)}} & \multicolumn{4}{c}{\textbf{Best-of-3 Route (\%)}} \\
\cmidrule(lr){2-6} \cmidrule(lr){7-10} \cmidrule(lr){11-14}
\textbf{Category} & Direct & \apphead{Text-}{Plan} & \apphead{CAP-}{Text} & \apphead{CAP-}{Draft} & \apphead{CAP-}{Route} & \apphead{Pixel}{Re-Edit} & \apphead{Pixel}{Re-Sample} & \apphead{Best-of-3}{Text-Plan} & \apphead{CAP}{Best-of-3} & \apphead{Text-}{Plan} & \apphead{CAP-}{Text} & \apphead{CAP-}{Draft} & \apphead{Code}{Total} \\
\midrule
\multicolumn{14}{@{}l}{\emph{Game world (8 categories)}} \\
Maze      & 55.3 & 60.6 & 67.7 & \textbf{82.4} & 82.3 & 69.8 & 68.9 & 67.8 & \textbf{86.7} & 9.3 & 24.0 & 66.7 & 90.7 \\
Pacman    & 52.3 & 67.2 & 77.8 & 83.4 & \textbf{83.8} & 73.8 & 73.8 & 77.7 & \textbf{88.3} & 20.0 & 34.0 & 46.0 & 80.0 \\
Sokoban   & 51.6 & 56.9 & \textbf{76.1} & 73.0 & 70.7 & 80.8 & 79.8 & 76.8 & \textbf{89.2} & 18.0 & 44.7 & 37.3 & 82.0 \\
Word      & 87.4 & 94.5 & 95.0 & \textbf{96.8} & 95.6 & 99.4 & \textbf{99.6} & 99.2 & 99.2 & 27.3 & 29.3 & 43.3 & 72.7 \\
Sudoku    & 96.6 & \textbf{99.1} & 98.7 & 97.0 & 98.8 & 99.2 & 99.0 & \textbf{100.0} & \textbf{100.0} & 41.3 & 34.0 & 24.7 & 58.7 \\
Jewel2    & 52.7 & \textbf{84.6} & 84.5 & 80.8 & 82.3 & 91.8 & 91.8 & \textbf{94.5} & 93.6 & 32.0 & 34.7 & 33.3 & 68.0 \\
TicTacToe & 61.2 & \textbf{85.1} & 83.1 & 83.1 & 84.3 & 92.2 & 92.1 & 92.0 & \textbf{92.8} & 32.7 & 36.0 & 31.3 & 67.3 \\
Space     & 77.2 & 84.4 & \textbf{87.7} & 86.4 & 84.6 & \textbf{98.5} & 98.0 & 96.8 & 97.2 & 34.0 & 33.3 & 32.7 & 66.0 \\
\midrule
\multicolumn{14}{@{}l}{\emph{Real world (10 categories)}} \\
3D Reconstruction     & 55.0 & \textbf{73.3} & 64.7 & 67.8 & 66.6 & 77.3 & 79.6 & 81.0 & \textbf{81.7} & 38.7 & 28.7 & 32.7 & 61.3 \\
Material Modification & 91.8 & 92.7 & \textbf{93.3} & 90.6 & 92.9 & \textbf{94.3} & 93.1 & 94.2 & 94.2 & 29.3 & 42.7 & 28.0 & 70.7 \\
Mechanical Reaction   & 79.5 & 83.0 & 84.8 & 84.2 & \textbf{85.7} & 85.5 & 85.7 & \textbf{87.0} & \textbf{87.0} & 38.0 & 27.3 & 34.7 & 62.0 \\
Medium Interaction    & 82.4 & 85.1 & \textbf{86.3} & 85.8 & 85.4 & 87.4 & 87.5 & 88.5 & \textbf{90.0} & 34.7 & 30.0 & 35.3 & 65.3 \\
Motion State Change   & 77.2 & 78.0 & \textbf{78.8} & 77.5 & 76.6 & 80.8 & 82.2 & 81.4 & \textbf{82.5} & 36.0 & 31.3 & 32.7 & 64.0 \\
Pose Adjustment       & 87.1 & 87.7 & \textbf{88.4} & 83.3 & 87.1 & 89.6 & 89.0 & \textbf{91.4} & 91.2 & 31.3 & 37.3 & 31.3 & 68.7 \\
Spatial Arrangement   & 87.8 & \textbf{92.4} & 91.9 & 89.3 & 91.8 & 94.7 & 94.7 & 95.3 & \textbf{96.1} & 34.7 & 30.0 & 35.3 & 65.3 \\
Structural Integrity  & 79.9 & \textbf{81.6} & 81.3 & 81.5 & 80.7 & 81.2 & 81.9 & \textbf{84.1} & \textbf{84.1} & 33.3 & 27.3 & 39.3 & 66.7 \\
Temporal Evolution    & 82.8 & 89.0 & \textbf{89.1} & 85.0 & 88.5 & 87.6 & 86.9 & \textbf{90.5} & 89.6 & 39.3 & 39.3 & 21.3 & 60.7 \\
Viewpoint Transform.  & 78.2 & \textbf{82.7} & \textbf{82.7} & 78.4 & 81.6 & 82.1 & 84.6 & 86.7 & \textbf{87.7} & 32.7 & 39.3 & 28.0 & 67.3 \\
\midrule
All 18 categories & 74.36 & 82.13 & 84.01 & 83.69 & \textbf{84.42} & 87.00 & 87.12 & 88.06 & \textbf{90.60} & 31.3 & 33.5 & 35.2 & 68.7 \\
\bottomrule
\end{tabular}%
}
\end{table}

\noindent Tables~\ref{tab:app_uniredit_submetrics} and~\ref{tab:app_uniredit_categories} give sub-metrics and per-category scores for 2,700 UniREditBench instances, 150 per category. The sub-scores show how the routes differ. \texttt{CAP-Draft} has higher reasoning than \texttt{Text-Plan} (3.97 vs.\ 3.82) and a higher completion rate (68.18\% vs.\ 62.82\%), whereas \texttt{CAP-Text} keeps consistency higher than \texttt{CAP-Draft} (4.79 vs.\ 4.69) because the generator never sees a sketch. \texttt{CAP-Route}, which sends structured puzzles to drafts and real-world edits to text, has the best single-pass reasoning, plausibility, strict accuracy, and score. Per category, drafts help most on grid puzzles such as \texttt{Maze} and \texttt{Pacman}, while \texttt{Text-Plan} or \texttt{CAP-Text} is the best single-pass method on nine of the ten real-world categories. The \texttt{CAP (Best-of-3)} selector picks a code route on 68.7\% of all instances, and on 90.7\% of \texttt{Maze}, 82.0\% of \texttt{Sokoban}, and 80.0\% of \texttt{Pacman} instances.

\subsection{RISEBench}
\label{app:rise_full}

\begin{table}[!htb]
\centering
\caption{\textbf{RISEBench results by category.} Cells show weighted score (\%), raw 1--5 judge scores, and \texttt{CAP (Best-of-3)} route shares. Bold marks the best result in each tier.}
\label{tab:app_rise_full}
\small
\setlength{\tabcolsep}{3.5pt}
\begin{tabular}{@{}l c cccc cc cccc@{}}
\toprule
& & \multicolumn{4}{c}{\textbf{Category Score (\%)}} & \multicolumn{2}{c}{\textbf{Overall (\%)}} & \multicolumn{4}{c}{\textbf{Judge Scores (1--5)}} \\
\cmidrule(lr){3-6} \cmidrule(lr){7-8} \cmidrule(lr){9-12}
\textbf{Method} & $N_{\text{gen}}$ & Logical & Spatial & Temporal & Causal & Score & Strict & Origin & Reas. & Cons. & Plaus. \\
\midrule
Direct             & 1 & 40.4 & 82.4 & 88.2 & 95.0 & 77.16 & 56.09 & 4.09 & 4.01 & 4.68 & 4.81 \\
Text-Plan          & 1 & 69.1 & 88.1 & \textbf{92.3} & \textbf{96.8} & 86.84 & 71.23 & 4.47 & 4.42 & \textbf{4.85} & 4.86 \\
CAP-Text           & 1 & 65.1 & 88.3 & 91.5 & 96.2 & 85.53 & 67.50 & 4.42 & 4.36 & 4.78 & 4.87 \\
CAP-Draft          & 1 & \textbf{77.4} & 85.4 & 89.0 & 96.2 & 87.00 & 65.17 & 4.48 & 4.44 & 4.69 & 4.83 \\
\textbf{CAP-Route} & 1 & 76.2 & \textbf{90.8} & 91.3 & 95.5 & \textbf{88.66} & \textbf{74.09} & \textbf{4.55} & \textbf{4.46} & 4.84 & \textbf{4.91} \\
\midrule
Pixel Re-Edit       & 2 & 71.0 & \textbf{92.3} & \textbf{93.4} & 94.9 & 88.17 & 71.11 & 4.53 & 4.48 & 4.88 & 4.86 \\
Pixel Re-Sample     & 2 & 75.3 & \textbf{92.3} & 91.4 & 96.5 & 89.15 & 71.03 & 4.57 & 4.49 & 4.89 & 4.86 \\
Best-of-3 Text-Plan & 3 & 76.4 & 91.1 & 92.5 & \textbf{97.8} & 89.65 & 75.21 & 4.59 & 4.51 & 4.84 & 4.87 \\
\textbf{CAP (Best-of-3)} & 3 & \textbf{81.3} & \textbf{92.3} & 93.2 & 96.8 & \textbf{91.05} & \textbf{77.50} & \textbf{4.64} & \textbf{4.58} & \textbf{4.92} & \textbf{4.88} \\
\midrule
\multicolumn{12}{@{}l}{\emph{Route chosen by the \texttt{CAP (Best-of-3)} selector (\%)}} \\
Text-Plan  & & 36.5 & 35.0 & 43.5 & 38.9 & 38.3 & & & & & \\
CAP-Text   & & 24.7 & 33.0 & 28.2 & 34.4 & 30.3 & & & & & \\
CAP-Draft  & & 38.8 & 32.0 & 28.2 & 26.7 & 31.4 & & & & & \\
Code total & & 63.5 & 65.0 & 56.5 & 61.1 & 61.7 & & & & & \\
\bottomrule
\end{tabular}
\end{table}

\noindent Table~\ref{tab:app_rise_full} breaks 360 RISEBench instances down by category. On \emph{Logical} instances (tic-tac-toe, Sudoku, sequence completion, and circuit puzzles), \texttt{CAP-Draft} gains 8.3 points over \texttt{Text-Plan}. Drawing 2D drafts for every \emph{Spatial}, \emph{Temporal}, and \emph{Causal} edit, however, lowers consistency from 4.85 to 4.69 and strict accuracy to 65.17\%. \texttt{CAP-Route} keeps most of the logical gain, raises \emph{Spatial} from 85.4\% to 90.8\% by routing 3D edits to \texttt{Three.js}, and sends temporal and causal edits to text. This restores consistency to 4.84 and lifts strict accuracy to 74.09\%.

\section{Prompt Templates}
\label{app:prompts}

\lstset{basicstyle=\scriptsize\ttfamily, breaklines=true, columns=fullflexible, upquote=true, frame=single, backgroundcolor=\color{gray!6}}

Braces stand for instance content filled in at runtime, such as the instruction or the target conditions returned by Stage~0, and \texttt{[...]} marks omitted text for simplicity. The \texttt{Task Rules} line is present only when the instance provides rules. Editing examples come from UniREditBench and generation examples from R2I-Bench unless noted otherwise. Retry budgets and the fallback rule are described in Appendix~\ref{app:routing_impl}.

\subsection{Stage 0: Task Specification and Routing}
\label{app:prompt_routing}

In \texttt{CAP-Route}, its \texttt{computational\_need} and \texttt{policy\_language} fields select the route. For generation, no reference visual is attached and the prompt asks only for \texttt{target\_conditions}. The IGenBench version asks these conditions to cover exact titles, labels, data values, layout, and font sizing.

\begin{lstlisting}[caption={Stage~0 task specification for editing.}, label={lst:stage0}]
You are the task-specification stage in an executable visual reasoning system.
The reference visual is attached.

Analyze the user instruction and the reference visual to establish the immutable ground-truth specifications for this task.

User instruction: {instruction}
Task Rules: {rules}

Governing Rules & Consequential End-States: Derive target conditions that mandate the complete consequential end-state and all rule-governed state changes (following any stated Task Rules or intuitive physical laws, such as material deformation, fractures, or trajectory changes), rather than only the triggering operation or passive contact.

Deconstruct the task into:
1. "computational_need": Assess whether fulfilling this edit requires programmatic computation (e.g. geometric rearrangement, grid/cell coordinates). Return true if algorithmic/spatial computation is needed. Return false if the edit is purely qualitative styling, global color/lighting/filter changes, or texture/material alterations with zero spatial logic, OR if the change involves fine-grained visual details that are intractable to reconstruct programmatically (e.g. delicate gestures, soft deformable dynamics, organic textures, intricate anatomical postures). 
2. "computational_reasoning": A concise 1-sentence explanation of why programmatic code computation is or is not needed.
3. "policy_language": When computational_need is true, choose the programmatic medium based on coordinate space and physics:
   - "threejs": Choose for continuous 3D transformations (camera elevation/azimuth/orbiting, perspective changes) and continuous 3D multi-object spatial arrangement requiring 3D perspective depth, Euclidean coordinates, and directional lighting.
   - "python": Choose for 2D manipulations (e.g., discrete grids, board games, 2D charts, or coordinate plots).
4. "representation_reasoning": A concise 1-sentence explanation of why threejs or python is appropriate for this coordinate space.
5. "reconstruction_scope": Key entities, structural components, active subjects/tools, and spatial context in the reference visual needed for the task (their starting shapes, constituent parts, coordinate bounds, and spatial arrangement).
6. "target_conditions": Concrete visual target conditions and verifiable invariant states required to fulfill the instruction (subjects, counts, final spatial arrangements, or goal state invariants). [...] Do NOT guess or prescribe unverified step-by-step intermediate coordinate trajectories or speculative solution sequences--leave computational solving to the program.

Return exactly one JSON object matching this schema:
[...]
\end{lstlisting}

\subsection{Stage 1: Scene Reconstruction}
\label{app:prompt_stage1}

Listing~\ref{lst:stage1} reconstructs the source image as a 2D Python program. The 3D version asks for a self-contained \texttt{Three.js} page and requires the camera to sit inside a marked block, \texttt{CAMERA SETUP (LOCKED AFTER ATTEMPT 0)}, so that repairs keep the first viewpoint.

\begin{lstlisting}[caption={Stage~1 reconstruction with the 2D Python contract.}, label={lst:stage1}]
You are the initial-sketch reconstruction stage in an executable visual reasoning system.
The reference visual is attached. Reconstruct the visual scene from the reference visual into clean, executable Python drawing code, capturing starting geometry, canonical proportions, constituent sub-components, and spatial arrangement. Do NOT leave the canvas background empty, black, or transparent. Do NOT replicate fine-grained visual details such as intricate textures or micro-contours.

Task Rules: {rules}

Selected elements to reconstruct: {reconstruction_scope}

STRICT RECONSTRUCTION DIRECTIVES:
1. Scene Layout & Visual Grounding:
   - Reconstruct the scene from the reference visual, capturing the primary entities, their supporting surfaces, and overall layout.
   [...]
2. Hierarchical Structural Decomposition:
   - Deconstruct complex or multi-part entities into their constituent structural units (e.g. discrete cells in a grid, individual cubes in a 3D voxel structure, distinct links/joints/actuators in an articulated entity, corridors/walls in a maze, nodes/ports in a diagram).
[...]

RECONSTRUCTION STRATEGY:
1. Spatial Grounding: First, briefly state the spatial anchors, coordinate boundaries (clarifying Y-axis orientation: Matplotlib (0,0) is bottom-left with Y upward, or invert Y if aligning with image pixels), relative positions, depth layers (`zorder`), and constituent sub-components of all selected entities in your coordinate space.
2. Code Implementation: Then output the complete Python program defining `build_scene()`, `render_scene()`, and `render_program()`.

Write an editable scene model:
- `build_scene() -> dict`: returns a dictionary with `scene["entities"]` mapping entity IDs to their geometry and style data.
- `render_scene(scene: dict)`: renders the scene and returns a Matplotlib Figure or Pillow Image.
- `render_program(inputs: dict, source_assets: list[dict], render_spec: dict) -> dict`: adapts `render_scene(build_scene())` into `{"fig": figure}` or `{"image": image}`.
[...]
Do not import base64, tempfile, os, sys, pathlib, subprocess, __main__, or network
libraries, or any library outside this allowlist: PIL, matplotlib, mpl_toolkits, numpy, collections,
copy, decimal, fractions, functools, io, itertools, json, math, random, re, statistics, typing.
All required functions and helpers must be defined directly in the code (or are already in global scope from the current scene). Reference files and pixels are
unavailable to the program; `source_assets` contains metadata only.
[...]
\end{lstlisting}

\subsection{Stage 2: Control Programs}
\label{app:prompt_stage2}

In editing, Stage~2 receives the verified Stage~1 program and writes only \texttt{transform\_scene} and, optionally, \texttt{render\_extension} (Listing~\ref{lst:stage2_edit}). In generation there is no Stage~1, and the prompt asks for one complete program (Listing~\ref{lst:stage2_gen}). The IGenBench version replaces the seven planning rules with four rules for chart layout: the program fixes all positions, font sizes, and line breaks, keeps every text label inside its container, and leaves maps, logos, and other complex artwork as placeholder silhouettes for the generator. When a draft fails verification, the repair prompt restates the task, adds the verifier's reasoning and findings, attaches the previous candidate, and asks for a complete replacement rather than a patch.

\begin{lstlisting}[caption={Stage~2 transformation for 2D editing.}, label={lst:stage2_edit}]
You are the universal code-as-policy planning stage. Apply the requested change to the current-scene program as an executable Python control.

Instruction: {instruction}
Task Rules: {rules}
Conditions to show: {target_conditions}
Output guidance: Render a clean editable visual draft. Use a plain canvas, well-decomposed constituent sub-components, clear boundaries, and exact geometry. For physical scenes, render text only when it is an in-scene physical element (e.g. text on a screen, document, or sign); do not add illustrative callouts, step badges, or pointer arrows. Avoid explanatory paragraphs, decorative backgrounds, and copied source imagery.
Runtime source access policy: reference_only; no source file path is available.
A rendered preview of the current-scene sketch is attached after the reference visual.

POLICY PLANNING & TARGET GENERATION:
1. Spatial Precision & Action Accuracy:
   - Carefully determine the spatial coordinates, alignments, relative positions, and movements of all affected entities.
   - Ensure physical and geometric accuracy: interacting, modified, or placed elements must align correctly in position and action movement without unintended overlaps, collisions, clipping, or displacement errors.
[...]
3. Ground-truth preservation & Edit Scope:
   - Carefully analyze what the instruction specifically asks to edit versus what must remain intact. If the instruction indicates that certain parts or targets are already fulfilled or only asks to modify a specific subset of elements, views, or properties, preserve the fulfilled/unaffected parts intact without unrequested alterations.
[...]
5. Algorithmic Problem Solving & Programmatic Constraint Search: For discrete, rule-governed, navigational, or constraint-satisfaction tasks (such as pathfinding, puzzle moves, or deducing missing/extra elements to match target projections or counts):
   - Do NOT guess or hardcode candidate coordinates mentally in advance.
   - Write an explicit programmatic search loop directly inside `transform_scene()` to test candidate coordinates or actions against the rules/projections (e.g. iterating candidate positions, testing face-connectivity or validity, computing resulting projections, and selecting the candidate that satisfies all constraints).
   - When drawing a path or route, visualize it as a continuous line rather than filling grid cells.

Return Python code defining:
1. `def transform_scene(scene: dict) -> dict`:
   Modify entities in `scene["entities"]` to reflect the change while preserving unchanged entities and camera perspective.
2. (Optional) `def render_extension(scene: dict, rendered)`:
   If new visible geometry needs to be drawn on top of `rendered` (the output of `render_scene(scene)`), draw and return it.

{import allowlist, as in Stage 1}

Current-scene code:
{stage1_program}
\end{lstlisting}

\begin{lstlisting}[caption={Stage~2 control program for generation (R2I-Bench).}, label={lst:stage2_gen}]
You are the universal code-as-policy planning stage. Write one complete executable visual control for a clean visual draft.

Instruction: {instruction}
Conditions to show: {target_conditions}
Output guidance: [...]
Runtime source access policy: reference_only; no source file path is available.

POLICY PLANNING & TARGET GENERATION:
1. Spatial Layout & Composition: Compose a balanced visual layout with clear hierarchy, natural framing, relative scale, and unified 3D perspective.
[...]
4. Coupled State Transitions & Invariant Assertions: Update all physically or logically dependent entities together (e.g. both a manipulated object and the interacting actor/tool; linked 2D/3D projections; cascading state changes). Programmatically derive transitions and validate invariant constraints using explicit `assert` statements.
5. Consequential Physical Effects: For physical events, impacts, or material modifications, do not merely render static contact. Model the resulting physical state (e.g. fractures, deformation, dynamic trajectory, or momentum transfer) following intuitive physical laws or stated Task Rules.
[...]
7. Single Final Scene: For image generation tasks, depict exactly ONE cohesive visual scene of the final outcome--do not plan a multi-panel sequence, split-screen comparison, or collage.

Return complete Python source defining:
def render_program(inputs: dict, source_assets: list[dict], render_spec: dict) -> dict:
    ...

Code contract:
- A Python program must define `render_program(inputs, source_assets, render_spec)`.
- Return {"fig": fig, "guidance": "..."} for a Matplotlib figure or {"image": image, "guidance": "..."} for a Pillow image.
- "guidance": A concise 1-2 sentence refinement note (under 30 words) that:
  * Describes the specific spatial intention (e.g. exactly which entities, parts, or elements move, rotate, or are placed to which coordinates, cells, or regions) rather than a general description; and
  * States what coarse/placeholder elements are left for final rendering (e.g. photorealistic textures, lighting, material shaders, fine shape refinement).
[...]
{import allowlist, as in Stage 1}
\end{lstlisting}

\subsection{Draft Verification}
\label{app:prompt_stage3}

The verifier sees rendered images only, never the code. Listing~\ref{lst:verifier} checks an editing draft against the source image and the Stage~1 sketch. When the draft passes, the same call writes the target description and rendering guidance used by the generator (Appendix~\ref{app:prompt_stage4}). The reconstruction check compares the Stage~1 sketch with the source image without the instruction and also rates the sketch as \texttt{faithful} or \texttt{unrecognizable}. The generation check sees only the candidate draft. Its criteria cover composition, surface support, and containment on R2I-Bench, and data encoding, text legibility and containment, and layout balance on IGenBench. If the last control attempt still fails, a contract-fallback prompt asks the model to ``salvage the best visible layout and state from the candidate draft'' and returns the same two fields.

\begin{lstlisting}[caption={Verification of an editing draft.}, label={lst:verifier}]
You are a visual verifier. Inspect the attached visuals only; do not infer success from code or hidden metadata.

Instruction: {instruction}
Task Rules: {rules}
Attached in order: reference visual, current-scene sketch, candidate draft.
Draft requirements: {target_conditions}
Critically evaluate the candidate draft by examining each perspective point by point in your `reasoning`:
1. Edit Precision & Spatial Alignment: Are the requested additions, removals, or transformations accurately targeted and positioned relative to the target entities in the scene without unintended drift or distortion?
2. Entity Structure & Proportions: Does the draft clearly depict the intended shape, posture, and geometric configuration of the modified/added target elements with natural proportions?
3. Completeness & Target Satisfaction: Are all requested target conditions, counts, and relationships visually represented and fulfilled?
4. Preservation: Preserve unchanged entities, layout, and important visible relationships from the current-scene sketch. Use the reference visual only to judge whether the current-scene sketch is a sound starting point; judge unchanged content primarily against that sketch.
5. Rule & Consequence Compliance: Strictly verify that all consequential state transitions--whether governed by explicit Task Rules or intuitive physical laws (such as material damage, fractures, motion dynamics, or state cascades)--are fully realized rather than halting at an inert intermediate state or superficial contact.
The draft is a standalone structural code blueprint / layout guide, not a finished photorealistic composite, and does NOT use the original image as a background canvas. [...] However, relative positioning, intended surface support, and scene cohesion are the authoritative purpose of the blueprint--do NOT excuse accidental levitation, entities resting on unintended objects, or disjointed collage cutouts. [...]

Return JSON only:
{"reasoning": "Step-by-step visual evaluation addressing each numbered perspective above.", "findings": [], "failure_type": "none", "passed": true, "confidence": 0.0, "target_description": "If passed: A concise description of the final target state of the edited entities (resulting pose, orientation, placement, visual attributes). [...] Empty string if failed.", "rendering_guidance": "If passed: A concise 1-sentence style note directing seamless visual consistency in the source image's native medium [...]. Empty string if failed."}

First provide `reasoning` examining the evaluation criteria point by point. Then list concrete `findings` (empty if passed; each finding must be a plain natural language sentence string describing the defect, NOT a nested JSON object or dictionary), set `failure_type` (`none` if passed; otherwise "representation", "criteria", or "reconstruction_scope"), set `passed` (true only when every applicable requirement and perspective is visibly met without visual defects) and `confidence` (a number from 0.0 to 1.0). Finally provide `target_description` then `rendering_guidance` (if passed; otherwise empty strings). Do not add fields.
\end{lstlisting}

\subsection{Generator Prompts}
\label{app:prompt_stage4}

Listing~\ref{lst:stage4} lists the prompts sent to $G_{\phi}$. The two fields in braces come from the verifier when a draft is used and from \texttt{Text-Plan} otherwise. \texttt{CAP-Text} uses the prompts without a draft, filled with the verifier's fields. The RISEBench runs use a later revision of the editing prompt, which also mentions consequential changes and asks for natural perspective, 3D volume, and lighting consistent with Image~2.

\begin{lstlisting}[caption={Generator prompts with and without a draft.}, label={lst:stage4}]
[Editing with a draft: Image 1 is the before-and-after panel, Image 2 is the source image]
Image 1 demonstrates an edit from initial sketch (left) to target sketch (right) indicated by the arrow. Apply this edit to Image 2 to generate the target image: "{target_description}". Rendering guidance: {rendering_guidance}

The target state configuration is illustrated in the right panel of Image 1. Render the intended modifications seamlessly with visual consistency matching Image 2 without leaving duplicate, leftover, or ghost entities and without draft sketch framing (including outer canvas margins, padding, or plot borders), while faithfully following the exact spatial placements and navigation trajectories shown in Image 1.

FIDELITY & STYLE INVARIANTS:
1. Faithfully match and preserve the visual medium, rendering style, and texture of Image 2.
2. Leave all unmodified regions visually identical to Image 2.
3. Strictly Single-Frame Output: Generate exclusively ONE single, continuous, full-bleed visual image of the final target scene. Do NOT generate split-screen comparisons, side-by-side frames, multi-panel grids, comic strips, or copy the header labels, banners, or arrows from Image 1.

[Editing without a draft: Text-Plan and CAP-Text]
Using the provided image, edit the image to depict: "{target_description}". Rendering guidance: {rendering_guidance}

FIDELITY & STYLE INVARIANTS:
Faithfully preserve the original image's visual medium, styling, and photographic/artistic quality. Preserve untouched background scenery, environment, and unedited subjects with pristine visual fidelity.

[R2I-Bench with a draft]
Redraw this rough vector layout reference of "{target_description}" as a natural image. {rendering_guidance}. Do not copy or overfit to the vector style, flat colors, crude shapes or unnatural visual scene.

[R2I-Bench without a draft]
Generate a high-quality, photorealistic image depicting: "{target_description}". Rendering guidance: {rendering_guidance}

[IGenBench with a draft]
Render a polished, modern graphic design infographic for: "{target_description}".

Strictly preserve the exact diagram structure, data values, bar proportions, node positions, connections, and relative layout from the blueprint without hallucinations. Do not hallucinate, invent, or add any new or extra text, labels, numbers, annotations, legend items, or axis labels--render only the exact text labels and markings explicitly shown in the blueprint or description. Replace and refine any coarse geometric proxies, placeholder shapes, or icon boxes into high-fidelity artwork. Specifically refine the placeholder elements from the blueprint: {rendering_guidance}. Polish with razor-sharp typography, enhanced font and text box sizing, and element spacing for effortless readability without overlap, overflow or occlusion, and a cohesive vector color palette.

[IGenBench without a draft]
Render a polished, modern graphic design infographic for: "{target_description}". Rendering guidance: {rendering_guidance}

Maintain clean typography, harmonious visual hierarchy, and a cohesive color palette.
\end{lstlisting}

\subsection{Baselines and Best-of-3 Selector}
\label{app:prompt_selector}

Listing~\ref{lst:textplan} is the \texttt{Text-Plan} prompt for editing. The generation versions attach no image and adapt the three reasoning rules to scene composition (R2I-Bench) or chart layout (IGenBench). \texttt{Pixel Re-Edit} and \texttt{Pixel Re-Sample} start from the \texttt{Text-Plan} output, generate an image, and inspect it with the verifier. A rejected image triggers the refinement prompt in Listing~\ref{lst:reedit}. \texttt{Pixel Re-Sample} changes the image roles to ``Your previous attempt is NOT attached; rely on the defect list below.'' and asks for ``a new edit of Image 1 from scratch''. Listing~\ref{lst:selector} is the \texttt{CAP (Best-of-3)} selector. Candidates are labeled with letters in a random order fixed per instance, and a \texttt{Task rules} line is added when the instance has rules.

\begin{lstlisting}[caption={\texttt{Text-Plan} for editing.}, label={lst:textplan}]
You are the direct target-state inference stage for image editing.
The source reference image is attached.

User instruction: {instruction}
Task Rules: {rules}

DIRECT TARGET STATE REASONING:
1. Active Modifications: Carefully identify which entities are added, modified, moved, recolored, or transformed based on the user instruction.
2. Target Entity Configurations: Explicitly specify their resulting spatial coordinates, poses, orientations, proportions, and visual appearances in the final edited scene.
3. Ground-Truth Invariant Preservation: State plainly that unedited background scenery, untouched objects, lighting environment, and native artistic/photographic medium must remain strictly unchanged.

CONTRACT REQUIREMENTS:
- "target_description": A concise, unambiguous description of the final target state of the edited entities (resulting pose, orientation, placement, visual attributes). Describe the target state directly--do NOT describe procedural edit steps, and do NOT repeat unchanged scene elements.
- "rendering_guidance": A concise 1-sentence style note directing seamless visual consistency in the source image's native medium (e.g. flat colors, crisp lines, and clean typography for digital/schematic graphics; sharp sprite boundaries and preserved coordinate labels for pixel art grids; or authentic textures and lighting for photographs).

Return exactly one JSON object matching this schema:
{
  "reasoning": "Step-by-step spatial, causal, or compositional reasoning analyzing the request and constraints...",
  "target_description": "Direct declarative description of the final target state...",
  "rendering_guidance": "Concise directives for downstream rendering style and fidelity..."
}
\end{lstlisting}

\begin{lstlisting}[caption={Refinement round of \texttt{Pixel Re-Edit} for editing.}, label={lst:reedit}]
You are performing a visual self-refinement pass. A previous attempt at this task was inspected and rejected.

User instruction: {instruction}
Task Rules: {rules}

TARGET STATE:
{target_description}
Rendering guidance: {rendering_guidance}

IMAGE ROLES:
- Image 1 is the original source image (the ground truth for everything the instruction does not change).
- Image 2 is your previous attempt, which contains the defects listed below.

DEFECTS IDENTIFIED IN THE PREVIOUS ATTEMPT:
{findings}

VISUAL VERIFIER DIAGNOSIS:
{verifier_reasoning}

DIRECTIVE:
Edit Image 2 so that it satisfies the target state. Correct ONLY the listed defects. Every region, object, colour, texture, and lighting condition that is already correct in Image 2 must be preserved, and all content the instruction does not mention must continue to match Image 1.

Output the corrected image only.
\end{lstlisting}

\begin{lstlisting}[caption={\texttt{CAP (Best-of-3)} selector for editing and generation.}, label={lst:selector}]
[Editing]
You are choosing the best of several attempts at the same image edit.

The FIRST image is the ORIGINAL. The remaining {n} images are candidate EDITED
versions of it, produced by different systems. They are shown in arbitrary order.

Instruction that was given: {instruction}
{rules_block}
Judge the candidates in this priority order:
1. **Instruction correctness** - does it actually make the change that was asked
   for, completely and accurately? This dominates; a candidate that gets the edit
   wrong loses regardless of how good it looks.
2. **Preservation** - is everything NOT mentioned by the instruction left
   unchanged (background, layout, identity, colours, unrelated objects)?
3. **Visual quality** - sharpness, coherence, absence of artifacts or distortion.

Candidates in order: {labels}

Respond with strictly valid JSON and nothing else:
{
  "choice": "<one of {labels}>",
  "confidence": <float between 0.0 and 1.0>,
  "reasoning": "<one or two sentences>"
}

[Generation]
You are choosing the best of several candidate images generated for the same prompt.

The {n} images are candidate generated versions produced by different systems, shown in arbitrary order.

Prompt / Instruction that was given: {instruction}
{rules_block}
Judge the candidates in this priority order:
1. **Instruction & Factual Correctness** - does it accurately satisfy every object count, spatial relation, mathematical/logical constraint, and compositional detail asked for in the prompt? This dominates; a candidate that misses counts or constraints loses regardless of how pretty it looks.
2. **Visual & Layout Clarity** - are all requested elements clearly visible, uncrowded, and properly arranged?
3. **Visual Quality** - sharpness, coherence, and absence of artifacts or distortion.
[...]
\end{lstlisting}

\input{figs/tex/appendix_image_gen_figures}
\input{figs/tex/appendix_image_editing_figures}
\input{figs/tex/appendix_conditioning_layout_comparison}
\input{figs/tex/appendix_2d_3d}
\input{figs/tex/appendix_qwen_image}
\input{figs/tex/appendix_video}
\input{figs/tex/appendix_negative_cases}
\input{figs/tex/appendix_antigravity}

%% file: figs/tex/appendix_image_gen_figures.tex
\begin{figure*}[t]
\centering
\includegraphics[width=\textwidth]{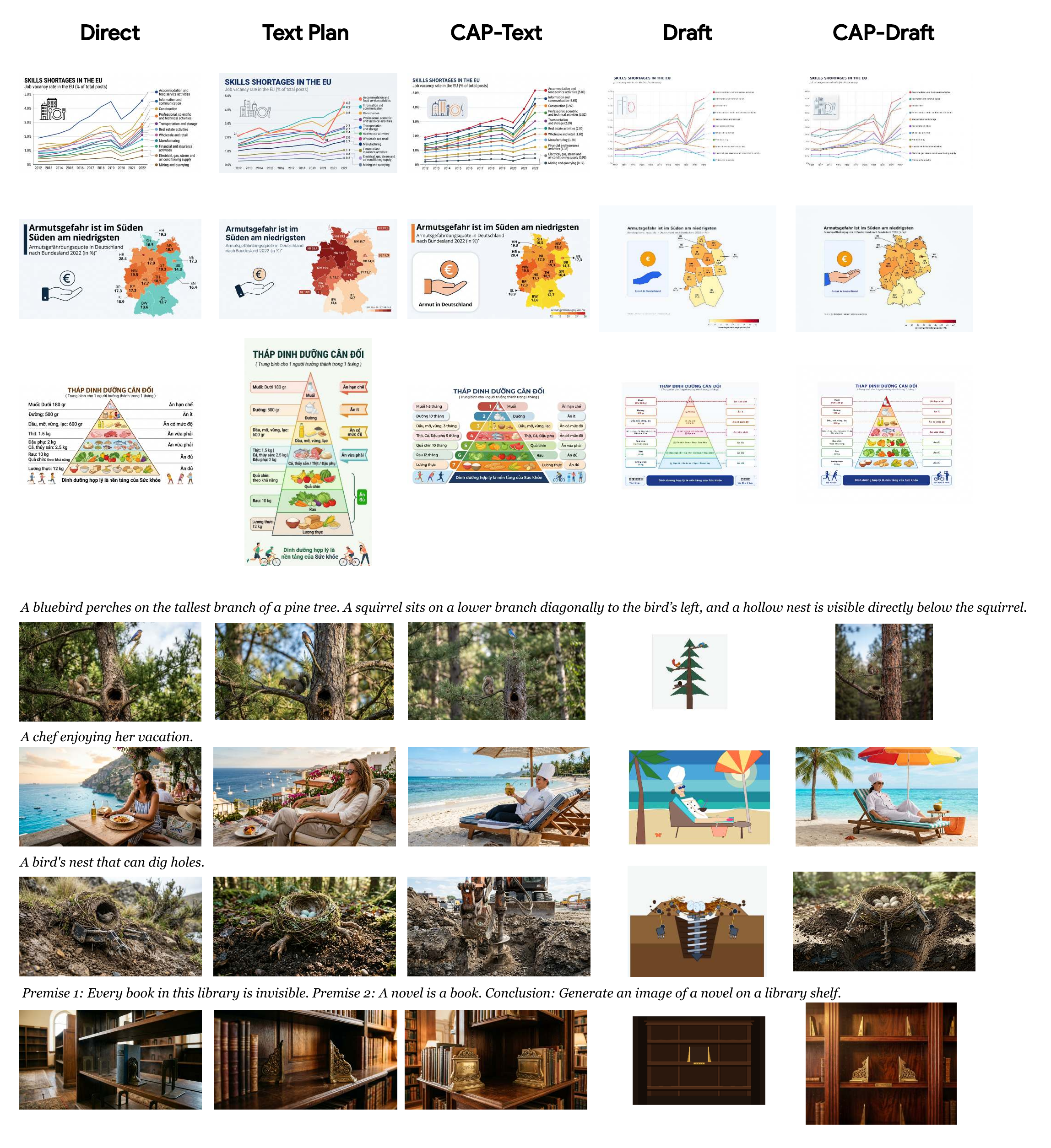}
\caption{\textbf{Examples for Image Generation Tasks.} }
\label{fig:image_gen_cases}
\end{figure*}

%% file: figs/tex/appendix_image_editing_figures.tex
\begin{figure*}[t]
\centering
\includegraphics[width=0.95\textwidth]{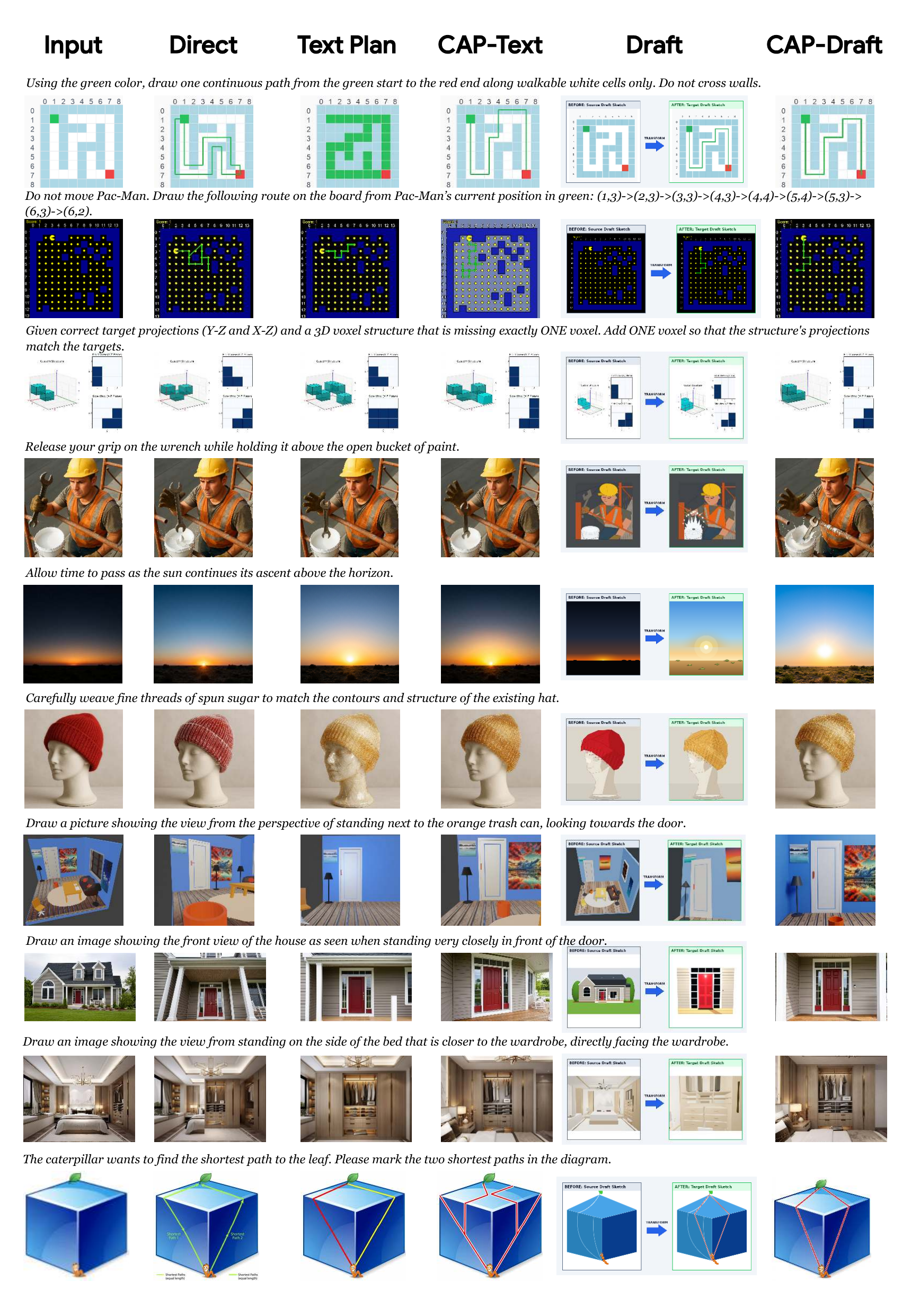}
\caption{\textbf{Examples for Image Editing Tasks.} }
\label{fig:image_edit_cases}
\end{figure*}

%% file: figs/tex/appendix_conditioning_layout_comparison.tex
\begin{figure*}[t]
\centering
\includegraphics[width=\textwidth]{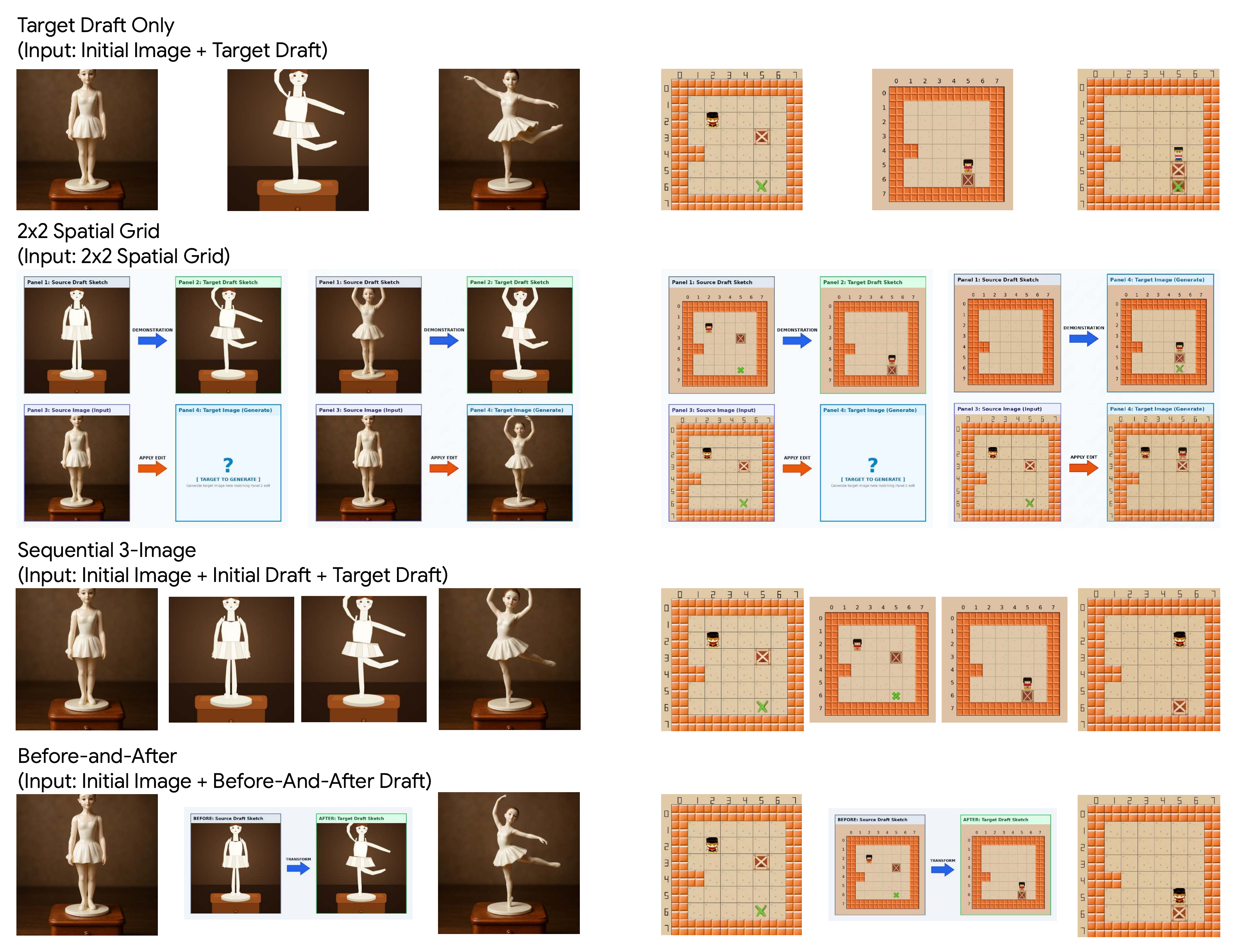}
\caption{\textbf{Comparison over Conditioning Layout for Image Editing Task.} }
\label{fig:conditioning_layout}
\end{figure*}

%% file: figs/tex/appendix_2d_3d.tex
\begin{figure*}[t]
\centering
\includegraphics[width=\textwidth]{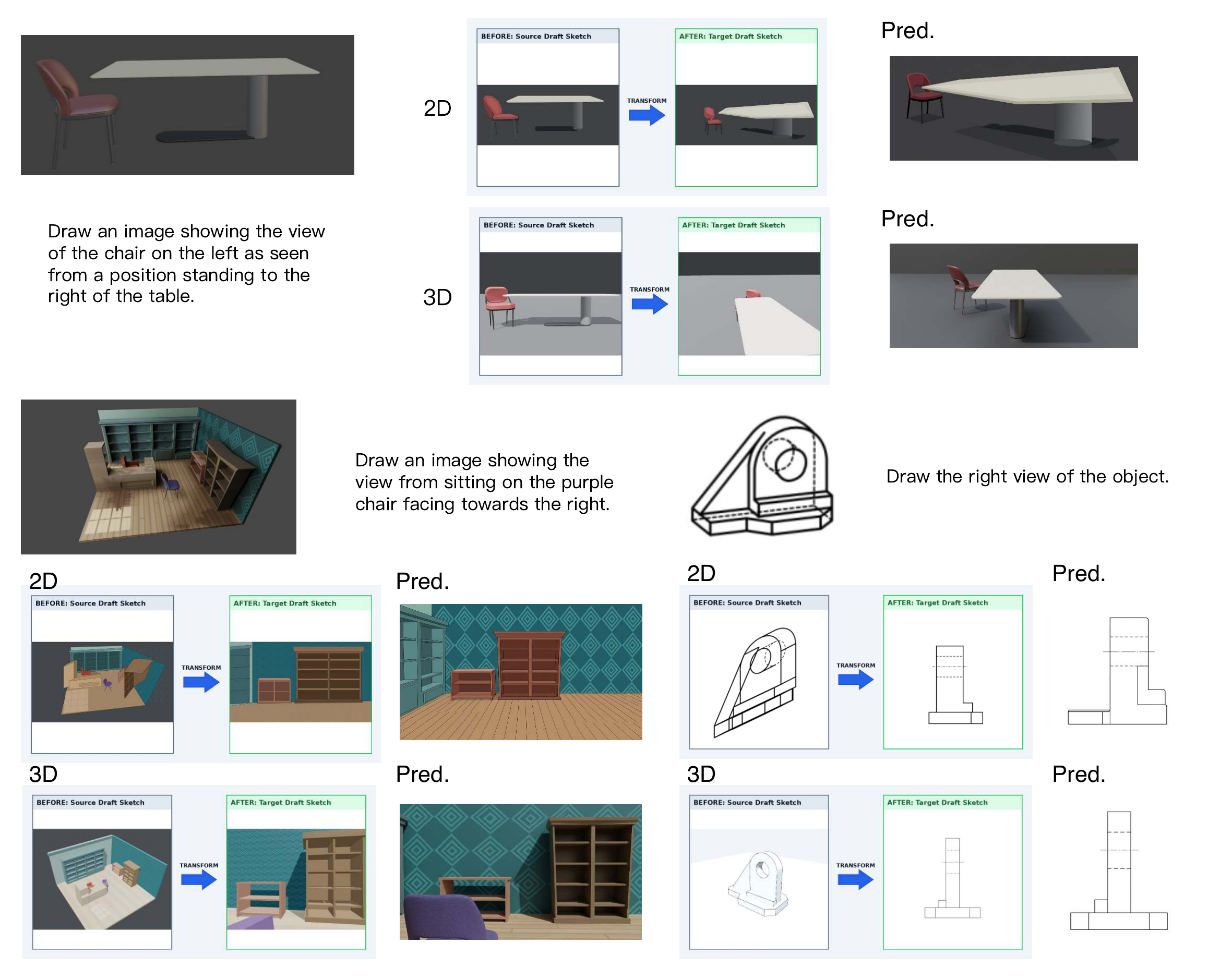}
\caption{\textbf{Comparison over 2D or 3D Drafts.} }
\label{fig:2d_3d}
\end{figure*}

%% file: figs/tex/appendix_qwen_image.tex
\begin{figure*}[t]
\centering
\includegraphics[width=\textwidth]{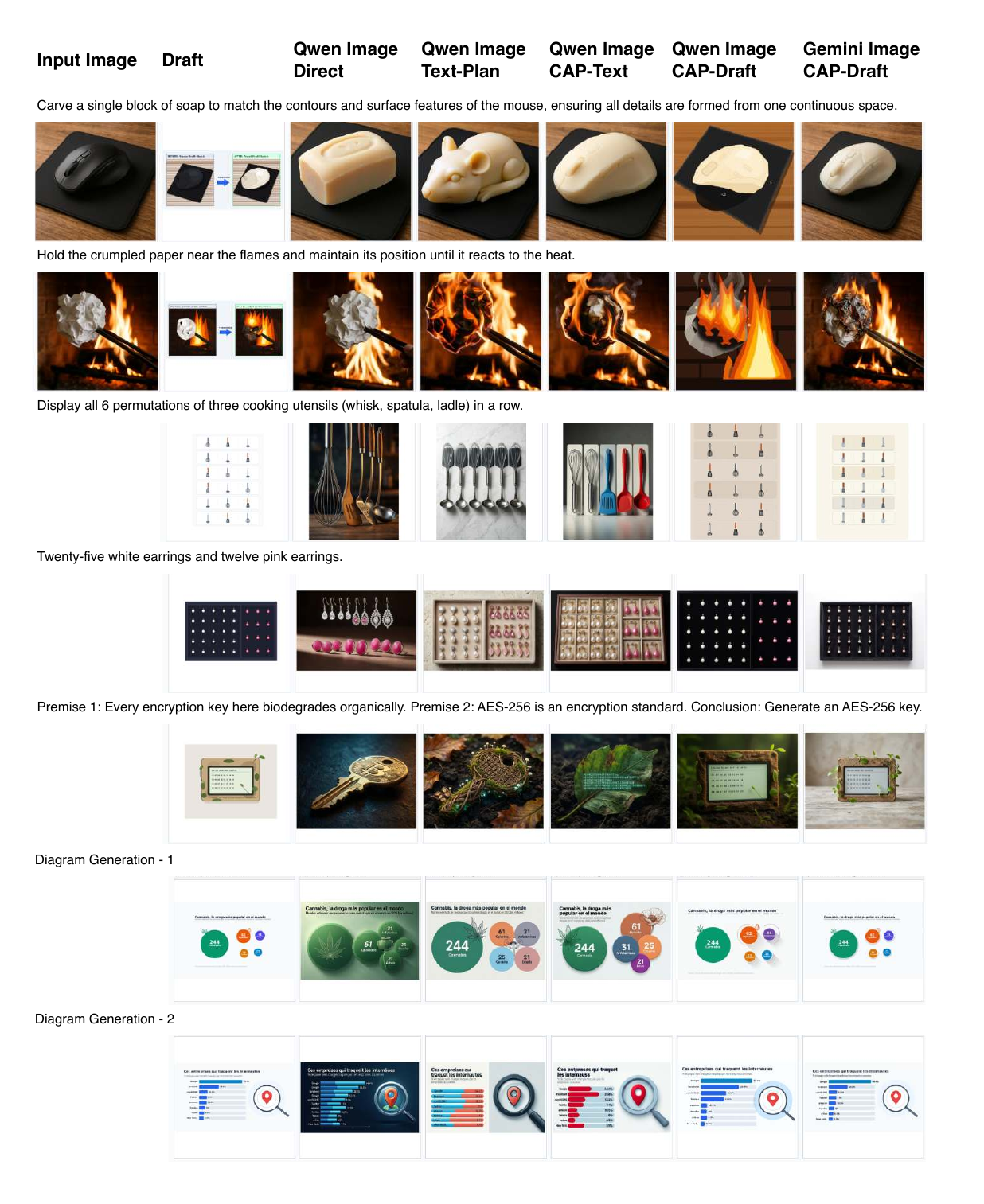}
\caption{\textbf{Examples with Open-Sourced Visual Generator (\texttt{Qwen-Image}).} }
\label{fig:qwen_image}
\end{figure*}

%% file: figs/tex/appendix_video.tex
\begin{figure*}[t]
\centering
\includegraphics[width=\textwidth]{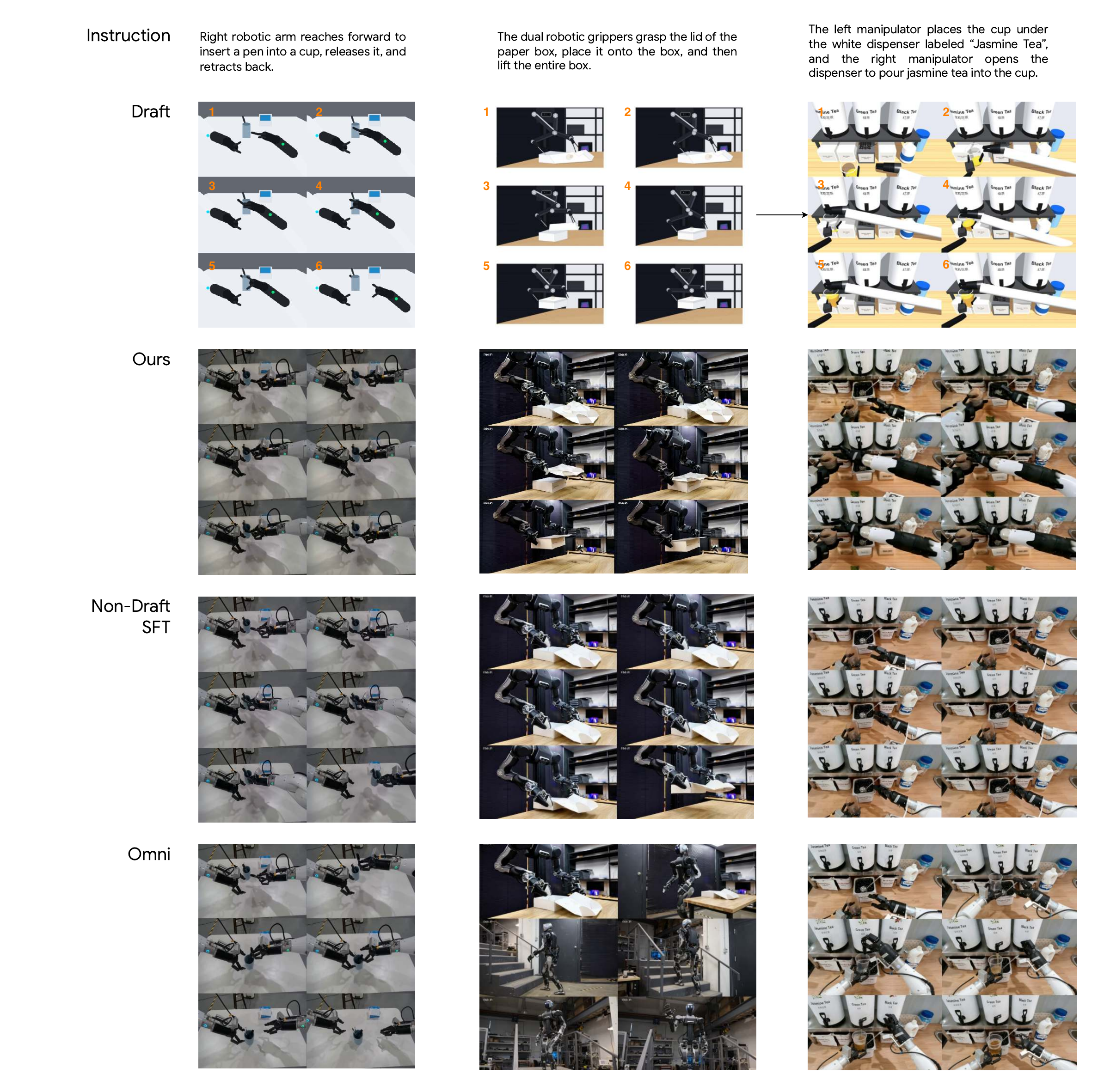}
\caption{\textbf{Qualitative Examples of Robotics Video Generation.} }
\label{fig:video_gen}
\end{figure*}

%% file: figs/tex/appendix_negative_cases.tex
\begin{figure*}[t]
\centering
\includegraphics[width=0.9\textwidth]{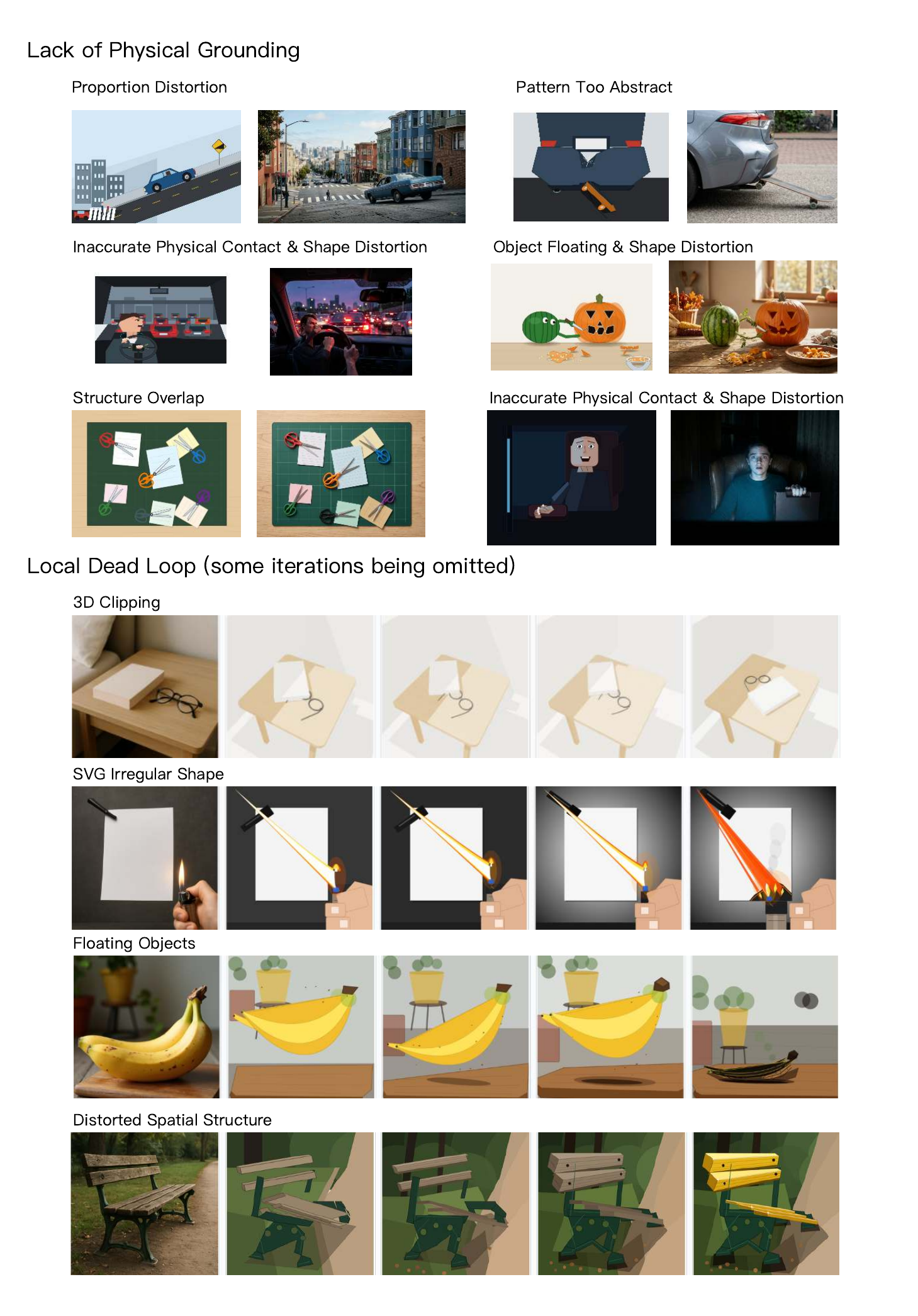}
\caption{\textbf{Qualitative Examples of Negative Cases for CAP.} }
\label{fig:negative_cases}
\end{figure*}

%% file: figs/tex/appendix_antigravity.tex
\begin{figure*}[t]
\centering
\includegraphics[width=0.8\textwidth]{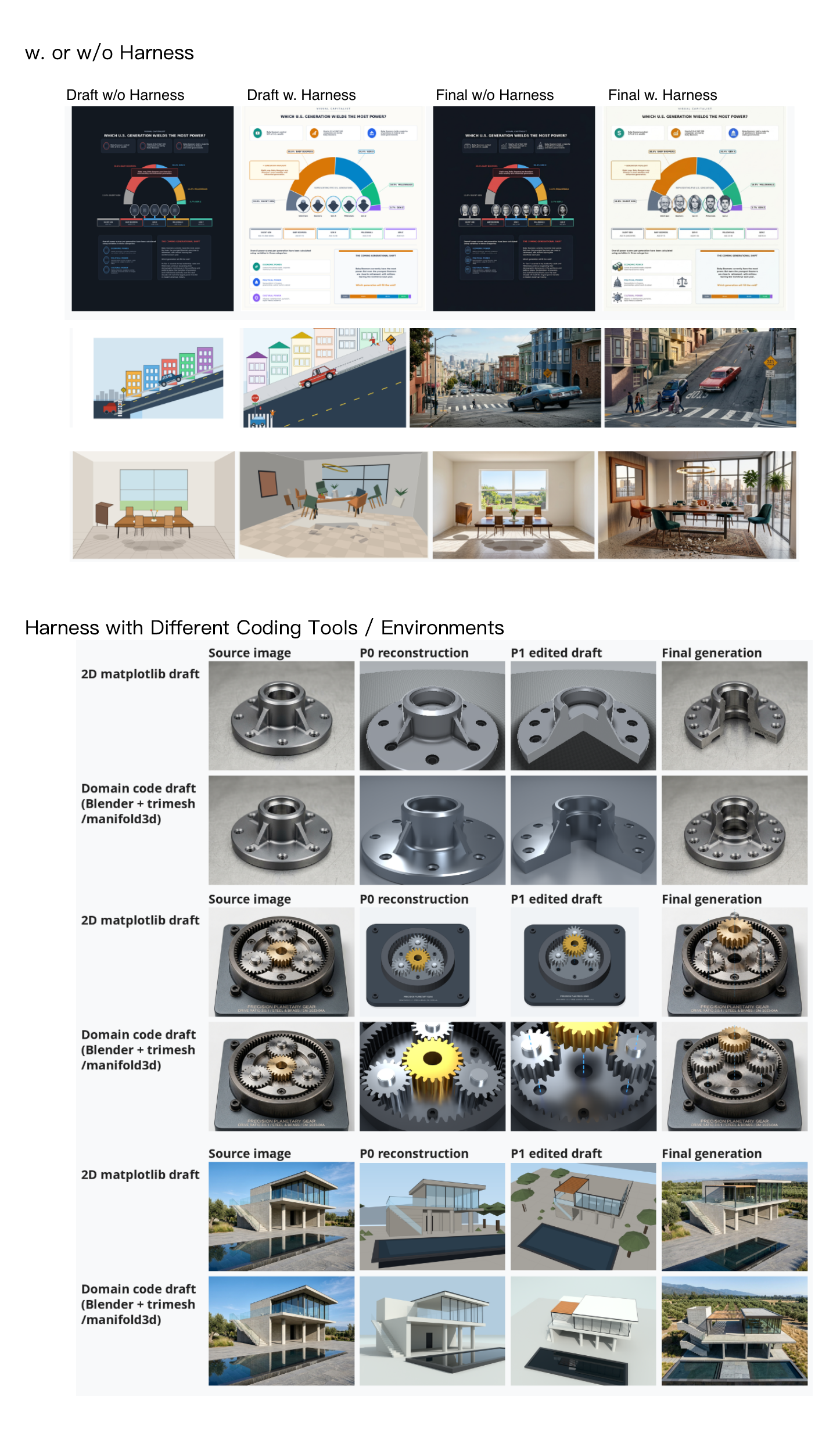}
\caption{\textbf{Qualitative Examples of CAP with Antigravity Coding Harness.} }
\label{fig:antigravity}
\end{figure*}

%% file: main.bbl
\begin{thebibliography}{40}
\providecommand{\natexlab}[1]{#1}
\providecommand{\url}[1]{\texttt{#1}}
\expandafter\ifx\csname urlstyle\endcsname\relax
  \providecommand{\doi}[1]{doi: #1}\else
  \providecommand{\doi}{doi: \begingroup \urlstyle{rm}\Url}\fi

\bibitem[{Anthropic}(2026)]{anthropic2026opus5}
{Anthropic}.
\newblock Introducing claude opus 5.
\newblock \url{https://www.anthropic.com/news/claude-opus-5}, July 2026.
\newblock Accessed: 2026-11-05.

\bibitem[Bar et~al.(2022)Bar, Gandelsman, Darrell, Globerson, and Efros]{bar2022visual}
A.~Bar, Y.~Gandelsman, T.~Darrell, A.~Globerson, and A.~A. Efros.
\newblock Visual prompting via image inpainting.
\newblock In \emph{Advances in Neural Information Processing Systems (NeurIPS)}, 2022.

\bibitem[Brooks et~al.(2023)Brooks, Holynski, and Efros]{brooks2023instructpix2pix}
T.~Brooks, A.~Holynski, and A.~A. Efros.
\newblock {InstructPix2Pix}: Learning to follow image editing instructions.
\newblock In \emph{Proceedings of the IEEE/CVF Conference on Computer Vision and Pattern Recognition (CVPR)}, 2023.

\bibitem[Chen et~al.(2025)Chen, Lin, Xu, Shen, Yao, Rimchala, Zhang, and Huang]{r2ibench}
K.~Chen, Z.~Lin, Z.~Xu, Y.~Shen, Y.~Yao, J.~Rimchala, J.~Zhang, and L.~Huang.
\newblock {R2I-Bench}: Benchmarking reasoning-driven text-to-image generation.
\newblock In \emph{Proceedings of the Conference on Empirical Methods in Natural Language Processing (EMNLP)}, 2025.

\bibitem[Chen et~al.(2026)Chen, Lin, and Zhang]{cwm}
Y.~Chen, G.~Lin, and C.~Zhang.
\newblock Code world model: Coding agent as world brain.
\newblock \emph{arXiv preprint arXiv:2608.25927}, 2026.

\bibitem[Du et~al.(2023)Du, Yang, Dai, Dai, Nachum, Tenenbaum, Schuurmans, and Abbeel]{du2023learning}
Y.~Du, S.~Yang, B.~Dai, H.~Dai, O.~Nachum, J.~B. Tenenbaum, D.~Schuurmans, and P.~Abbeel.
\newblock Learning universal policies via text-guided video generation.
\newblock In \emph{Advances in Neural Information Processing Systems (NeurIPS)}, 2023.

\bibitem[Ellis et~al.(2018)Ellis, Ritchie, Solar-Lezama, and Tenenbaum]{ellis2018learning}
K.~Ellis, D.~Ritchie, A.~Solar-Lezama, and J.~B. Tenenbaum.
\newblock Learning to infer graphics programs from hand-drawn images.
\newblock In \emph{Advances in Neural Information Processing Systems (NeurIPS)}, 2018.

\bibitem[Esser et~al.(2024)Esser, Kulal, Blattmann, Entezari, M{\"u}ller, Saini, Levi, Lorenz, Sauer, Boesel, et~al.]{esser2024scaling}
P.~Esser, S.~Kulal, A.~Blattmann, R.~Entezari, J.~M{\"u}ller, H.~Saini, Y.~Levi, D.~Lorenz, A.~Sauer, F.~Boesel, et~al.
\newblock Scaling rectified flow transformers for high-resolution image synthesis.
\newblock In \emph{International Conference on Machine Learning (ICML)}, 2024.

\bibitem[Fang et~al.(2026)Fang, Shao, Zhu, Xiao, Chen, Liu, Fu, Cao, Zhai, and Zha]{fang2026code}
Z.~Fang, Y.~Shao, K.~Zhu, J.~Xiao, S.~Chen, Y.~Liu, X.~Fu, Y.~Cao, W.~Zhai, and Z.-J. Zha.
\newblock Code plans, diffusion renders: Open-ended generative world modeling.
\newblock \emph{arXiv preprint arXiv:2609.26458}, 2026.

\bibitem[Feng et~al.(2023)Feng, Zhu, Fu, Jampani, Akula, He, Basu, Wang, and Wang]{layoutgpt}
W.~Feng, W.~Zhu, T.-j. Fu, V.~Jampani, A.~Akula, X.~He, S.~Basu, X.~E. Wang, and W.~Y. Wang.
\newblock {LayoutGPT}: Compositional visual planning and generation with large language models.
\newblock In \emph{Advances in Neural Information Processing Systems (NeurIPS)}, 2023.

\bibitem[{Google DeepMind}(2026{\natexlab{a}})]{google2026gemini31flashimage}
{Google DeepMind}.
\newblock Gemini 3.1 flash image: Model card.
\newblock \url{https://deepmind.google/models/model-cards/gemini-3-1-flash-image/}, Feb. 2026{\natexlab{a}}.
\newblock Accessed: 2026-11-05.

\bibitem[{Google DeepMind}(2026{\natexlab{b}})]{google2026gemini37flash}
{Google DeepMind}.
\newblock Gemini 3.7 flash: Model card.
\newblock \url{https://deepmind.google/models/model-cards/gemini-3-7-flash/}, Aug. 2026{\natexlab{b}}.
\newblock Accessed: 2026-11-05.

\bibitem[Gupta and Kembhavi(2023)]{visprog}
T.~Gupta and A.~Kembhavi.
\newblock Visual programming: Compositional visual reasoning without training.
\newblock In \emph{Proceedings of the IEEE/CVF Conference on Computer Vision and Pattern Recognition (CVPR)}, 2023.

\bibitem[Han et~al.(2025)Han, Wang, Li, Liang, Wang, Jiao, Wei, Gong, Jin, and Wang]{unireditbench}
F.~Han, Y.~Wang, C.~Li, Z.~Liang, D.~Wang, Y.~Jiao, Z.~Wei, C.~Gong, C.~Jin, and J.~Wang.
\newblock {UniREditBench}: A unified reasoning-based image editing benchmark.
\newblock \emph{arXiv preprint arXiv:2511.01295}, 2025.

\bibitem[Hertzmann et~al.(2001)Hertzmann, Jacobs, Oliver, Curless, and Salesin]{hertzmann2001image}
A.~Hertzmann, C.~E. Jacobs, N.~Oliver, B.~Curless, and D.~H. Salesin.
\newblock Image analogies.
\newblock In \emph{Proceedings of the 28th Annual Conference on Computer Graphics and Interactive Techniques (SIGGRAPH)}, 2001.

\bibitem[Hu et~al.(2024)Hu, Iscen, Jain, Kipf, Yue, Ross, Schmid, and Fathi]{hu2024scenecraft}
Z.~Hu, A.~Iscen, A.~Jain, T.~Kipf, Y.~Yue, D.~A. Ross, C.~Schmid, and A.~Fathi.
\newblock Scenecraft: An llm agent for synthesizing 3d scenes as blender code.
\newblock In \emph{ICML}, pages 19252--19282, 2024.

\bibitem[Li et~al.(2026{\natexlab{a}})Li, Qing, Zhang, Jiang, Zou, Peng, Li, Dai, Lin, Tian, Zhou, Dai, and Wu]{coco}
H.~Li, C.~Qing, H.~Zhang, D.~Jiang, Y.~Zou, H.~Peng, D.~Li, Y.~Dai, Z.~Lin, J.~Tian, Y.~Zhou, S.~Dai, and J.~Wu.
\newblock {CoCo}: Code as {CoT} for text-to-image preview and rare concept generation.
\newblock \emph{arXiv preprint arXiv:2603.08652}, 2026{\natexlab{a}}.

\bibitem[Li et~al.(2026{\natexlab{b}})Li, Ren, Ma, Qing, Fang, He, Guo, Wu, Tian, Zou, et~al.]{videococo}
H.~Li, T.~Ren, X.~Ma, C.~Qing, Z.~Fang, S.~He, Z.~Guo, H.~Wu, J.~Tian, Y.~Zou, et~al.
\newblock {VideoCoCo}: Code-as-{CoT} for physically-consistent video generation via an agentic dual-engine system.
\newblock \emph{arXiv preprint arXiv:2607.27380}, 2026{\natexlab{b}}.

\bibitem[Li et~al.(2023)Li, Liu, Wu, Mu, Yang, Gao, Li, and Lee]{gligen}
Y.~Li, H.~Liu, Q.~Wu, F.~Mu, J.~Yang, J.~Gao, C.~Li, and Y.~J. Lee.
\newblock {GLIGEN}: Open-set grounded text-to-image generation.
\newblock In \emph{Proceedings of the IEEE/CVF Conference on Computer Vision and Pattern Recognition (CVPR)}, 2023.

\bibitem[Liang et~al.(2023)Liang, Huang, Xia, Xu, Hausman, Ichter, Florence, and Zeng]{codeaspolicies}
J.~Liang, W.~Huang, F.~Xia, P.~Xu, K.~Hausman, B.~Ichter, P.~Florence, and A.~Zeng.
\newblock Code as policies: Language model programs for embodied control.
\newblock In \emph{IEEE International Conference on Robotics and Automation (ICRA)}, 2023.

\bibitem[Ma et~al.(2025)Ma, Tong, Jia, Hu, Su, Zhang, Yang, Li, Jaakkola, Jia, and Xie]{ma2025inference}
N.~Ma, S.~Tong, H.~Jia, H.~Hu, Y.-C. Su, M.~Zhang, X.~Yang, Y.~Li, T.~Jaakkola, Y.~Jia, and S.~Xie.
\newblock Inference-time scaling for diffusion models beyond scaling denoising steps.
\newblock In \emph{Proceedings of the IEEE/CVF Conference on Computer Vision and Pattern Recognition (CVPR)}, 2025.

\bibitem[Meng et~al.(2022)Meng, He, Song, Song, Wu, Zhu, and Ermon]{sdedit}
C.~Meng, Y.~He, Y.~Song, J.~Song, J.~Wu, J.-Y. Zhu, and S.~Ermon.
\newblock {SDEdit}: Guided image synthesis and editing with stochastic differential equations.
\newblock In \emph{International Conference on Learning Representations (ICLR)}, 2022.

\bibitem[Rodriguez et~al.(2025)Rodriguez, Puri, Agarwal, Laradji, Rodriguez, Rajeswar, Vazquez, Pal, and Pedersoli]{rodriguez2025starvector}
J.~A. Rodriguez, A.~Puri, S.~Agarwal, I.~H. Laradji, P.~Rodriguez, S.~Rajeswar, D.~Vazquez, C.~Pal, and M.~Pedersoli.
\newblock Starvector: Generating scalable vector graphics code from images and text.
\newblock In \emph{2025 IEEE/CVF Conference on Computer Vision and Pattern Recognition (CVPR)}, pages 16175--16186. IEEE, 2025.

\bibitem[Rombach et~al.(2022)Rombach, Blattmann, Lorenz, Esser, and Ommer]{rombach2022high}
R.~Rombach, A.~Blattmann, D.~Lorenz, P.~Esser, and B.~Ommer.
\newblock High-resolution image synthesis with latent diffusion models.
\newblock In \emph{Proceedings of the IEEE/CVF Conference on Computer Vision and Pattern Recognition (CVPR)}, 2022.

\bibitem[Shi et~al.(2025)Shi, Yang, Liu, Shui, Wang, Jing, Xu, Zhu, Li, Zhang, et~al.]{shi2024chartmimic}
C.~Shi, C.~Yang, Y.~Liu, B.~Shui, J.~Wang, M.~Jing, L.~Xu, X.~Zhu, S.~Li, Y.~Zhang, et~al.
\newblock {ChartMimic}: Evaluating {LMM}'s cross-modal reasoning capability via chart-to-code generation.
\newblock In \emph{International Conference on Learning Representations (ICLR)}, 2025.

\bibitem[Sur{\'\i}s et~al.(2023)Sur{\'\i}s, Menon, and Vondrick]{vipergpt}
D.~Sur{\'\i}s, S.~Menon, and C.~Vondrick.
\newblock {ViperGPT}: Visual inference via python execution for reasoning.
\newblock In \emph{Proceedings of the IEEE/CVF International Conference on Computer Vision (ICCV)}, 2023.

\bibitem[Tang et~al.(2026)Tang, Liu, Zhang, Lan, Xie, Lao, Wang, Li, Gao, Pan, Weng, Huang, Zhu, Feng, Luo, and Chen]{igenbench}
Y.~Tang, X.~Liu, B.~Zhang, T.~Lan, Y.~Xie, J.~Lao, Y.~Wang, H.~Li, T.~Gao, B.~Pan, L.~Weng, X.~Huang, M.~Zhu, Y.~Feng, Y.~Luo, and W.~Chen.
\newblock {IGenBench}: Benchmarking the reliability of text-to-infographic generation.
\newblock In \emph{Proceedings of the Annual Meeting of the Association for Computational Linguistics (ACL)}, 2026.

\bibitem[Team et~al.(2026)Team, Abd, Aggarwal, Algayres, Andreev, Bachem, Ballantyne, Brick, C{\u{a}}rbune, Casbon, et~al.]{team2026gemma}
G.~Team, S.~E. Abd, V.~Aggarwal, R.~Algayres, A.~Andreev, O.~Bachem, I.~Ballantyne, C.~Brick, V.~C{\u{a}}rbune, M.~Casbon, et~al.
\newblock Gemma 4 technical report.
\newblock \emph{arXiv preprint arXiv:2607.02770}, 2026.

\bibitem[Voynov et~al.(2023)Voynov, Aberman, and Cohen-Or]{voynov2023sketch}
A.~Voynov, K.~Aberman, and D.~Cohen-Or.
\newblock Sketch-guided text-to-image diffusion models.
\newblock In \emph{ACM SIGGRAPH 2023 conference proceedings}, pages 1--11, 2023.

\bibitem[Wan et~al.(2025)Wan, Wang, Ai, Wen, Mao, Xie, Chen, Yu, Zhao, Yang, et~al.]{wan2025wan}
T.~Wan, A.~Wang, B.~Ai, B.~Wen, C.~Mao, C.-W. Xie, D.~Chen, F.~Yu, H.~Zhao, J.~Yang, et~al.
\newblock Wan: Open and advanced large-scale video generative models.
\newblock \emph{arXiv preprint arXiv:2503.20314}, 2025.

\bibitem[Wang et~al.(2026)Wang, Ma, Han, Wu, Song, Wang, Zhang, Wang, Wang, and Wei]{unireason}
D.~Wang, C.~Ma, F.~Han, S.~Wu, W.~Song, Y.~Wang, Z.~Zhang, T.~Wang, S.~Wang, and Z.~Wei.
\newblock {UniReason} 1.0: A unified reasoning framework for world knowledge aligned image generation and editing.
\newblock \emph{arXiv preprint arXiv:2602.02437}, 2026.

\bibitem[Wang et~al.(2024)Wang, Li, Li, and Liu]{genartist}
Z.~Wang, A.~Li, Z.~Li, and X.~Liu.
\newblock {GenArtist}: Multimodal {LLM} as an agent for unified image generation and editing.
\newblock In \emph{Advances in Neural Information Processing Systems (NeurIPS)}, 2024.

\bibitem[Wu et~al.(2025{\natexlab{a}})Wu, Ge, Guo, Wang, Liang, Lu, Shan, and Luo]{wu2024plot2code}
C.~Wu, Y.~Ge, Q.~Guo, J.~Wang, Z.~Liang, Z.~Lu, Y.~Shan, and P.~Luo.
\newblock {Plot2Code}: A comprehensive benchmark for evaluating multi-modal large language models in code generation from scientific plots.
\newblock In \emph{Proceedings of the Conference of the North American Chapter of the Association for Computational Linguistics (NAACL)}, 2025{\natexlab{a}}.

\bibitem[Wu et~al.(2025{\natexlab{b}})Wu, Li, Zhou, Lin, Gao, Yan, Yin, Bai, Xu, Chen, et~al.]{wu2025qwenimage}
C.~Wu, J.~Li, J.~Zhou, J.~Lin, K.~Gao, K.~Yan, S.-m. Yin, S.~Bai, X.~Xu, Y.~Chen, et~al.
\newblock {Qwen-Image} technical report.
\newblock \emph{arXiv preprint arXiv:2508.02324}, 2025{\natexlab{b}}.

\bibitem[Wu et~al.(2024)Wu, Lian, Gonzalez, Darrell, and Dunlap]{sld}
T.-H. Wu, L.~Lian, J.~E. Gonzalez, T.~Darrell, and L.~Dunlap.
\newblock Self-correcting {LLM}-controlled diffusion models.
\newblock In \emph{Proceedings of the IEEE/CVF Conference on Computer Vision and Pattern Recognition (CVPR)}, 2024.

\bibitem[Yang et~al.(2024{\natexlab{a}})Yang, Yu, Meng, Xu, Ermon, and Cui]{rpg}
L.~Yang, Z.~Yu, C.~Meng, M.~Xu, S.~Ermon, and B.~Cui.
\newblock Mastering text-to-image diffusion: Recaptioning, planning, and generating with multimodal {LLMs}.
\newblock In \emph{International Conference on Machine Learning (ICML)}, 2024{\natexlab{a}}.

\bibitem[Yang et~al.(2024{\natexlab{b}})Yang, Sun, Weihs, VanderBilt, Herrasti, Han, Wu, Haber, Krishna, Liu, et~al.]{yang2024holodeck}
Y.~Yang, F.-Y. Sun, L.~Weihs, E.~VanderBilt, A.~Herrasti, W.~Han, J.~Wu, N.~Haber, R.~Krishna, L.~Liu, et~al.
\newblock {Holodeck}: Language guided generation of {3D} embodied {AI} environments.
\newblock In \emph{Proceedings of the IEEE/CVF Conference on Computer Vision and Pattern Recognition (CVPR)}, 2024{\natexlab{b}}.

\bibitem[Ye et~al.(2026)Ye, He, Huang, Jiang, Yang, Chen, and Li]{genclaw}
J.~Ye, J.~He, Z.~Huang, D.~Jiang, X.~Yang, R.~Chen, and W.~Li.
\newblock {GenClaw}: Code-driven agentic image generation.
\newblock \emph{arXiv preprint arXiv:2605.30248}, 2026.

\bibitem[Zhang et~al.(2023)Zhang, Rao, and Agrawala]{zhang2023adding}
L.~Zhang, A.~Rao, and M.~Agrawala.
\newblock Adding conditional control to text-to-image diffusion models.
\newblock In \emph{Proceedings of the IEEE/CVF International Conference on Computer Vision (ICCV)}, 2023.

\bibitem[Zhao et~al.(2025)Zhao, Zhang, Tang, Zhu, Li, Chai, Zhang, Xia, Zhai, Yan, Yang, Yang, and Duan]{risebench}
X.~Zhao, P.~Zhang, K.~Tang, X.~Zhu, H.~Li, W.~Chai, Z.~Zhang, R.~Xia, G.~Zhai, J.~Yan, H.~Yang, X.~Yang, and H.~Duan.
\newblock Envisioning beyond the pixels: Benchmarking reasoning-informed visual editing.
\newblock In \emph{Advances in Neural Information Processing Systems (NeurIPS)}, 2025.

\end{thebibliography}
